\pdfoutput=1
\documentclass{article}

\usepackage{iclr2027_conference,times}
\usepackage{amsmath,amssymb,amsthm,mathtools,mathrsfs}
\usepackage{enumitem}
\usepackage{booktabs}
\usepackage{tabularx}
\usepackage{graphicx}
\usepackage{algorithm}
\usepackage{algpseudocode}
\makeatletter
\newcommand{\fs@setupalgorithm}{\fs@ruled\def\@fs@mid{\kern2pt}}
\makeatother
\floatstyle{setupalgorithm}
\restylefloat{algorithm}
\usepackage{url}
\usepackage{xcolor}
\usepackage[colorlinks=true,linkcolor=black,citecolor=black,urlcolor=black]{hyperref}

\newcommand{\R}{\mathbb R}
\newcommand{\E}{\mathbb{E}}
\newcommand{\Pp}{\mathbb P}
\newcommand{\pp}{\mathfrak p}
\newcommand{\one}{\mathbf 1}

\newcommand{\wtO}{\widetilde O}
\newcommand{\dd}{\,\mathrm d}
\newcolumntype{Y}{>{\raggedright\arraybackslash}X}

\theoremstyle{plain}
\newtheorem{assumption}{Assumption}
\theoremstyle{definition}

\theoremstyle{plain}
\newtheorem{theorem}{Theorem}
\newtheorem{proposition}[theorem]{Proposition}
\newtheorem{corollary}{Corollary}
\newtheorem{lemma}{Lemma}
\theoremstyle{remark}
\newtheorem{remark}{Remark}

\newcommand{\AuthorSep}{\end{tabular}\hspace{3em}\begin{tabular}[t]{l}\bf\rule{0pt}{24pt}\ignorespaces}

\title{The Heavy Tail Behavior of Adam: Sharp Rates and a Phase Transition at $\pp=\tfrac{6}{5}$}
\author{Ruinan Jin \\
Mohamed bin Zayed University of Artificial Intelligence \\
Abu Dhabi, United Arab Emirates \\
\texttt{jinruinan3@gmail.com}
\AuthorSep
Hao Zhou \\
JD.com \\
Beijing, China
\AND
Xuefeng Bai \\
Harbin Institute of Technology, Shenzhen \\
Shenzhen, China
\AuthorSep
Zhiyong Wang\thanks{Corresponding author.} \\
Harbin Institute of Technology, Shenzhen \\
Shenzhen, China \\
\texttt{zhiyongwangwzy@gmail.com}
}
\date{}

\iclrfinalcopy
\begin{document}
\maketitle

\begin{abstract}
Gradient noise in deep learning produces more extremes than light-tailed
models predict; finite \(\mathfrak p\)-moment models permit infinite variance
for \(1<\mathfrak p<2\). We characterize the expected average squared gradient
norm of unmodified coordinatewise Adam under a classical finite-horizon
parameter setting. For smooth objectives bounded below and adapted,
conditionally centered noise with a bounded conditional full-vector
\(\mathfrak p\)-moment, chord cancellation controls normalization bias through
realized second-moment increments. An exact auxiliary-iterate identity and
conditional control of stepsize variation handle arbitrary fixed momentum.
For unit smoothness, unit initial gap, and a fixed positive noise budget,
we obtain matching upper and lower bounds over all constant base stepsizes:
the minimax rate is \(\Theta(1)\) for \(1<\mathfrak p\le6/5\),
\(\Theta(T^{3/\mathfrak p-5/2})\) for \(6/5<\mathfrak p<4/3\),
\(\Theta(\sqrt{\log(eT)}\,T^{1/\mathfrak p-1})\) for
\(4/3\le\mathfrak p<2\), and \(\Theta(T^{-1/2})\) at \(\mathfrak p=2\).
These orders hold in every fixed dimension, including one, with all model
parameters fixed. Scalar hard instances combine persistent normalization
memory with uphill motion; a smooth staircase proves that the square-root
logarithm is necessary. Thus \(\mathfrak p=6/5\) exactly separates uniform
stationarity decay from nonvanishing minimax risk for this parameter family.
\end{abstract}

\section{Introduction}
\label{sec:introduction}

Stochastic gradient noise in modern deep learning is often markedly
heavy-tailed, with extreme gradients occurring far more frequently than
classical light-tailed models predict. Non-Gaussian or heavy-tailed
gradient fluctuations have been observed in image classification, BERT
pretraining, and policy gradient tasks; related theory of stochastic recursions further shows that multiplicative sampling noise can induce
heavy-tailed optimization trajectories
\citep{simsekli2019tail,zhang2020adaptive,garg2021ppo,
battash2024revisiting,gurbuzbalaban2021heavy,
hodgkinson2021multiplicative}.
Such noise is commonly modeled by a finite conditional \(\pp\)-th
moment, where \(1<\pp\leq2\). For \(1<\pp<2\), this assumption
guarantees that the noise mean exists while allowing its variance to be
infinite, placing the problem beyond classical stochastic optimization theory under finite variance.

Existing studies suggest that Adam often exhibits better empirical
convergence than SGD on such heavy-tailed problems. In particular,
\citet{zhang2020adaptive} observed a clear advantage of Adam over
well tuned SGD in BERT pretraining and identified heavy-tailed gradient
noise as a possible cause of SGD's degradation. This phenomenon is
commonly attributed to the adaptive suppression of outlying gradients
by Adam's coordinatewise second moment normalization. These observations
motivate a direct convergence theory for Adam under finite conditional
\(\pp\)-moments, a question raised for both Adam and its
variant AdamW with decoupled weight decay
\citep{liu2025nonconvex,chezhegov2025clipping,yu2026signbased,
liu2026adagrad,yu2026adamw}.

A central difficulty in resolving this problem is the dependence
between Adam's numerator and denominator. Let
\( g_t=\nabla f(\mathbf x_t)+\xi_t\) denote the
current stochastic gradient. The same random vector enters both the
first moment numerator and, through \( g_t^{\odot2}\), the
coordinatewise second moment denominator. Consequently, even when
\(\E\left[\xi_t\mid\mathscr{F}_{t-1}\right]=0\), the normalized
stochastic direction can be conditionally biased. In the
finite variance case \(\pp=2\), representative analyses construct a
proxy denominator independent of the current sample, using a conditional second
moment or variance bound and then use conditional unbiasedness to
extract descent \citep{defossez2022simple,wang2023closing}.
This argument need not extend to \(\pp<2\): the conditional second moment may
be infinite, invalidating both the proxy denominator and its error control; directly
expanding the coupling between the numerator and denominator merely
reintroduces the nonexistent second moment.

We analyze
Adam with heavy-tailed gradient noise under the classical parameter setting
\citep{defossez2022simple,wang2023closing,hong2024convergence} based on the total
iteration budget \(T\) (Section~\ref{sec:setup-momentum}), without clipping or
additional normalization.
For \(L\)-smooth objectives under a conditional \(\pp\)-moment budget for the
full vector, our chord estimate bounds the expected average squared gradient
norm along the actual iterates. Scalar hard instance trajectories yield matching upper and lower rates
across \(1<\pp\le2\), including the exact logarithmic factors.

To address this coupling, we develop \emph{chord cancellation}.
Conditional on the past, we represent each coordinate's stochastic gradient
law exactly as a mixture of two-point laws whose endpoints bracket the true
gradient coordinate and whose means equal it. Conditional unbiasedness then
yields an exact weighted cancellation between the chord endpoints.
For Adam's normalization map, the residual bias is a difference of secant
slopes, controlled by the same sample's squared gradient increment in the
second moment recursion. The conditional \(\pp\)-moment enters the inequality for one step as a single local factor, charging normalization to an increment
already recorded by the algorithm. This estimate accommodates infinite
variance; the same moment assumption controls the noise energy when removing
preconditioning.

Specifically, under the classical finite horizon parameter setting in
Section~\ref{sec:setup-momentum}, we establish stepsize minimax stationarity
rates, with upper and lower bounds matching up to constant factors:
\begin{itemize}
  \item \textbf{A new chord cancellation method.}
  We develop a chord cancellation inequality that controls Adam's
  normalization bias using only the available conditional \(\pp\)-moment.
  Exact cancellation of centered linear terms converts the adverse bias
  into a cost controlled by realized deposits from the current squared gradients, bypassing
  the potentially infinite second moment in finite variance proxy arguments.
  Together with an exact identity for an auxiliary iterate, this yields an energy
  estimate compatible with adapted noise and arbitrary coordinate dependence.

  \item \textbf{Sharp upper bounds.}
  In every fixed finite dimension, we give an explicit bound for every
  constant base stepsize (Theorem~\ref{thm:upper}). A fractional-power
  potential for truncated deposits and conditional control of momentum
  variation yield the sharp rates in Proposition~\ref{prop:upper-minimax}.
  The guarantees hold uniformly over smooth, possibly nonseparable
  objectives with a prescribed initial gap and all admissible adapted
  oracles; noise coordinates may be arbitrarily dependent.

  \item \textbf{Matching scalar lower bounds.}
  For \(L=\Delta_f=1\), fixed \(\sigma>0\), and every constant stepsize,
  explicit scalar objectives attain the same orders
  (Theorem~\ref{thm:lower}). Persistent denominator memory gives constant
  risk for \(1<\pp\le6/5\), already in dimension one. For
  \(4/3\le\pp<2\), a smooth staircase accumulates enough objective height
  to force the factor \(\sqrt{\log(eT)}\). At \(\pp=2\), the exact rate
  is \(T^{-1/2}\). These bounds characterize the stepsize minimax rate
  of direct coordinatewise Adam throughout \(1<\pp\le2\).
\end{itemize}
\section{Problem Setup}
\label{sec:setup}

We consider the stochastic optimization problem
\begin{equation*}
 \min_{\mathbf x\in\R^d} f(\mathbf x),
\end{equation*}
where \(f:\R^d\to\R\) is continuously differentiable.  The objective is
bounded below and \(L\)-smooth for some \(L>0\), as specified in
Assumptions~\ref{ass:objective} and~\ref{ass:smoothness} below.
Let \(1<\pp\le2\), let \(d\ge1\) and \(T\ge1\) be integers, and let
\(\sigma\ge0\) denote the noise scale.  The objective is selected before
the run and is independent of the realized oracle path.

Starting from an arbitrary point \(\mathbf x_0\in\R^d\), we access
\(\nabla f\) through a stochastic first-order oracle and study the
resulting iterates \(\{\mathbf x_t\}_{t=0}^T\).
Let \(\mathscr{F}_{t-1}\) denote the history available before the oracle
query at clock \(t\), with \(\mathscr{F}_{-1}\) containing the initial
information.  The iterate \(\mathbf x_t\) is
\(\mathscr{F}_{t-1}\)-measurable.  At clock \(t\), a rule fixed before the
run selects a conditional noise row using this history, draws \(\xi_t\),
and returns the stochastic gradient
\[
 g_t=\nabla f(\mathbf x_t)+\xi_t.
\]
The history \(\mathscr{F}_t\) includes this oracle draw.
Assumption~\ref{ass:oracle} states the conditional unbiasedness and
\(\pp\)-moment budget for the full vector.

\subsection{Adaptive Moment Estimation (Adam)}
\label{sec:setup-adam}

Algorithm~\ref{alg:adam} describes coordinatewise Adam.
At each iteration, it queries the stochastic oracle, updates the first and second moment states \(\mathbf m_t\) and \(\mathbf v_t\), and uses
the current second moment state to normalize the update of
\(\mathbf x_t\).

\begin{algorithm}[H]
\caption{Adam}
\label{alg:adam}
\begin{algorithmic}[1]
\setlength{\itemsep}{2pt}
\State \textbf{Input:} Stochastic oracle satisfying Assumption~\ref{ass:oracle};
  initial point \(\mathbf x_0\in\R^d\);
  stepsize \(\gamma>0\); coefficients \(\beta_1,\beta_2\in[0,1)\);
  \(v>0\), \(\epsilon\ge0\); number of iterations \(T\).
\State \textbf{Initialize:} \(\mathbf x_{-1}=\mathbf x_0\),
  \(\mathbf m_{-1}=0\), \(\mathbf v_{-1}=v\one\).
\For{\(t=0\) \textbf{to} \(T-1\)}
  \State Draw \(\xi_t\) from the selected conditional row and compute
    \(g_t\gets\nabla f(\mathbf x_t)+\xi_t\).
  \State Update the first moment state:
    \(\mathbf m_t\gets\beta_1\mathbf m_{t-1}+(1-\beta_1)g_t\).
  \State Update the second moment state:
    \(\mathbf v_t\gets\beta_2\mathbf v_{t-1}+(1-\beta_2)(g_t\odot g_t)\).
  \State Update the iterate:
    \(\mathbf x_{t+1}\gets\mathbf x_t-
      \gamma\frac{\mathbf m_t}{\sqrt{\mathbf v_t}+\epsilon\one}\).
\EndFor
\State \textbf{Output:} Final iterate \(\mathbf x_T\).
\end{algorithmic}
\end{algorithm}

\medskip
\noindent\textbf{Notation. Unless otherwise stated, \(\|\cdot\|\) denotes the Euclidean norm.}
\medskip

All arithmetic operations are coordinatewise: \(\odot\) denotes the
Hadamard product, and square roots and division are applied componentwise.
For a vector indexed by time, a second subscript denotes its coordinate,
as in \(g_{t,i}\).  Division by a zero denominator is defined as zero.
We write \(a_+=\max\{a,0\}\) for \(a\in\R\), and \(\one_A\) for the
indicator of an event \(A\).

\subsection{Parameter settings}
\label{sec:setup-momentum}

We study Adam with heavy-tailed gradient noise under a classical, widely used
parameter setting based on the total
iteration budget \(T\)
\citep{defossez2022simple,wang2023closing,hong2024convergence}. Specifically, we take
\begin{equation*}
 \beta_1\in[0,1),\qquad \beta_2=1-\frac{1}{T},
\end{equation*}
with \(\beta_1\) fixed independently of \((T,\gamma)\) and the instance.
Both coefficients remain constant within each run, with second moment
memory of order \(T\).
Analyses with time varying \(\beta_{2,t}\to1\)
\citep{jin2025comprehensive}, including \(\beta_{2,t}=1-1/t\) for \(t\ge2\)
with suitable diminishing stepsizes \citep{zou2019sufficient,liang2025convergence},
extend the same principle of growing memory without a prescribed horizon.
For \(T\ge2\), \(\beta_2^T\ge1/4\) retains past squared gradient
mass and yields \eqref{eq:accumulator-floor}, while \(-T\log\beta_2\le2\)
controls denominator decay in the bounds on stepsize variation of
Lemma~\ref{lem:momentum-identities}.

{Appendix~\ref{app:bias-correction} extends the analysis to
complete bias correction, preserving the sharp rates with positive
initialization and a compensating learning-rate schedule, and the
polynomial minimax rates with zero initialization, fixed positive
damping, and a constant nominal learning rate.}

Uniform convergence requires suitable parameter restrictions even with finite
second moments. Counterexamples with bounded gradients include i.i.d. convex failure
with \(\epsilon=0\) for every fixed \(0\le\beta_1<\sqrt{\beta_2}<1\)
\citep[Theorem~3]{reddi2018convergence}, and stationarity failure on a compact interval
with \(\beta_1=0\) and fixed \(\beta_2\), stepsize, and damping
\citep[Appendix~B]{savarese2021domain}. Smooth convex finite-sum divergence also occurs
in a region of decay parameters under a fixed cyclic sampling order
\citep{zhang2022adam}.

\subsection{Technical Assumptions}
\label{sec:setup-assumptions}

The objective assumptions specify the lower bound and smoothness used in
the descent argument.  The oracle assumption imposes a conditional
\(\pp\)-moment bound on the noise around the true gradient.

\begin{assumption}[Objective bounded below]
\label{ass:objective}
We have \(f\in C^1(\R^d)\) and
\(f_*:=\inf_{\mathbf x\in\R^d}f(\mathbf x)>-\infty\).
\end{assumption}
We write \(\Delta_f:=f(\mathbf x_0)-f_*\)
for the initial objective gap.

\begin{assumption}[$L$-smoothness]
\label{ass:smoothness}
There exists \(L>0\) such that
\({\|\nabla f(\mathbf x)-\nabla f(\mathbf y)\|\le L\|\mathbf x-\mathbf y\|}\)
for every \(\mathbf x,\mathbf y\in\R^d\).
\end{assumption}
This condition permits the standard descent inequality.  No convexity, separability, or boundedness of gradients or trajectories is assumed.

\begin{assumption}[Adapted moment budget for the full vector]
\label{ass:oracle}
There exists \(\pp\in(1,2]\) such that, for every \(0\le t<T\),
after every predictable selection of the conditional noise row,
\(\E\left[\xi_t\mid\mathscr{F}_{t-1}\right]=0\) and
\(\E\left[\|\xi_t\|^\pp\mid\mathscr{F}_{t-1}\right]\le\sigma^\pp\)
almost surely.
\end{assumption}
The rule for selecting the conditional distribution is \(\mathscr{F}_{t-1}\)-measurable and fixed
before the run.  Coordinates may be arbitrarily dependent, and the noise
may be adapted and time-inhomogeneous.  An oblivious time-inhomogeneous
oracle, including an iid oracle independent of the trajectory, is the
special case in which the selection rule ignores the realized history.
For \(1<\pp<2\) and \(\sigma>0\), this assumption permits infinite noise variance.
The budget \(\sigma\) is common to the admissible class and does not depend
on the horizon, stepsize, initial gap, or realized path.  The case
\(\sigma=0\) forces \(\xi_t=0\) almost surely at every clock.

\paragraph{Performance measure.}
For the iterates of Algorithm~\ref{alg:adam}, we study the expected average
squared gradient norm
\[
 \frac{1}{T}\sum_{t=0}^{T-1}\E\bigl[\|\nabla f(\mathbf x_t)\|^2\bigr]
\]
under the adapted oracle in Assumption~\ref{ass:oracle}.  Uniform guarantees hold over all objectives
and oracle policies satisfying Assumptions~\ref{ass:objective}--\ref{ass:oracle}
with the prescribed smoothness, moment budget, and initial gap.
A common stepsize may depend on these parameters and the horizon, but
not on the particular objective or oracle policy.  Asymptotic rates keep
these parameters and \(\Delta_f\) fixed as \(T\) increases.
In the lower bounds, the objective and complete oracle policy may depend
on \((T,\gamma)\), but both are fixed before the run; the policy may use
the realized history as specified in Assumption~\ref{ass:oracle}.
All guarantees apply at any prescribed \(\mathbf x_0\), by the translation
argument in Appendix~\ref{app:formal}.

\section{Main Results}
\label{sec:main-results}

We first explain the difficulty created by normalization using the same sample and
how chord cancellation resolves it.  We then present the
upper bound in Section~\ref{sec:main-upper} and the lower bound in
Section~\ref{sec:main-lower}.  Write
\begin{equation}
\label{eq:rate-profiles}
 \rho_T=1+\sigma^2T^{(\frac{2}{\pp}-\frac{3}{2})_+},
 \qquad
 r_*(\pp)=\max\left\{\frac{3}{\pp}-\frac{5}{2},-\frac{\pp-1}{\pp}\right\}.
\end{equation}
The upper bound is uniform over the admissible objectives and predictable oracle
policies satisfying Assumptions~\ref{ass:objective}--\ref{ass:oracle}.  The lower bound uses objectives and complete
oracle policies selected for each announced \((T,\gamma)\), before the run.
All asymptotic statements fix \(\pp\), the dimension, the momentum
coefficient, and the remaining model parameters before taking \(T\) large.

\subsection{The chord cancellation method}
\label{sec:main-chord}
\label{sec:chord-method}

Finite variance analyses compare the denominator containing the current sample with a
predictable proxy controlled by conditional second moments
\citep{defossez2022simple,wang2023closing}.
For \(1<\pp<2\), Assumption~\ref{ass:oracle} allows
\(\E\left[\|\xi_t\|^2\,\middle|\,\mathscr{F}_{t-1}\right]\)
to be infinite, so that comparison and a bound on the quadratic remainder in the untransformed noise need not be finite.  The chord estimate below instead controls
normalization bias through the available \(\pp\)-moment and the realized
deposits from the current squared gradients.

The main obstacle in the upper bound occurs within a single normalized
update.  Under the parameters of Theorem~\ref{thm:upper}, with \(T\ge2\), write
\(h=\left(\nabla f(\mathbf x_t)\right)_i\), condition on \(\mathscr{F}_{t-1}\), and let
\(g=h+\xi\), where \(\E\left[\xi\mid\mathscr{F}_{t-1}\right]=0\).  With
\[
 D(z)=\sqrt{\beta_2v_{t-1,i}+\frac{z^2}{T}}+\epsilon,
 \qquad W(z)=\frac{z}{D(z)},
 \qquad Q(z)=\frac{z^2}{T\beta_2v_{t-1,i}+z^2}.
\]
the ideal normalized direction is \(W(h)\), while the term containing the current gradient
in the recursion for the auxiliary iterate uses \(W(g)\).  Centering gives
\(\E\left[g\mid\mathscr{F}_{t-1}\right]=h\), but it does not imply
\(\E\left[W(g)\mid\mathscr{F}_{t-1}\right]=W(h)\), because the same \(g\) appears in the numerator and
the denominator.  We control this bias directly through the available
\(\pp\)-moment and realized deposits from the current squared gradients.
If \(h<0\), reflect \((h,g,\xi)\) to \((-h,-g,-\xi)\).  It is therefore
enough below to describe the adverse gap for \(h\ge0\); for \(h<0\), the
reflected certificate controls
\(\bigl[\E\left[W(g)\mid\mathscr{F}_{t-1}\right]-W(h)\bigr]_+\), which is exactly the sign that can make the
normalized alignment bias adverse.

\paragraph{Exact reduction to two-point chords.}

For \(h\ge0\), take two values \(\ell<h<u\), write \(r=h-\ell\) and
\(s=u-h\), and put
probabilities \(s/(r+s)\) and \(r/(r+s)\) on \(\ell\) and \(u\).  This
two-point law has mean \(h\).  Define its left and right secant slopes by
\[
 S_- =\frac{W(h)-W(\ell)}{r},
 \qquad
 S_+ =\frac{W(u)-W(h)}{s}.
\]
Its adverse Jensen gap is exactly
\[
 \bigl[W(h)-\E\left[W(g)\right]\bigr]_+
 =\frac{rs}{r+s}(S_--S_+)_+.
\]
Every scalar law with mean \(h\) admits an exact mixture representation by
such two-point laws and a possible degenerate law at \(h\): pair the mass
below \(h\), weighted by \(h-\ell\), with the mass above \(h\), weighted
by \(u-h\).  Consequently, it suffices to
control one chord, and no symmetry or coordinate independence is required.

\begin{figure}[!ht]
 \centering
 \includegraphics[width=0.84\linewidth]{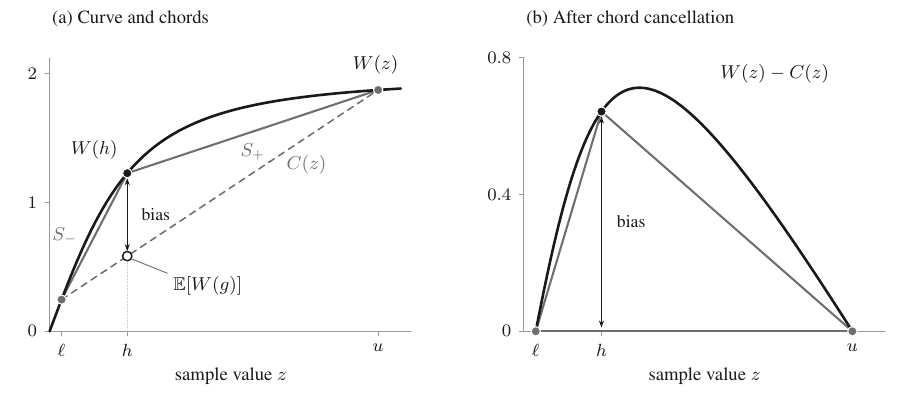}
 \caption{Chord cancellation for a two-point law with mean
 \(h=\E[g]\). (a) The two solid chords have slopes \(S_-\) and \(S_+\);
 the dashed chord \(C\) satisfies \(C(h)=\E[W(g)]\).
 (b) Subtracting \(C\) isolates the bias
 \(W(h)-C(h)\), since
 \(\E[C(g)]=C(h)\).}
 \label{fig:chord-cancellation}
\end{figure}

Figure~\ref{fig:chord-cancellation} gives a geometric illustration of the chord cancellation method.

The geometric core is the following secant inequality, proved in
Lemma~\ref{lem:chord}:
\begin{equation}
\label{eq:main-chord-geometry}
 D(h)(S_--S_+)_+^2
 \le C(r^{\pp-1}+s^{\pp-1})
 \left\{
 \frac{|\ell|^{2-\pp}Q(\ell)}{r}
 +\frac{|u|^{2-\pp}Q(u)}{s}
 \right\}.
\end{equation}
At \(\pp=2\), every product \(|z|^{2-\pp}Q(z)\) below is interpreted as
\(Q(z)\), including at \(z=0\).
The first factor on the right is precisely the centered \(\pp\)-moment
price of the chord.  The second factor is its realized cost from the current squared gradient.
Integrating \eqref{eq:main-chord-geometry} over the exact chord mixture and
using Cauchy--Schwarz therefore gives the certificate for one step
\begin{equation}
\label{eq:main-chord-certificate}
 \begin{aligned}
 \bigl[W(h)-\E\left[W(g)\mid\mathscr{F}_{t-1}\right]\bigr]_+^2
 &\le \frac{C\,\E\left[|\xi|^\pp\mid\mathscr{F}_{t-1}\right]}{D(h)}
 \E\left[|g|^{2-\pp}Q(g)\mid\mathscr{F}_{t-1}\right].
 \end{aligned}
\end{equation}
The certificate \eqref{eq:main-chord-certificate} asks only for the assumed
\(\pp\)-moment.  It uses the fraction \(Q(g)\) contributed by the current squared gradient
to control the bias.  The positive initial accumulator supplies the
denominator floor.
This conversion of cancellation into deposits is the independent methodological
contribution of our analysis of the upper bound.

\subsection{Upper bound}
\label{sec:main-upper}

For any initial point \(\mathbf x_0\in\R^d\), fix \(1<\pp\le2\), an integer
\(d\ge1\), \(L>0\), \(v>0\), and \(\epsilon,\sigma,\Delta_f\ge0\),
independently of \(T\), \(\gamma\), and the instance. Under
Assumptions~\ref{ass:objective}--\ref{ass:oracle}, run
Algorithm~\ref{alg:adam} with the moment coefficients in
Section~\ref{sec:setup-momentum}. The implied constants and horizon
thresholds below depend only on these fixed parameters and \(\beta_1\).

\begin{theorem}[Upper bound for arbitrary base stepsizes]
\label{thm:upper}
With \(\rho_T\) from \eqref{eq:rate-profiles}, for all sufficiently large
\(T\) and every \(\gamma>0\), uniformly over
admissible objectives and oracle policies,
\begin{equation}
\label{eq:upper-order}
\begin{aligned}
 &\frac{1}{T}\sum_{t=0}^{T-1}\E\bigl[\|\nabla f(\mathbf x_t)\|^2\bigr]\\
 &\quad=\mathcal O\Biggl(
 \left(\frac{1}{\sqrt T}+\frac{\sigma}{T^{1-\frac1\pp}}\right)
 \left(\rho_T+L\gamma\sqrt T+\frac{1}{L\gamma\sqrt T}\right)
 \log^2\!\bigl(eT(1+L\gamma\sqrt T)\bigr)\\
 &\qquad\qquad+\frac{1}{T}
 \left(\rho_T+L\gamma\sqrt T+\frac{1}{L\gamma\sqrt T}\right)^2
 \log^4\!\bigl(eT(1+L\gamma\sqrt T)\bigr)\Biggr).
\end{aligned}
\end{equation}
\end{theorem}

The formal statement is Theorem~\ref{thm:upper-formal} in
Appendix~\ref{app:upper}, which gives the explicit bound
\eqref{eq:upper-all-gamma} and its proof.

{
\begin{proposition}[Sharp minimax upper bound]
\label{prop:upper-minimax}
Under the conditions of Theorem~\ref{thm:upper}, with \(\sigma>0\), a
constant stepsize \(\gamma=\gamma(T)>0\) can be chosen independently of the
particular instance so that, for all sufficiently large \(T\), uniformly
over admissible instances,
\begin{equation}
\label{eq:minimax-upper-main}
 \frac1T\sum_{t=0}^{T-1}\E\bigl[\|\nabla f(\mathbf x_t)\|^2\bigr]
 = \begin{cases}
  {\mathcal O\!\left(1\right)},&{1<\pp\le\frac65},\\[1mm]
  {\mathcal O\!\left(T^{\frac3\pp-\frac52}\right)},&\frac65<\pp<\frac43,\\[1mm]
  {\mathcal O\!\left(\sqrt{\log(eT)}\,T^{\frac1\pp-1}\right)},&\frac43\le\pp<2,\\[1mm]
  {\mathcal O\!\left(T^{-1/2}\right)},&\pp=2.
 \end{cases}
\end{equation}
\end{proposition}
}
The formal statement and proof are in
Proposition~\ref{prop:upper-minimax-formal} and Appendix~\ref{app:optimization}.

{
\begin{corollary}[An explicit stepsize]
\label{cor:simple-stepsize}
Under the conditions of Proposition~\ref{prop:upper-minimax}, for
\(\pp>6/5\), the choice
\begin{equation}
\label{eq:simple-stepsize-rate} \gamma=
 \begin{cases}
  1/(L\sqrt T),&6/5<\pp<4/3\ \text{or}\ \pp=2,\\
  1/(L\sqrt{T\log(eT)}),&4/3\le\pp<2
 \end{cases}
\end{equation}
gives \eqref{eq:minimax-upper-main}.
\end{corollary}
}
Corollary~\ref{cor:simple-stepsize-formal} in
Appendix~\ref{app:simple-stepsize} proves the claim. For
\(1<\pp\le6/5\), a sufficiently small stepsize gives the bounded rate
in \eqref{eq:minimax-upper-main}.

\subsection{Lower bound}
\label{sec:main-lower}

{
\begin{theorem}[Lower bounds for arbitrary base stepsizes]
\label{thm:lower}
Fix \(L=\Delta_f=1\), \(1<\pp\le2\), an integer \(d\ge1\),
\(v,\sigma>0\), and \(\epsilon\ge0\). Use the moment coefficients in
Section~\ref{sec:setup-momentum}. For all sufficiently large \(T\) and every
\(\gamma>0\), there exist an objective and a predictable oracle policy
satisfying Assumptions~\ref{ass:objective}--\ref{ass:oracle} such that
Algorithm~\ref{alg:adam}, started from \(\mathbf x_0=0\), satisfies
\begin{equation}
\label{eq:minimax-lower-main}
\begin{aligned}
 &\frac1T\sum_{t=0}^{T-1}\E\bigl[\|\nabla f(\mathbf x_t)\|^2\bigr]\\
 &\quad\ge c\begin{cases}
  {1},&{1<\pp\le\frac65},\\[1mm]
  {\max\left\{\min\{1,(\gamma T)^{-1}\},T^{\frac3\pp-\frac52}\right\}},
       &{\frac65<\pp<\frac43},\\[1mm]
  {\max\left\{\min\{1,(\gamma T)^{-1}\},
       {\sqrt{\log(eT)}\,T^{\frac1\pp-1}}\right\}},&{\frac43\le\pp<2},\\[1mm]
  {\max\left\{\min\{1,(\gamma T)^{-1}\},T^{-1/2}\right\}},&{\pp=2}.
 \end{cases}
\end{aligned}
\end{equation}
The constant \(c>0\) and horizon threshold depend only on the fixed
parameters, uniformly over \(\gamma>0\). The objective and complete oracle
policy may depend on \((T,\gamma)\), but are fixed before the run.
\end{theorem}
}
The formal statement and constructive proof appear in
Theorem~\ref{thm:lower-formal}, Appendix~\ref{app:lower}.
All lower bounds are realized in a single coordinate and embed in every
fixed dimension.

\begin{figure}[!ht]
 \centering
 \includegraphics[width=0.84\linewidth]{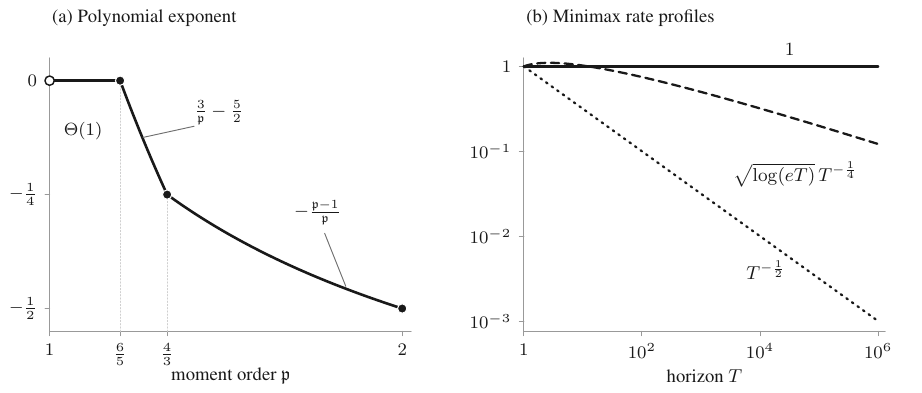}
 \caption{Stepsize minimax rates for \(L=\Delta_f=1\), fixed
 \(\sigma>0\), and every fixed \(d\ge1\).
 (a) The polynomial exponent \(\min\{0,r_*(\pp)\}\) from
 \eqref{eq:rate-profiles}. (b) Exact profiles up to constant factors:
 \(1\), \(\sqrt{\log(eT)}T^{-1/4}\), and \(T^{-1/2}\) for
 \(\pp=6/5,4/3,2\), respectively.}
 \label{fig:minimax-rate}
\end{figure}

\paragraph{Exact stepsize minimax rate.}
For \(L=\Delta_f=1\), fixed \(\sigma>0\), and every fixed \(d\ge1\),
Proposition~\ref{prop:upper-minimax} and Theorem~\ref{thm:lower} give the
following rate, where the supremum ranges over all admissible objectives
and predictable oracle policies with the prescribed fixed parameters:
{
\begin{equation}
\label{eq:exact-minimax-rate}
 \inf_{\gamma>0}\sup\frac1T\sum_{t=0}^{T-1}\E\|\nabla f(\mathbf x_t)\|^2
 = \begin{cases}
  {\Theta\!\left(1\right)},&{1<\pp\le\frac65},\\[1mm]
  {\Theta\!\left(T^{\frac3\pp-\frac52}\right)},&\frac65<\pp<\frac43,\\[1mm]
  {\Theta\!\left(\sqrt{\log(eT)}\,T^{\frac1\pp-1}\right)},&\frac43\le\pp<2,\\[1mm]
  {\Theta\!\left(T^{-1/2}\right)},&\pp=2.
 \end{cases}
\end{equation}
}
Thus uniform stationarity decay is possible exactly when \(\pp>6/5\).
The logarithm is necessary throughout \(4/3\le\pp<2\), whereas the
finite-variance endpoint has rate \(T^{-1/2}\). Figure~\ref{fig:minimax-rate}
shows the polynomial exponent and representative exact rate profiles.

\section{Proof Sketch}
\label{sec:proof-sketch}

\subsection{Upper bound}
\label{sec:proof-sketch-upper}

\textbf{Step 1: Chord cancellation.}
Condition on the history and decompose the law of each stochastic gradient coordinate
into two-point laws with the same mean. Linear cancellation leaves a difference of secant slopes controlled by the conditional \(\pp\)-moment and deposit from the current squared gradient, yielding \eqref{eq:main-chord-certificate}
(Lemma~\ref{lem:chord}, Appendix~C.1).

\textbf{Step 2: Stopped descent.}
For \(\mathbf z_t,\boldsymbol\lambda_t\) in
\eqref{eq:auxiliary-iterate} and \eqref{eq:effective-stepsize},
\eqref{eq:aux-recursion} isolates momentum. Under the setup of Theorem~\ref{thm:upper},
let \(T\ge10\), \(\gamma>0\), and \(H\ge\max\{1,L\Delta_f\}\). Define
\(\tau_H=\inf\{1\le t\le T:L(f(\mathbf x_t)-\inf f)>H\}\), with
\(\inf\varnothing=T+1\). Pathwise for all \(0\le n\le T\), with \(C=C(\beta_1,d)>0\),
\[
\begin{aligned}
 &L\bigl(f(\mathbf z_{n\wedge\tau_H})-f(\mathbf x_0)\bigr)
 \le-L\gamma\sum_{t=0}^{n\wedge\tau_H-1}\sum_{i=1}^{d}
 \frac{\left(\nabla f(\mathbf x_t)\right)_i g_{t,i}}
 {\sqrt{v_{t,i}}+\epsilon}\\
 &\qquad+C\left(L\gamma\sqrt{T(H+1)}+L^2\gamma^2T\right)
 \left(1+\sum_{t=0}^{n\wedge\tau_H-1}\sum_{i=1}^{d}
 \frac{g_{t,i}^2}{Tv_{t,i}}\right).
\end{aligned}
\]
Lemma~\ref{lem:momentum-surcharge}, Appendix~B, proves the formal bound
\eqref{eq:momentum-descent}, including the update that causes the first crossing.

\textbf{Step 3: Fluctuations and removal of stopping.}
The chord estimate controls conditional means under arbitrary coordinate dependence.
Stopped centered fluctuations are scalar martingale differences: normalization
bounds gradient ratios by \(\sqrt T\), stopping bounds true gradients, and the
accumulator potential controls conditional variances and momentum errors
without noise second moments. With \(H\) chosen by the failure probability,
bounds for all prefixes and smoothness comparison of \(\mathbf x_t,\mathbf z_t\)
exclude a first crossing. Tail integration gives moments \(1,2,\pp/(\pp-1)\)
of \(\mathcal A_T\) in \eqref{eq:adaptive-gradient-energy}
(Proposition~\ref{prop:energy}, Appendix~C.2).

\textbf{Step 4: Recover ordinary gradient norms.}
Subadditivity and the moment budget give
\[
 \E\!\left[\left(\frac{1}{T}\sum_{t=0}^{T-1}\|\xi_t\|^2\right)^{\frac{\pp}{2}}\right]
 \le\sigma^\pp T^{1-\frac{\pp}{2}}.
\]
Together with the pathwise conversion \eqref{eq:depre-path}, H\"older and
the first two energy moments yield \eqref{eq:upper-all-gamma}
(Lemma~\ref{lem:depre}, Appendix~C.3).

\textbf{Step 5: Sharp control of the adaptive energy.}
{
For \(\pp<2\), weight each deposit by the fractional power
\(|g|^{2-\pp}\) before summing. The resulting potential controls the
truncated bias without a logarithmic sum. For \(6/5<\pp<4/3\),
\(\rho_T\) absorbs the remaining fluctuation terms at
\(L\gamma\sqrt T=1\). For \(4/3\le\pp<2\), retain the linear momentum
variation in the exact descent identity and bound its conditional mean.
At \(L\gamma\sqrt T=1/\sqrt{\log(eT)}\), this gives bounded moments of
\(\mathcal A_T\); \eqref{eq:depre-path} then yields the square-root logarithm.
At \(\pp=2\), finite expected noise energy controls the accumulator
potential without \(\log T\), giving bounded energy moments at
\(L\gamma\sqrt T=1\). {A small stepsize gives the constant bound below the
threshold.} {Appendix~\ref{app:optimization} proves these estimates.}
}

\subsection{Lower bound}
\label{sec:proof-sketch-lower}

The constructions use scalar objectives and predictable oracle policies
fixed before the run. Each preserves the original moment budget and an
exact initial gap of one.

\begin{figure}[!ht]
 \centering
 \includegraphics[width=0.84\linewidth]{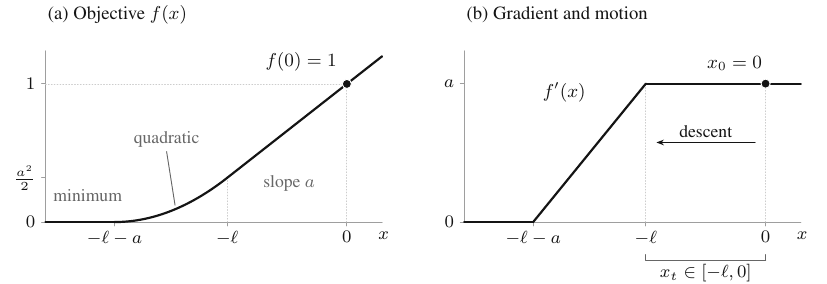}
 \caption{Deterministic plateau: noiseless iterates move left within
 \([-\ell,0]\), retaining gradient \(a\).}
 \label{fig:lower-sketch-instance}
\end{figure}

\textbf{Step 1: Limited travel on a plateau.}
For small stepsizes, the noiseless plateau in
Figure~\ref{fig:lower-sketch-instance} retains a nonzero gradient throughout
the run (Lemma~\ref{lem:gap-plateau}).
{
For a larger range of stepsizes, use symmetric shocks whose probability
at the \(j\)-th clock is proportional to \(1/(j+1)\) and whose magnitude
is proportional to \((j+1)^{1/\pp}\). The most recent shock keeps the
expected reciprocal denominator at most \(C\sqrt T(j+1)^{-1/\pp}\).
For a globally bounded derivative \(|f'|\le a\), expected total travel is
at most
\[
 {C\gamma\bigl[aT^{3/2-1/\pp}+\sqrt T\log(eT)+a\bigr].}
\]
Choosing the plateau width from its objective height prevents escape
with a fixed positive probability.
}

\textbf{Step 2: A shock delays recovery.}
On \(f(x)=x^2/2\), centered noise with rare atoms of magnitude
\(M\asymp T^{1/\pp}\) and total probability \(q\asymp1/T\) satisfies
\(qM^\pp\le\sigma^\pp\). An early isolated shock displaces the iterate
by \(\asymp\gamma\sqrt T\) and deposits \(v_t\asymp M^2/T\).
The resulting denominator delays return toward the minimizer.
Lemma~\ref{lem:minimax-rare} quantifies the occupation time and covers
large stepsizes; Lemma~\ref{lem:exact-gap-padding} completes the gap
outside the reachable region.

\textbf{Step 3: Uphill charging and persistent memory.}
{
For \(1<\pp<4/3\), frequent negative noise of size
\(\asymp T^{1/\pp-1}\) drives the iterate uphill, while rare positive
compensators preserve conditional centering. With constant probability,
this creates objective height \(\asymp\gamma T^{2/\pp-1}\).
A descending plateau uses that height to support squared gradient
\(a^2\asymp\min\{1,{T^{3/\pp-5/2}}\}\). Restarting the symmetric shocks
from Step~1 keeps the subsequent travel within the plateau. This proves
constant risk for \(\pp\le6/5\) {and the matching power rate for
\(6/5<\pp<4/3\)}, including in dimension one.
}

\textbf{Step 4: Staircase charging.}
{
For \(4/3\le\pp<2\), in the central stepsize range
\(\log(eT)^{-1/2}\le\gamma\sqrt T\le\log(eT)^{1/2}\), centered
asymmetric shocks move the iterate through a smooth staircase with flat
neighborhoods around its nodes. Each shock is followed by a cooldown
that removes residual momentum. The node index has positive drift:
\(\asymp\log T\) packets accumulate height \(\asymp\gamma^2T\log T\).
A single rare negative shock then deposits a denominator of order
\(T^{1/\pp-1/2}\) and places the iterate on a descending plateau with
\[
 {|f'|^2\asymp\gamma\log(eT)\,T^{1/\pp-1/2}.}
\]
The cooldown brings momentum to the plateau gradient, and the remaining
motion stays inside the plateau for a constant fraction of the horizon.
Thus the central range costs at least
\(c\sqrt{\log(eT)}T^{1/\pp-1}\). Steps~1 and~2 cover the smaller and
larger stepsizes. At \(\pp=2\), the deterministic plateau and rare-shock
bounds already give \(cT^{-1/2}\). {Appendix~\ref{app:lower} supplies the
complete constructions and their time budgets.}
}

\section{Related Work}
\label{sec:related-work}

\paragraph{Comparison with optimal heavy-tailed rates.}
\citet[Theorems~2 and~6]{zhang2020adaptive} establish the optimal rate
\(T^{-(\pp-1)/(3\pp-2)}\) for the expected gradient norm under a
central full-vector \(\pp\)-moment noise bound. Our main results control
the stronger second-moment criterion, which also yields a first-moment
upper bound by Cauchy--Schwarz. In this same squared-gradient criterion,
the high-probability clipped-SGD bound of
\citet[Theorem~3.1]{nguyen2023improved} yields an expected rate
\(\wtO(T^{-2(\pp-1)/(3\pp-2)})\): clipping bounds every update,
so a polynomially small failure probability controls its contribution
to the expectation; Appendix~\ref{app:squared-comparison} gives the argument
under our conditional oracle assumptions. Comparing with
Theorem~\ref{thm:lower} shows that Adam is strictly suboptimal throughout
\(1<\pp<2\) under the classical
parameter setting of Section~\ref{sec:setup-momentum}, even after
optimizing its constant base stepsize. At \(\pp=2\), our rate
\(T^{-1/2}\) matches the classical finite-variance benchmark.
Our matching bounds characterize the best performance within that Adam
parameter family.

Foundations include robust stochastic approximation
\citep{nemirovski2009robust,nazin2019algorithms} and adaptive methods
\citep{duchi2011adaptive,ward2019adagrad}. Heavy-tailed analyses cover clipping and normalization
\citep{zhang2020adaptive,gorbunov2020heavytailed,cutkosky2021highprobability,nguyen2023improved,liu2025nonconvex,hubler2025gradient,sun2025revisiting,fradin2025tight},
additional smoothness or noise structure \citep{liu2023breaking,puchkin2024breaking},
unclipped SGD/SGDM \citep{wang2021infinitevariance,fatkhullin2025sgd,liu2026inexpectation},
clipped Adam-Norm/AdaGrad-Norm \citep{chezhegov2025clipping}, AdaGrad for
\(\pp>\tfrac43\) \citep{liu2026adagrad}, normalized preconditioning
\citep{fang2026normalization}, and sign methods \citep{yu2026signbased}.

Adam \citep{kingma2015adam} has convex failure examples
\citep{reddi2018convergence}, alongside convergence and complexity guarantees
for Adam and its variants such as AMSGrad
under suitable second moment or stronger assumptions
\citep{chen2018adamtype,zou2019sufficient,zhou2020adaptive,zhang2022adam,defossez2022simple,wang2023closing,li2023convergence,hong2024convergence,jin2025comprehensive}.

\citet{liu2026adam} and \citet{pang2026adam} analyze Adam with bias correction and
exponential stepsize randomization: coordinatewise with \(\beta_1=\beta_2\) tuned to the horizon,
and scalar squared norm accumulation with coefficients tuned to accuracy,
respectively. Unclipped bounds on distributionally smoothed
\(\ell_1\) and Euclidean stationarity, respectively, vanish for \(\pp>\tfrac43\).
Pang covers \(1<\pp\le2\) by clipping online outputs at a known radius.
\citet{yu2026adamw} study weighted stationarity for AdamW.

\section{Conclusion}
\label{sec:conclusion}

We characterize the heavy tail behavior of unclipped coordinatewise Adam
under the finite-horizon parameter setting in
Section~\ref{sec:setup-momentum}. Chord cancellation and an exact momentum
identity yield uniform upper bounds under conditional \(\pp\)-moment
noise. Explicit scalar trajectories give matching lower bounds for every
constant base stepsize, including the necessary square-root logarithm
for \(4/3\le\pp<2\). For \(L=\Delta_f=1\), fixed \(\sigma>0\), and fixed remaining parameters,
\(\pp=6/5\) exactly separates uniform stationarity decay from constant
minimax risk in every fixed dimension, including one. The finite-variance
endpoint attains the exact rate \(T^{-1/2}\).

\subsection*{Reproducibility statement}
Section~\ref{sec:setup} specifies the objective and oracle assumptions
and the algorithm. Section~\ref{sec:setup-momentum} gives the moment coefficients,
and Section~\ref{sec:main-upper} gives the remaining common setup
for Theorem~\ref{thm:upper} and Proposition~\ref{prop:upper-minimax};
Theorem~\ref{thm:lower} states its parameters for the lower bound.
The appendix proves the expected upper bound in Theorem~\ref{thm:upper}
through the martingale and stopping arguments, and establishes the
stochastic lower bounds through the constructions, trajectory estimates,
and gap completion. The Lean~4 and Mathlib formalization in the
supplementary material covers selected
algebraic identities, centering relations for noise distributions, exponent comparisons, and logarithmic bounds.

\subsection*{Acknowledgments}
This work was supported by Guangdong Provincial Key Laboratory of Artificial
General Intelligence and Large Models (2026B1212010005).

\subsection*{AI use statement}
Generative AI tools assisted with manuscript writing and revision,
literature searches and reference verification, proof writing and checking,
and \LaTeX{} typesetting. The authors take responsibility for the final content.

\bibliographystyle{iclr2027_conference}
\bibliography{references}

\appendix
\section{Quantifiers and Notation}
\label{app:formal}

We use \(f_*\) and \(\Delta_f\) as defined in
Section~\ref{sec:setup-assumptions}.
Conditional expectations at clock \(t\) are taken with respect to the
history sigma-algebra \(\mathscr{F}_{t-1}\).

For Theorem~\ref{thm:upper}, use the moment coefficients specified in
Section~\ref{sec:setup-momentum} and allow every base stepsize \(\gamma>0\).
The remaining parameters

\[
  1<\pp\le2,\qquad L>0,\qquad d\in\mathbb N,\ d\ge1,\qquad
  v>0,\qquad \epsilon\ge0,
  \qquad \sigma\ge0
\]

are fixed independently of \(T\) and \(\gamma\).  Upper bounds hold uniformly
over admissible instances with each prescribed initial gap \(\Delta_f\ge0\).  All constants and horizon thresholds in the energy argument of
Appendices~\ref{app:prelim}--\ref{app:upper} depend only on \((\pp,d,v,\beta_1)\).  They never depend on
\(L\), \(\gamma\), \(\epsilon\), \(\sigma\), \(\Delta_f\), \(T\), \(\mathbf x_0\), the admissible objective or oracle,
a stopping height, or a confidence parameter. In
Appendix~\ref{app:optimization}, constants and horizon thresholds may depend
on all fixed model parameters and the prescribed initial gap. Recall \(\rho_T\) from \eqref{eq:rate-profiles}:
\[
 \rho_T=1+\sigma^2T^{(\frac{2}{\pp}-\frac{3}{2})_+}.
\]
All vector products, quotients, and square roots are coordinatewise.
Theorem~\ref{thm:lower} also uses Section~\ref{sec:setup-momentum}, with
\(L=1\); its assertion is uniform over all \(\gamma>0\).
For \(T\ge2\) and \(0\le t<T\), the positive initial accumulator gives
\begin{equation}
\label{eq:accumulator-floor}
\begin{gathered}
 v_{t,i}\ge\beta_2^{t+1}v\ge\beta_2^Tv\ge\frac{v}{4},
 \qquad
 \beta_2v_{t-1,i}\ge\frac{v}{4},\\
 \sqrt{v_{t,i}}+\epsilon\ge\epsilon+\frac{\sqrt v}{2}>0.
\end{gathered}
\end{equation}
The explicit threshold \(T_{\mathrm u}\) in \eqref{eq:explicit-horizon} satisfies
\(T_{\mathrm u}\ge10\).

All conditional identities below hold almost surely after
conditioning on \(\mathscr{F}_{t-1}\).  The conditional row at clock \(t\) may be any
\(\mathscr{F}_{t-1}\)-measurable function of the completed history, provided that its
conditional mean and conditional \(\pp\)-moment of the full vector satisfy
Assumption~\ref{ass:oracle}.  The rule selecting those rows is fixed before
the run.  The upper proof applies to these predictable conditional laws,
including rows independent of the trajectory when the rule ignores its history.

The effective stepsize is

\begin{equation}
\label{eq:effective-stepsize}
  \lambda_{t,i}
  =\frac{\gamma}{\sqrt{v_{t,i}}+\epsilon}.
\end{equation}

The accumulator recursion also gives
\[
 0\le\frac{g_{t,i}^2}{Tv_{t,i}}\le1.
\]

The auxiliary point that removes the direct first moment recursion is

\begin{equation}
\label{eq:auxiliary-iterate}
  \mathbf z_t
  =\frac{\mathbf x_t-\beta_1\mathbf x_{t-1}}{1-\beta_1}.
\end{equation}

\paragraph{Translation of the initial point.}
For a prescribed \(\mathbf x_0\in\R^d\), translate positions by
\(\mathbf y=\mathbf x-\mathbf x_0\) and evaluate the objective as
\(f(\mathbf x_0+\mathbf y)\).  Translation is a bijection of \(\R^d\), so
\[
 \inf_{\mathbf y}f(\mathbf x_0+\mathbf y)=f_*,\qquad
 f(\mathbf x_0)-\inf_{\mathbf y}f(\mathbf x_0+\mathbf y)=\Delta_f,
\]
and the chain rule gives
\[
 \nabla_{\mathbf y}\bigl(f(\mathbf x_0+\mathbf y)\bigr)
 =\nabla f(\mathbf x_0+\mathbf y).
\]
Thus continuous differentiability and the gradient bound in
Assumption~\ref{ass:smoothness} are preserved.  Transport the oracle policy by adding \(\mathbf x_0\) to each
iterate in its input history and leaving all other history variables
unchanged.  This deterministic, measurable transformation defines a policy
fixed before the run.  On the same probability space, use the same noise
draws and filtration.  Starting the transported instance at zero, induction
in the three updates of Algorithm~\ref{alg:adam} gives
\[
 \mathbf y_t=\mathbf x_t-\mathbf x_0.
\]
The stochastic gradients and both moment states coincide at every clock:
the initial moment states agree, the translated objective and oracle give
identical stochastic gradients, and the two moment recursions therefore
produce identical states.  Their normalized increments preserve the
iterate difference.  This also holds
with the convention for zero denominators.  Conditional unbiasedness and the
moment budget for the full vector are unchanged because the noise and conditioning
sigma-algebra are unchanged.  The gradient norms agree at every clock.
The inverse translation gives a bijection between admissible instances
at the two starting points, preserving their gaps and expected performance.
Thus uniform upper guarantees and individual witnesses for lower bounds
transfer between the two starting points with exactly the same expected
performance.  The constructions for the lower bounds, with \(\Delta_f=1\), may
therefore use \(\mathbf x_0=0\).

The generic objective is denoted by \(f\).  Only the constructive lower bound
uses \(f_T\), meaning a deterministic objective selected for the announced
horizon and fixed before that run.

\section{Exact Momentum Reduction}
\label{app:prelim}

\begin{lemma}[Pathwise momentum reduction]
\label{lem:momentum-identities}
Run Algorithm~\ref{alg:adam} with the moment coefficients in
Section~\ref{sec:setup-momentum}, \(T\ge10\), and \(\gamma>0\).
With \(\boldsymbol\lambda_t\) and \(\mathbf z_t\) defined in
\eqref{eq:effective-stepsize} and \eqref{eq:auxiliary-iterate}, the following
hold pathwise for \(0\le t<T\), \(1\le i\le d\), and every integer endpoint
\(0\le N\le T\), including stopped endpoints:
\begin{equation}
\label{eq:aux-recursion}
 \mathbf z_{t+1}-\mathbf z_t
 =-\boldsymbol\lambda_t\odot g_t
 +\frac{\beta_1}{1-\beta_1}(\boldsymbol\lambda_{t-1}-\boldsymbol\lambda_t)
       \odot\mathbf m_{t-1},
\end{equation}
\begin{equation}
\label{eq:momentum-square-ledger}
 \sum_{t=0}^{N-1}\|\boldsymbol\lambda_t\odot\mathbf m_t\|^2
 +\sum_{t=0}^{N-1}\|\boldsymbol\lambda_{t-1}\odot\mathbf m_{t-1}\|^2
 \le8\sum_{t=0}^{N-1}\|\boldsymbol\lambda_t\odot g_t\|^2,
\end{equation}
\begin{equation}
\label{eq:variation-cap}
 |(\lambda_{t-1,i}-\lambda_{t,i})m_{t-1,i}|
 \le2\gamma\sqrt T\left(\frac{g_{t,i}^2}{Tv_{t,i}}+\frac{2}{T}\right).
\end{equation}
\end{lemma}

\begin{proof}
Iterating the first moment recursion from \(\mathbf m_{-1}=0\) gives
\begin{equation}
\label{eq:momentum-expansion}
 \mathbf m_t=(1-\beta_1)\sum_{k=0}^t\beta_1^{t-k}g_k.
\end{equation}
Since
\(\mathbf x_{t+1}=\mathbf x_t-\boldsymbol\lambda_t\odot\mathbf m_t\),

\[
\begin{aligned}
 \mathbf z_{t+1}
 &=\mathbf x_t-\frac{\boldsymbol\lambda_t\odot\mathbf m_t}
 {1-\beta_1}\\
 &=\mathbf x_t-\frac{\beta_1}{1-\beta_1}\boldsymbol\lambda_t\odot\mathbf m_{t-1}
   -\boldsymbol\lambda_t\odot g_t,
\end{aligned}
\]

whereas the definition \eqref{eq:auxiliary-iterate} gives
\begin{equation}
\label{eq:aux-displacement}
 \mathbf z_t-\mathbf x_t
 =-\frac{\beta_1}{1-\beta_1}\boldsymbol\lambda_{t-1}\odot\mathbf m_{t-1}
 \qquad(0\le t\le T).
\end{equation}
Subtracting proves \eqref{eq:aux-recursion}, including \(t=0\) because
\(\mathbf x_{-1}=\mathbf x_0\) and \(\mathbf m_{-1}=0\).

The accumulator recursion gives
\(v_{\ell,i}\ge\beta_2v_{\ell-1,i}\), so, for \(0\le k\le h<T\),
\begin{equation}
\label{eq:forward-comparison}
 v_{h,i}\ge\beta_2^{h-k}v_{k,i},\qquad
 \lambda_{h,i}\le2\lambda_{k,i},
\end{equation}
where the second bound follows from
\[
 \frac{\lambda_{h,i}}{\lambda_{k,i}}
 \le\beta_2^{-\frac{h-k}{2}}\le\beta_2^{-\frac{T}{2}}<2.
\]

Since \(v_{t,i}\ge g_{t,i}^2/T\), equations
\eqref{eq:momentum-expansion} and \eqref{eq:forward-comparison} give
\begin{equation}
\label{eq:normalized-caps}
\begin{aligned}
 |\lambda_{t,i}g_{t,i}|&\le\gamma\sqrt T,\\
 |\lambda_{t,i}m_{t,i}|
 &\le2(1-\beta_1)\sum_{k=0}^t\beta_1^{t-k}
 |\lambda_{k,i}g_{k,i}|\le2\gamma\sqrt T.
\end{aligned}
\end{equation}

Weighted Cauchy--Schwarz similarly gives

\[
 (\lambda_{t,i}m_{t,i})^2
 \le4(1-\beta_1)\sum_{k=0}^t\beta_1^{t-k}
 (\lambda_{k,i}g_{k,i})^2.
\]

Summing first over \(t<N\) and then reversing the finite sums proves half of
\eqref{eq:momentum-square-ledger}; the shifted sum has the same bound and a
zero initial term.  The proof is pathwise, so a random stopped endpoint is
allowed.

If \(v_{t,i}\ge v_{t-1,i}\), rationalization gives

\[
 \frac{\lambda_{t-1,i}-\lambda_{t,i}}{\lambda_{t-1,i}}
 \le\frac{v_{t,i}-v_{t-1,i}}{v_{t,i}}
 \le\frac{g_{t,i}^2}{Tv_{t,i}}.
\]

If \(v_{t,i}<v_{t-1,i}\), then
\(v_{t,i}\ge\beta_2v_{t-1,i}\) and

\[
 \frac{\lambda_{t,i}-\lambda_{t-1,i}}{\lambda_{t-1,i}}
 \le\beta_2^{-\frac{1}{2}}-1\le\frac{2}{T}.
\]

Taking positive parts in the two cases gives
\begin{align}
 0\le(\lambda_{t-1,i}-\lambda_{t,i})_+
 &\le\lambda_{t-1,i}\frac{g_{t,i}^2}{Tv_{t,i}},
 \label{eq:lambda-down}\\
 0\le(\lambda_{t,i}-\lambda_{t-1,i})_+
 &\le\frac{2}{T}\lambda_{t-1,i}.
 \label{eq:lambda-up}
\end{align}
Multiplying the sum of \eqref{eq:lambda-down} and \eqref{eq:lambda-up} by
\(|m_{t-1,i}|\) and applying \eqref{eq:normalized-caps} proves
\eqref{eq:variation-cap}; at \(t=0\), use \(\mathbf m_{-1}=0\).
\end{proof}

\begin{samepage}
The next lemma controls first moment momentum for the process stopped at
its first crossing of a prescribed function value.  Its estimates hold pathwise.

\begin{lemma}[Descent inequality for the stopped process]
\label{lem:momentum-surcharge}
Under Assumptions~\ref{ass:objective} and~\ref{ass:smoothness}, run
Algorithm~\ref{alg:adam} with the moment coefficients specified in
Section~\ref{sec:setup-momentum}, \(T\ge10\), and \(\gamma>0\).
For \(H\ge\max\{1,L\Delta_f\}\), define the stopping time
\begin{equation}
\label{eq:stopping-time}
 \tau_H=\inf\{1\le t\le T:L(f(\mathbf x_t)-f_*)>H\},
 \qquad \inf\varnothing=T+1.
\end{equation}
Consider the stopped process \((\mathbf x_{n\wedge\tau_H},
\mathbf z_{n\wedge\tau_H})_{n=0}^T\). Pathwise, simultaneously for every
\(0\le n\le T\),

\begin{equation}
\begin{aligned}
 &L\bigl(f(\mathbf z_{n\wedge\tau_H})-f(\mathbf z_0)\bigr)
 \le-L\sum_{t=0}^{n\wedge\tau_H-1}
 \langle\nabla f(\mathbf x_t),\boldsymbol\lambda_t\odot g_t\rangle
 +L^2\sum_{t=0}^{n\wedge\tau_H-1}\|\boldsymbol\lambda_t\odot g_t\|^2
 \\
 &\quad+\frac{128d^2}{(1-\beta_1)^2}(L\gamma\sqrt{T(H+1)}+L^2\gamma^2T)
 \left(1+\sum_{t=0}^{n\wedge\tau_H-1}\sum_{i=1}^{d}\frac{g_{t,i}^2}{Tv_{t,i}}\right).
\end{aligned}
\label{eq:momentum-descent}
\end{equation}
\end{lemma}
\end{samepage}

\begin{proof}
Since \(\mathbf x_t\) is \(\mathscr F_{t-1}\)-measurable, the event
\(\{t<\tau_H\}\) is \(\mathscr F_{t-1}\)-measurable.  The stopped
auxiliary process satisfies, for every \(0\le t<T\),
\[
\begin{aligned}
 \mathbf z_{(t+1)\wedge\tau_H}-\mathbf z_{t\wedge\tau_H}
 &=\one_{\{t<\tau_H\}}\Bigl(-\boldsymbol\lambda_t\odot g_t
 +\frac{\beta_1}{1-\beta_1}
 (\boldsymbol\lambda_{t-1}-\boldsymbol\lambda_t)\odot\mathbf m_{t-1}\Bigr),
\end{aligned}
\]
by \eqref{eq:aux-recursion}.
Fix \(0\le n\le T\) and put \(N=n\wedge\tau_H\).
The stopping rule \eqref{eq:stopping-time}, together with \(L\Delta_f\le H\), gives
\(L(f(\mathbf x_t)-f_*)\le H\) for every \(t<N\).
Lemma~\ref{lem:momentum-identities} applies pathwise to this endpoint.

Smoothness and the finite lower bound imply the gradient bound

\begin{equation}
\label{eq:self-bound-beta1}
 \|\nabla f(\mathbf x)\|^2\le2L(f(\mathbf x)-f_*),
\end{equation}

because the descent inequality gives
\[
 f_*\le f\!\left(\mathbf x-\frac{\nabla f(\mathbf x)}{L}\right)
 \le f(\mathbf x)-\frac{1}{2L}\|\nabla f(\mathbf x)\|^2.
\]
Equations
\eqref{eq:aux-displacement}, \eqref{eq:normalized-caps}, and
\(\|\nabla f(\mathbf z_t)-\nabla f(\mathbf x_t)\|
\le L\|\mathbf z_t-\mathbf x_t\|\) give
\begin{equation}
\label{eq:z-x-bound}
\begin{aligned}
 \|\mathbf z_t-\mathbf x_t\|
 &\le\frac{2\beta_1\gamma\sqrt{dT}}{1-\beta_1},
 &&0\le t\le T,\\
 \|\nabla f(\mathbf z_t)\|
 &\le\sqrt{2H}+\frac{2\beta_1L\gamma\sqrt{dT}}{1-\beta_1},
 &&0\le t<T\wedge\tau_H.
\end{aligned}
\end{equation}
The gradient estimate also uses \eqref{eq:self-bound-beta1} and the stopping rule.

The individual bounds on the sums of squares in the proof of
Lemma~\ref{lem:momentum-identities} and Cauchy--Schwarz over time give

\[
\begin{aligned}
 L\sum_{t=0}^{N-1}|\langle\nabla f(\mathbf z_t)-\nabla f(\mathbf x_t),
       \boldsymbol\lambda_t\odot g_t\rangle|
 &\le\frac{\beta_1L^2}{1-\beta_1}
 \left(\sum_{t=0}^{N-1}\|\boldsymbol\lambda_{t-1}\odot
 \mathbf m_{t-1}\|^2\right)^{\frac{1}{2}}
 \left(\sum_{t=0}^{N-1}\|\boldsymbol\lambda_t\odot
 g_t\|^2\right)^{\frac{1}{2}}\\
 &\le\frac{2\beta_1L^2}{1-\beta_1}\sum_{t=0}^{N-1}
 \|\boldsymbol\lambda_t\odot g_t\|^2.
\end{aligned}
\]

The effective stepsize \eqref{eq:effective-stepsize} gives

\[
 L^2\sum_{t=0}^{N-1}\|\boldsymbol\lambda_t\odot g_t\|^2
 \le L^2\gamma^2T\sum_{t=0}^{N-1}\sum_{i=1}^{d}\frac{g_{t,i}^2}{Tv_{t,i}}.
\]

Summing \eqref{eq:variation-cap} over coordinates yields

\[
 \|(\boldsymbol\lambda_{t-1}-\boldsymbol\lambda_t)\odot\mathbf m_{t-1}\|_1
 \le2\gamma\sqrt T\left(\sum_{i=1}^{d}\frac{g_{t,i}^2}{Tv_{t,i}}+\frac{2d}{T}\right).
\]

Put \(S=\sum_{t=0}^{N-1}\sum_{i=1}^{d}g_{t,i}^2/(Tv_{t,i})\).
Using \eqref{eq:z-x-bound}, \(d\ge1\), \(T\ge1\), and
\(0\le\beta_1<1\), we obtain
\[
 L\sum_{t=0}^{N-1}|\langle\nabla f(\mathbf z_t)-\nabla f(\mathbf x_t),
       \boldsymbol\lambda_t\odot g_t\rangle|
 \le\frac{2d^2}{(1-\beta_1)^2}L^2\gamma^2T(1+S),
\]
\[
\begin{aligned}
 &\frac{\beta_1L}{1-\beta_1}\sum_{t=0}^{N-1}
 |\langle\nabla f(\mathbf z_t),
 (\boldsymbol\lambda_{t-1}-\boldsymbol\lambda_t)\odot\mathbf m_{t-1}\rangle|\\
 &\le\frac{2\beta_1L\gamma\sqrt T}{1-\beta_1}
 \left(\sqrt{2H}+\frac{2\beta_1L\gamma\sqrt{dT}}{1-\beta_1}\right)(S+2d)\\
 &\le\frac{d^2}{(1-\beta_1)^2}
 \bigl(6L\gamma\sqrt{T(H+1)}+8L^2\gamma^2T\bigr)(1+S).
\end{aligned}
\]
Squaring the coordinatewise bound in \eqref{eq:variation-cap} and using
\(0\le g_{t,i}^2/(Tv_{t,i})\le1\) gives
\[
\begin{aligned}
 &\frac{\beta_1^2L^2}{(1-\beta_1)^2}\sum_{t=0}^{N-1}
 \|(\boldsymbol\lambda_{t-1}-\boldsymbol\lambda_t)\odot\mathbf m_{t-1}\|^2\\
 &\le\frac{8\beta_1^2}{(1-\beta_1)^2}L^2\gamma^2TS
 +\frac{32\beta_1^2}{(1-\beta_1)^2}L^2\gamma^2d\\
 &\le\frac{32d^2}{(1-\beta_1)^2}L^2\gamma^2T(1+S).
\end{aligned}
\]
Consequently,
\begin{align}
 &L\sum_{t=0}^{N-1}|\langle\nabla f(\mathbf z_t)-\nabla f(\mathbf x_t),
       \boldsymbol\lambda_t\odot g_t\rangle|\notag\\
 &\quad+\frac{\beta_1L}{1-\beta_1}\sum_{t=0}^{N-1}
 |\langle\nabla f(\mathbf z_t),
 (\boldsymbol\lambda_{t-1}-\boldsymbol\lambda_t)\odot\mathbf m_{t-1}\rangle|\notag\\
 &\quad+\frac{\beta_1^2L^2}{(1-\beta_1)^2}\sum_{t=0}^{N-1}
 \|(\boldsymbol\lambda_{t-1}-\boldsymbol\lambda_t)\odot\mathbf m_{t-1}\|^2\notag\\
 &\quad\le\frac{d^2}{(1-\beta_1)^2}
 \bigl(6L\gamma\sqrt{T(H+1)}+42L^2\gamma^2T\bigr)(1+S)\notag\\
 &\quad\le \frac{128d^2}{(1-\beta_1)^2}
 \bigl(L\gamma\sqrt{T(H+1)}+L^2\gamma^2T\bigr)(1+S).
\label{eq:momentum-surcharge}
\end{align}
Finally, smoothness along the stopped
auxiliary process gives
\[
\begin{aligned}
 &L\bigl(f(\mathbf z_{(t+1)\wedge\tau_H})
          -f(\mathbf z_{t\wedge\tau_H})\bigr)\\
 &\quad\le\one_{\{t<\tau_H\}}\Bigl(
 -L\langle\nabla f(\mathbf z_t),\boldsymbol\lambda_t\odot g_t\rangle
 +L^2\|\boldsymbol\lambda_t\odot g_t\|^2\\
 &\qquad+\frac{\beta_1L}{1-\beta_1}
 \langle\nabla f(\mathbf z_t),
 (\boldsymbol\lambda_{t-1}-\boldsymbol\lambda_t)\odot\mathbf m_{t-1}\rangle\\
 &\qquad+\frac{\beta_1^2L^2}{(1-\beta_1)^2}
 \|(\boldsymbol\lambda_{t-1}-\boldsymbol\lambda_t)\odot\mathbf m_{t-1}\|^2\Bigr).
\end{aligned}
\]
Using \(\nabla f(\mathbf z_t)=\nabla f(\mathbf x_t)+
(\nabla f(\mathbf z_t)-\nabla f(\mathbf x_t))\), sum over \(0\le t<n\).
The left side telescopes to
\(L(f(\mathbf z_{n\wedge\tau_H})-f(\mathbf z_0))\), while the right side
contains precisely the updates \(t<N\).  Applying
\eqref{eq:momentum-surcharge} proves \eqref{eq:momentum-descent}.
When \(\tau_H\le n\), the sum includes the update at \(t=\tau_H-1\)
that produces the first crossing.  All estimates hold on every path for
each \(n\), hence simultaneously for \(0\le n\le T\).
The argument uses realized normalized squares throughout.
\end{proof}

\section{Formal Statement and Proof of the Expected Upper Bound}
\label{app:upper}

\begin{theorem}[Formal statement of Theorem~\ref{thm:upper}]
\label{thm:upper-formal}
Fix \(1<\pp\le2\), an integer \(d\ge1\), \(L>0\), \(v>0\),
and \(\epsilon\ge0\). Under Assumptions~\ref{ass:objective}--\ref{ass:oracle},
run Algorithm~\ref{alg:adam} from any \(\mathbf x_0\in\R^d\).
Use the moment coefficients specified in Section~\ref{sec:setup-momentum}.
There are \(C_E,T_{\mathrm u}>0\), depending only on
\((\pp,d,v,\beta_1)\), such that, for every \(\Delta_f,\sigma\ge0\) and every integer
\(T\ge T_{\mathrm u}\), every \(\gamma>0\) gives the following bound,
uniformly over all admissible objectives and oracle policies with initial
gap \(\Delta_f\) and noise budget \(\sigma^{\pp}\):
\begin{equation}
\label{eq:upper-all-gamma}
\begin{aligned}
 &\frac{1}{T}\sum_{t=0}^{T-1}\E\bigl[\|\nabla f(\mathbf x_t)\|^2\bigr]
 \le\frac{2C_E(1+L\Delta_f)}{\sqrt T}
 \left(\epsilon+\sqrt{dv}+\sqrt2\sigma T^{\frac{1}{\pp}-\frac12}\right)\\
 &\quad\times
 \left(\rho_T+L\gamma\sqrt T+\frac{1}{L\gamma\sqrt T}\right)
 \log^2\!\bigl(eT(2+L\Delta_f+\sigma^2)(1+L\gamma\sqrt T)^2\bigr)\\
 &\quad+\frac{4C_E^2(1+L\Delta_f)^2}{T}
 \left(\rho_T+L\gamma\sqrt T+\frac{1}{L\gamma\sqrt T}\right)^2\\
 &\quad\times\log^4\!\bigl(eT(2+L\Delta_f+\sigma^2)(1+L\gamma\sqrt T)^2\bigr).
\end{aligned}
\end{equation}
Here \(\rho_T\) is defined in \eqref{eq:rate-profiles}.
The constants \(T_{\mathrm u}\) and \(C_E\) are specified in
\eqref{eq:explicit-horizon} and \eqref{eq:explicit-energy-moment-constant}.
\end{theorem}

The upper proof has one conditional one-dimensional ingredient and one
global stopping argument.  First moment momentum enters only through
Lemma~\ref{lem:momentum-surcharge}.

\begin{samepage}
\subsection{Chord cancellation}

\begin{lemma}[Chord cancellation and deposit inequality]
\label{lem:chord}
For \(T\ge2\), fix a clock \(0\le t<T\) and a coordinate \(i\), and condition on the
predictable history.  Expectations in this lemma and its proof are with
respect to the resulting fixed one-dimensional probability law.  The accumulator satisfies
\(\beta_2v_{t-1,i}\ge\tfrac{v}{4}\).  Let \(h\ge0\), \(g=h+\xi\),
\(\E\left[\xi\right]=0\), and \(m=\E\left[|\xi|^\pp\right]<\infty\).  Write

\begin{equation}
\label{eq:chord-functions}
 D(z)=\sqrt{\beta_2v_{t-1,i}+\frac{z^2}{T}}+\epsilon,
 \qquad W(z)=\frac{z}{D(z)},
 \qquad Q(z)=\frac{z^2}{T\beta_2v_{t-1,i}+z^2}.
\end{equation}

Then

\begin{equation}
\label{eq:chord}
 [W(h)-\E\left[W(g)\right]]_+^2
 \le\frac{Cm}{D(h)}
 \E\left[|g|^{2-\pp}Q(g)\right].
\end{equation}
\end{lemma}
\end{samepage}

\begin{proof}
Differentiating the response \(W\) in \eqref{eq:chord-functions} gives
\begin{equation}
\label{eq:W-derivatives}
\begin{aligned}
 W'(z)&=\frac{\frac{\beta_2v_{t-1,i}}{\sqrt{\beta_2v_{t-1,i}+\frac{z^2}{T}}}+\epsilon}
 {(\sqrt{\beta_2v_{t-1,i}+\frac{z^2}{T}}+\epsilon)^2},\\
 |W''(z)|&\le
 \frac{C}{\sqrt T(\sqrt{\beta_2v_{t-1,i}}+\epsilon+\frac{|z|}{\sqrt T})^2}.
\end{aligned}
\end{equation}

Here \(\beta_2v_{t-1,i}\ge\tfrac{v}{4}>0\) ensures positive denominators.
Thus \(W'\) is positive, even, and nonincreasing on \([0,\infty)\).
For \(\ell<h<u\), let \(r=h-\ell\), \(s=u-h\), and let

\begin{equation}
\label{eq:chord-secants}
 S_-=\frac{W(h)-W(\ell)}{r},\qquad
 S_+=\frac{W(u)-W(h)}{s}.
\end{equation}

We first prove the deterministic secant estimate

\begin{equation}
\label{eq:two-secant}
 D(h)(S_--S_+)_+^2
 \le C(r^{\pp-1}+s^{\pp-1})
 \left\{
 \frac{|\ell|^{2-\pp}Q(\ell)}{r}+
 \frac{|u|^{2-\pp}Q(u)}{s}
 \right\}.
\end{equation}

Put \(Z=\max\{|\ell|,u\}\).  The right side of
\eqref{eq:two-secant} is at least a fixed multiple of \(Q(Z)\).
Indeed, if \(Z=u\), then \(u\ge s\) and

\[
 s^{\pp-1}\frac{u^{2-\pp}Q(u)}{s}
 =\left(\frac {u}{s}\right)^{2-\pp}Q(u)\ge Q(u).
\]

If \(Z=|\ell|\), necessarily \(\ell<0\), and
\(|\ell|\le r\le2|\ell|\).  Hence

\[
 r^{\pp-1}\frac{|\ell|^{2-\pp}Q(\ell)}{r}
 =\left(\frac{|\ell|}{r}\right)^{2-\pp}Q(\ell)
 \ge2^{\pp-2}Q(\ell).
\]

Suppose first that \(Z\le\sqrt{T\beta_2v_{t-1,i}}\).  The secant slopes in \eqref{eq:chord-secants} are
averages of \(W'\) over subintervals of \([-Z,Z]\).  Therefore
\eqref{eq:W-derivatives} gives

\[
 |S_--S_+|
 \le2Z\sup_{|z|\le Z}|W''(z)|
 \le\frac{CZ}{\sqrt T(\sqrt{\beta_2v_{t-1,i}}+\epsilon)^2}.
\]

Since \(h\le Z\), \(D(h)\le C(\sqrt{\beta_2v_{t-1,i}}+\epsilon)\), and
\(\beta_2v_{t-1,i}\ge \tfrac{v}{4}\),

\[
 D(h)(S_--S_+)^2
 \le\frac{CZ^2}{T(\sqrt{\beta_2v_{t-1,i}}+\epsilon)^3}
 \le C\frac{Z^2}{T\beta_2v_{t-1,i}+Z^2}
 =CQ(Z).
\]

Suppose next that \(Z>\sqrt{T\beta_2v_{t-1,i}}\). The definition of \(Q\) in
\eqref{eq:chord-functions} gives \(Q(Z)>\tfrac{1}{2}\), while
\(S_+\ge0\).  We claim that \(D(h)S_-\le2\).  If \(\ell\ge0\),
then \(D(h)\ge D(\ell)\) and

\[
 D(h)S_-
 =\frac{h-\frac{\ell D(h)}{D(\ell)}}{h-\ell}\le1.
\]

If \(\ell=-z\) with \(z\ge h\), then \(D(z)\ge D(h)\) and

\[
 D(h)S_-
 =\frac{h+\frac{zD(h)}{D(z)}}{h+z}\le1.
\]

Finally, if \(\ell=-z\) with \(0<z<h\), direct squaring gives
\(zD(h)\le hD(z)\), and hence

\[
 D(h)S_-
 =\frac{h+\frac{zD(h)}{D(z)}}{h+z}\le2.
\]

Consequently,

\[
 D(h)(S_--S_+)_+^2
 \le D(h)S_-^2
 \le\frac{4}{D(h)}
 \le C Q(Z),
\]

where the last constant is uniform because
\(D(h)\ge\sqrt{v/4}+\epsilon\).  This proves
\eqref{eq:two-secant}.

Let \(\nu\) be the conditional law of \(g\) at the fixed history.  The measures

\begin{equation}
\label{eq:chord-mixture-measures}
 \dd\lambda_-(\ell)=(h-\ell)_+\dd\nu(\ell),\qquad
 \dd\lambda_+(u)=(u-h)_+\dd\nu(u)
\end{equation}

have the same mass because \(\int z\,\dd\nu(z)=h\).  If that common mass is
zero, then \(g=h\) almost surely and the result is immediate.  Otherwise,
pair the measures in \eqref{eq:chord-mixture-measures} by their normalized product.  Giving the pair
\((\ell,u)\) total mixture weight

\[
 \frac{r+s}{rs}\,
 \frac{\dd\lambda_-(\ell)\dd\lambda_+(u)}
 {\lambda_-(\R)}
\]

and then placing weights \(s/(r+s)\) and \(r/(r+s)\) on
\(\ell\) and \(u\), respectively, reproduces \(\nu\) away from its
possible atom at \(h\).  That atom is represented by the degenerate law at
\(h\).  On one nondegenerate chord, the Jensen loss, its \(\pp\)-moment mass,
and its deposit mass are, respectively,

\[
 \frac{rs}{r+s}(S_--S_+),\qquad
 \frac{rs}{r+s}(r^{\pp-1}+s^{\pp-1}),
\]

\[
 \frac{rs}{r+s}\left\{
 \frac{|\ell|^{2-\pp}Q(\ell)}{r}+
 \frac{|u|^{2-\pp}Q(u)}{s}
 \right\}.
\]

After integration against the preceding mixture, the second quantity is
exactly \(\E\left[|g-h|^\pp\right]=m\), while the third is at most
\(\E\left[|g|^{2-\pp}Q(g)\right]\), with the missing nonnegative contribution coming
only from a possible atom at \(h\).  Multiplying
\eqref{eq:two-secant} by \((rs/(r+s))^2\), taking square roots, and applying
the inequality for positive parts before Cauchy--Schwarz with respect to the
mixing measure gives

\[
 \sqrt{D(h)}[W(h)-\E\left[W(g)\right]]_+
 \le C\sqrt m\,
 \left(\E\left[|g|^{2-\pp}Q(g)\right]\right)^{\frac{1}{2}}.
\]

Squaring proves \eqref{eq:chord}, with \(D\) and \(Q\) as defined in
\eqref{eq:chord-functions}. The \(\pp\)-moment is spent exactly once.
\end{proof}

The constant in Lemma~\ref{lem:chord} can be chosen independently of
\(\epsilon\ge0\).  To record its numerical value, put
\(w(z)=\sqrt{\beta_2v_{t-1,i}+z^2/T}\).  Direct differentiation gives
\[
 |W''(z)|
 =\frac{|z|\left(3\beta_2v_{t-1,i}w(z)+\beta_2v_{t-1,i}\epsilon+2\epsilon w(z)^2\right)}
 {T w(z)^3(w(z)+\epsilon)^3}
 \le\frac{3}{\sqrt T\,D(z)^2}.
\]
In the case of small \(Z\) in \eqref{eq:two-secant}, let
\(b_0=\sqrt{\beta_2v_{t-1,i}}+\epsilon\).  Since \(D(h)\le2b_0\),
\[
 D(h)(S_--S_+)^2
 \le\frac{72Z^2}{Tb_0^3}
 \le\frac{288}{\sqrt v}Q(Z).
\]
The product on the right of \eqref{eq:two-secant}, before its constant,
is at least \(\tfrac{Q(Z)}{2}\).  In the case of large \(Z\),
\(D(h)(S_--S_+)_+^2\le4/D(h)
\le(16/\sqrt v)Q(Z)\).
The mixture argument preserves the resulting secant constant.  Thus the coefficient in \eqref{eq:chord} can be taken as
\(\frac{2^{11}}{\sqrt v}\).
\subsection{Deposits, martingale control, and the stopping argument}

Replacing the current random gradient by its conditional mean gives the
predictable accumulator

\begin{equation}
\label{eq:predictable-accumulator}
 \bar v_{t,i}=\beta_2v_{t-1,i}
 +\frac{\left(\nabla f(\mathbf x_t)\right)_i^2}{T}.
\end{equation}

We use the potential \(L(f-f_*)\) and define the adaptive energy of the true gradients

\begin{equation}
\label{eq:adaptive-gradient-energy}
 \mathcal A_N
 =\sum_{t=0}^{N-1}\sum_{i=1}^d
 L\gamma
 \frac{\left(\nabla f(\mathbf x_t)\right)_i^2}{\sqrt{\bar v_{t,i}}+\epsilon}.
\end{equation}

For fixed model parameters and initial gap, with \(T\ge1\) and \(\gamma>0\),
define the deterministic energy scale
\begin{equation}
\label{eq:energy-scale}
\begin{aligned}
 \mathcal E_T(\gamma,\delta)
 ={}&(1+L\Delta_f)(1+L\gamma\sqrt T\rho_T+L^2\gamma^2T)\\
 &\times\log^2\!\left(
 \frac{eT(2+L\Delta_f+\sigma^2)(1+L\gamma\sqrt T)^2}{\delta}\right),
 \qquad 0<\delta\le1.
\end{aligned}
\end{equation}
Here \(\rho_T\) is defined in \eqref{eq:rate-profiles}.
The scale \(\mathcal E_T\) controls both the stopping height and the
adaptive energy \(\mathcal A_T\) in \eqref{eq:adaptive-gradient-energy};
its value at \(\delta=1\) controls the energy moments.

\paragraph{Explicit constants and threshold.}
\label{app:explicit-horizon}
The stopping argument uses one coefficient, depending only on
\((\pp,d,v,\beta_1)\):
\begin{equation}
\label{eq:stopping-constant}
\begin{aligned}
 C_{\mathrm{stop}}
 ={}&1+\left[7+\log\left(6+\frac{8\beta_1^2d}{(1-\beta_1)^2}\right)\right]\Biggl\{\\
 &\quad\frac{2^{25}d}{\sqrt v}
 \left[16d\left(1+\log\left(1+\frac{1}{v}\right)\right)
 +1+\frac{8}{1-2^{2-2\pp}}\right]\\
 &\quad+32d\left(1+\log\left(1+\frac{1}{v}\right)\right)\\
 &\quad+4\sqrt d\left(1+\sqrt{136+128\log\left(1+\frac{1}{v}\right)}\right)
 \left(1+\sqrt{2+\frac{8\beta_1^2d}{(1-\beta_1)^2}}\right)\\
 &\quad+\frac{128d^2}{(1-\beta_1)^2}
 \left[1+32d\left(1+\log\left(1+\frac{1}{v}\right)\right)\right]
 \\
 &\qquad\times\left(3+2\sqrt{2+\frac{8\beta_1^2d}{(1-\beta_1)^2}}\right)\Biggr\},
\end{aligned}
\end{equation}
The height and energy tail coefficients are
\begin{equation}
\label{eq:tail-constants}
 K=16(1+C_{\mathrm{stop}})^2,
 \qquad K_E=16C_{\mathrm{stop}}(1+\sqrt K).
\end{equation}
The corresponding horizon threshold and energy moment coefficient are
\begin{equation}
\label{eq:explicit-horizon}
 T_{\mathrm u}=\left\lceil\max\left\{
 10,\;24\cdot2^{12}\cdot16^\pp,\;K
 \right\}\right\rceil,
\end{equation}
\begin{equation}
\label{eq:explicit-energy-moment-constant}
 C_E=K_E\max_{q\in\{1,2,\frac{\pp}{\pp-1}\}}
 \left(\int_0^\infty(1+u)^{2q}e^{-u}\,\dd u\right)^{\frac{1}{q}}.
\end{equation}
The integral is finite for every \(\pp>1\).  Neither \(T_{\mathrm u}\)
nor \(C_E\) depends on \(L\), the base stepsize, damping, noise scale, or initial gap.

\begin{proposition}[Uniform stopped energy and moment bounds]
\label{prop:energy}
Suppose \(T\ge T_{\mathrm u}\) and \(\gamma>0\).
For \(H\ge\max\{1,L\Delta_f\}\) and \(0<\delta<1\), let \(\tau_H\)
be the stopping time in \eqref{eq:stopping-time}. Use the energy
\(\mathcal A_N\) from \eqref{eq:adaptive-gradient-energy}, its deterministic
scale \(\mathcal E_T\) from \eqref{eq:energy-scale},
\(C_{\mathrm{stop}}\) from \eqref{eq:stopping-constant},
\((K,K_E)\) from \eqref{eq:tail-constants}, and \(\rho_T\) from
\eqref{eq:rate-profiles}.
With probability at least \(1-\delta\), simultaneously for all \(0\le n<T\),
\begin{equation}
\label{eq:stopped-energy}
\begin{aligned}
 &L\bigl(f(\mathbf z_{\min\{n+1,\tau_H\}})-f_*\bigr)
 +\frac{1}{16}\mathcal A_{\min\{n+1,\tau_H\}}\\
 &\quad\le L\Delta_f+C_{\mathrm{stop}}L\gamma\sqrt T
 (\rho_T+\sqrt H+L\gamma\sqrt T)
 \log\frac{eT(1+H+\sigma^2)}{\delta}.
\end{aligned}
\end{equation}
The objective height and energy satisfy
\begin{align}
 \Pp\!\left(
 \max_{0\le t\le T}\{L(f(\mathbf x_t)-f_*)\}
 >K\mathcal E_T(\gamma,\delta)
 +\frac{8\beta_1^2dL^2\gamma^2T}{(1-\beta_1)^2}+2
 \right)&\le\delta,
 \label{eq:height-tail}\\
 \Pp\!\left(\mathcal A_T>K_E\mathcal E_T(\gamma,\delta)\right)&\le\delta.
 \label{eq:energy-tail}
\end{align}
With \(C_E\) from \eqref{eq:explicit-energy-moment-constant},
\[
 \|\mathcal A_T\|_{L^q}\le C_E\mathcal E_T(\gamma,1),
 \qquad q\in\left\{1,2,\frac{\pp}{\pp-1}\right\}.
\]
All statements hold for every \(L>0\), \(\Delta_f\ge0\), and \(\gamma>0\)
with the same constants and horizon threshold.
\end{proposition}

\begin{proof}
First suppose \(\sigma>0\).
If \(\sigma=0\), the conditional moment assumption implies
\(\xi_t=0\) almost surely at every clock.  In that case the
conditional biases, martingale differences, and every realized noise square vanish.
Set the deposit and its conditional mean \((U_t,P_t)\) in
\eqref{eq:low-amplitude-deposit} to zero, omit the dyadic split, and use
the pathwise EMA bound directly.  This gives the asserted estimates with
\(\rho_T=1\), as defined in \eqref{eq:rate-profiles}.

To estimate the conditional normalization bias, fix \(t<T\) and a coordinate
\(i\). The accumulator satisfies
\[
 \beta_2v_{t-1,i}\ge\beta_2^{t+1}v
 \ge\beta_2^Tv\ge\frac{v}{4},
\]
so Lemma~\ref{lem:chord} applies conditionally with predictable accumulator
argument \(\beta_2v_{t-1,i}\). Apply it directly when
\(\left(\nabla f(\mathbf x_t)\right)_i\ge0\), and reflect the gradient
and noise when \(\left(\nabla f(\mathbf x_t)\right)_i<0\).
Using \(W\) from \eqref{eq:chord-functions} and \(\bar v_{t,i}\) from
\eqref{eq:predictable-accumulator}, oddness of \(W\) and evenness of the
fraction for the current squared gradient give
\[
\begin{aligned}
 &\left[
 \frac{\left(\nabla f(\mathbf x_t)\right)_i^2}{\sqrt{\bar v_{t,i}}+\epsilon}
 -\E\left[
 \frac{\left(\nabla f(\mathbf x_t)\right)_i g_{t,i}}{\sqrt{v_{t,i}}+\epsilon}
 \,\middle|\,\mathscr F_{t-1}\right]\right]_+^2\\
 &\quad\le\frac{2^{11}\left(\nabla f(\mathbf x_t)\right)_i^2}
 {\sqrt v\left(\sqrt{\bar v_{t,i}}+\epsilon\right)}
 \E\left[|\xi_{t,i}|^\pp\,\middle|\,\mathscr F_{t-1}\right]
 \E\left[|g_{t,i}|^{2-\pp}\frac{g_{t,i}^2}{Tv_{t,i}}
 \,\middle|\,\mathscr F_{t-1}\right].
\end{aligned}
\]
When \(\left(\nabla f(\mathbf x_t)\right)_i\ne0\), Young's inequality
yields
\begin{equation}
\label{eq:conditional-bias-before-split}
\begin{aligned}
 &\left[
 (1-2^{-12})\frac{\left(\nabla f(\mathbf x_t)\right)_i^2}
 {\sqrt{\bar v_{t,i}}+\epsilon}
 -\E\left[
 \frac{\left(\nabla f(\mathbf x_t)\right)_i g_{t,i}}{\sqrt{v_{t,i}}+\epsilon}
 \,\middle|\,\mathscr F_{t-1}\right]\right]_+\\
 &\quad\le\frac{2^{21}}{\sqrt v}
 \E\left[|\xi_{t,i}|^\pp\,\middle|\,\mathscr F_{t-1}\right]
 \E\left[|g_{t,i}|^{2-\pp}\frac{g_{t,i}^2}{Tv_{t,i}}
 \,\middle|\,\mathscr F_{t-1}\right].
\end{aligned}
\end{equation}
If \(\left(\nabla f(\mathbf x_t)\right)_i=0\), the left side is zero,
so the same bound holds.

To absorb the bias when the predictable gradient is large, reflection reduces to
\(h>0\).  Write
\(m=\E\left[|\xi|^\pp\,\middle|\,\mathscr{F}_{t-1}\right]\).
On \(|\xi|\le\tfrac{h}{2}\), every point between \(h\) and \(h+\xi\)
has denominator at least \(\tfrac{D(h)}{2}\).  The numerical derivative
bound above, Taylor's formula, and
\[
 \E\left[|\xi|^2\one_{\{|\xi|\le\frac{h}{2}\}}
 \,\middle|\,\mathscr{F}_{t-1}\right]\le h^{2-\pp}m,
 \qquad D(h)\ge\frac{h}{\sqrt T}
\]
give
\[
 \E\left[
 |W(h+\xi)-W(h)-W'(h)\xi|
 \one_{\{|\xi|\le\frac{h}{2}\}}
 \,\middle|\,\mathscr{F}_{t-1}\right]
 \le6mh^{-\pp}W(h).
\]
On the complementary event, oddness and monotonicity imply
\[
 |W(h+\xi)|\le W(h)\left(1+\frac{|\xi|}{h}\right),
 \qquad hW'(h)\le W(h).
\]
Conditional Markov and the bound
\[
 \E\left[|\xi|\one_{\{|\xi|>\frac{h}{2}\}}
 \,\middle|\,\mathscr{F}_{t-1}\right]
 \le2^{\pp-1}h^{1-\pp}m
\]
show that the complementary remainder is at most
\(3\cdot2^\pp mh^{-\pp}W(h)\le12mh^{-\pp}W(h)\).
Subtracting the centered linear term and combining the two pieces yields
\[
 |W(h)-\E\left[W(h+\xi)\,\middle|\,\mathscr{F}_{t-1}\right]|
 \le24mh^{-\pp}W(h).
\]

If
\(\left|\left(\nabla f(\mathbf x_t)\right)_i\right|>
\sigma T^{1/\pp}/16\), the preceding estimate gives
\[
\begin{aligned}
 &\left|
 \frac{\left(\nabla f(\mathbf x_t)\right)_i^2}{\sqrt{\bar v_{t,i}}+\epsilon}
 -\E\left[
 \frac{\left(\nabla f(\mathbf x_t)\right)_i g_{t,i}}{\sqrt{v_{t,i}}+\epsilon}
 \,\middle|\,\mathscr F_{t-1}\right]\right|\\
 &\quad\le\frac{24\cdot16^\pp}{T}
 \frac{\left(\nabla f(\mathbf x_t)\right)_i^2}{\sqrt{\bar v_{t,i}}+\epsilon}
 \le2^{-12}\frac{\left(\nabla f(\mathbf x_t)\right)_i^2}
 {\sqrt{\bar v_{t,i}}+\epsilon},
\end{aligned}
\]
provided \(T\ge24\cdot2^{12}\cdot16^\pp\), as required in
\eqref{eq:explicit-horizon}. Thus the left side of
\eqref{eq:conditional-bias-before-split} is zero in this range.
If \(\left|\left(\nabla f(\mathbf x_t)\right)_i\right|\le
\sigma T^{1/\pp}/16\), decompose its right side into dyadic bins
\(2^k<|g_{t,i}|\le2^{k+1}\), with \(k\in\mathbb Z\).
On each bin, \(|g_{t,i}|^{2-\pp}\le2^{1+k(2-\pp)}\).
When \(2^k>\sigma T^{1/\pp}\), the bin also implies
\(|\xi_{t,i}|>2^{k-3}\). Using the conditional moment bound gives
\begin{equation}
\label{eq:dyadic-bias}
\begin{aligned}
 &\left[
 (1-2^{-12})\frac{\left(\nabla f(\mathbf x_t)\right)_i^2}
 {\sqrt{\bar v_{t,i}}+\epsilon}
 -\E\left[
 \frac{\left(\nabla f(\mathbf x_t)\right)_i g_{t,i}}{\sqrt{v_{t,i}}+\epsilon}
 \,\middle|\,\mathscr F_{t-1}\right]\right]_+\\
 &\quad\le\frac{2^{22}}{\sqrt v}
 \E\left[|\xi_{t,i}|^\pp\,\middle|\,\mathscr F_{t-1}\right]
 \sum_{k=-\infty}^{\lfloor\log_2(\sigma T^{\frac{1}{\pp}})\rfloor}2^{k(2-\pp)}\\
 &\qquad\times\E\left[
 \frac{g_{t,i}^2}{Tv_{t,i}}\one_{\{2^k<|g_{t,i}|\le2^{k+1}\}}
 \,\middle|\,\mathscr F_{t-1}\right]\\
 &\qquad+\frac{2^{22}\sigma^\pp}{\sqrt v}
 \sum_{k=\lfloor\log_2(\sigma T^{\frac{1}{\pp}})\rfloor+1}^{\infty}2^{k(2-\pp)}
 \Pp\!\left(|\xi_{t,i}|>2^{k-3}\,\middle|\,\mathscr F_{t-1}\right).
\end{aligned}
\end{equation}
This holds for every predictable \(\left(\nabla f(\mathbf x_t)\right)_i\),
including the range in which its left side is zero.

To aggregate \eqref{eq:dyadic-bias}, we use the moment bound for the full vector

\begin{equation}
\label{eq:marginal-budget}
 \sum_{i=1}^d\E\left[|\xi_{t,i}|^\pp\,\middle|\,\mathscr{F}_{t-1}\right]
 \le d^{1-\frac{\pp}{2}}\E\left[\|\xi_t\|^\pp\,\middle|\,\mathscr{F}_{t-1}\right]
 \le d^{1-\frac{\pp}{2}}\sigma^\pp.
\end{equation}

Collect the realized contributions at low amplitudes and their conditional mean in

\begin{equation}
\label{eq:low-amplitude-deposit}
\begin{aligned}
 U_t&=
 \frac{1}{d^{1-\frac{\pp}{2}}\sigma^2T^{\frac{2}{\pp}-1}}
 \sum_{i=1}^d\E\left[|\xi_{t,i}|^\pp\,\middle|\,\mathscr{F}_{t-1}\right]\\
 &\quad\times
 \sum_{k=-\infty}^{\lfloor\log_2(\sigma T^{\frac{1}{\pp}})\rfloor}2^{k(2-\pp)}\frac{g_{t,i}^2}{Tv_{t,i}}
 \one_{\{2^k<|g_{t,i}|\le2^{k+1}\}},\\
 P_t&=\E\left[U_t\,\middle|\,\mathscr{F}_{t-1}\right].
\end{aligned}
\end{equation}

For each coordinate at most one dyadic bin is active.  Moreover, for every
\(i\),

\[
 \E\left[|\xi_{t,i}|^\pp\,\middle|\,\mathscr{F}_{t-1}\right]\le
 \E\left[\|\xi_t\|^\pp\,\middle|\,\mathscr{F}_{t-1}\right]\le\sigma^\pp.
\]

Hence
\eqref{eq:marginal-budget}, \(g_{t,i}^2/(Tv_{t,i})\le1\), and
\(2^{k(2-\pp)}\le \sigma^{2-\pp}T^{\frac{2}{\pp}-1}\), applied to
\eqref{eq:low-amplitude-deposit}, show that \(0\le U_t\le1\). They also show
pathwise that, for every \(N\le T\),

\begin{equation*}
 \sum_{t=0}^{N-1}U_t\le\sum_{t=0}^{N-1}\sum_{i=1}^{d}\frac{g_{t,i}^2}{Tv_{t,i}}.
\end{equation*}

For any adapted \(Y_t\in[0,1]\), with
\(R_t=\E\left[Y_t\,\middle|\,\mathscr{F}_{t-1}\right]\), convexity of \(y\mapsto e^{-y}\) on \([0,1]\) gives

\[
 \E\left[e^{-Y_t}\,\middle|\,\mathscr{F}_{t-1}\right]
 \le1-(1-e^{-1})R_t
 \le e^{-(1-e^{-1})R_t}.
\]

\[
 \exp\left\{(1-e^{-1})\sum_{t=0}^{N-1}R_t-\sum_{t=0}^{N-1}Y_t\right\},
 \qquad 0\le N\le T,
\]

is a nonnegative supermartingale starting from one. Stopping it at its
first crossing and applying Markov's inequality, then taking
\((Y_t,R_t)=(U_t,P_t)\) from \eqref{eq:low-amplitude-deposit}, gives

\begin{equation}
\label{eq:hazard}
 \Pp\left(
 \sum_{t=0}^{N-1}P_t>4\sum_{t=0}^{N-1}U_t+8u
 \text{ for some }N\le T\right)\le e^{-u}.
\end{equation}

The realized deposits from the current squared gradients satisfy the pathwise EMA potential

\begin{equation}
\label{eq:ema-potential}
 \sum_{t=0}^{N-1}\sum_{i=1}^{d}\frac{g_{t,i}^2}{Tv_{t,i}}
 \le2d+\sum_{i=1}^d
 \log\left(1+\frac{\sum_{t=0}^{N-1}g_{t,i}^2}{Tv}\right).
\end{equation}

Indeed, the accumulator update gives

\[
 \frac{g_{t,i}^2}{Tv_{t,i}}\le
 \log\frac{v_{t,i}}{\beta_2v_{t-1,i}}.
\]

Summation telescopes the accumulator logarithms,
\(-N\log\beta_2\le2\), and
\(v_{N-1,i}\le v+T^{-1}\sum_{t=0}^{N-1}g_{t,i}^2\), proving
\eqref{eq:ema-potential}.  If every update \(t<N\) starts below height \(H\),
\eqref{eq:self-bound-beta1} gives \(\|\nabla f(\mathbf x_t)\|^2\le2H\).
Together with \((h+\xi)^2\le2h^2+2\xi^2\), this yields

\begin{equation}
\label{eq:stopped-Q}
 \sum_{t=0}^{N-1}\sum_{i=1}^{d}\frac{g_{t,i}^2}{Tv_{t,i}}
 \le2d+d\log\left(1+\frac{4H}{v}
 +\frac{2}{Tv}\sum_{s=0}^{T-1}\|\xi_s\|^2\right).
\end{equation}

The expected average squared noise need not be finite when \(\pp<2\), but
subadditivity at exponent \(\tfrac{\pp}{2}\le1\), including equality when \(\pp=2\),
followed by the tower property, gives

\begin{equation}
\label{eq:noise-energy}
 \E\left[\left(\frac{1}{T}\sum_{t=0}^{T-1}\|\xi_t\|^2\right)^{\frac{\pp}{2}}\right]
 \le T^{-\frac{\pp}{2}}\sum_{t=0}^{T-1}\E\left[\|\xi_t\|^\pp\right]
 \le\sigma^\pp T^{1-\frac{\pp}{2}}.
\end{equation}

Fix \(H\ge\max\{1,L\Delta_f\}\).
By Markov's inequality, outside an event of probability at most
\(\tfrac{\delta}{16}\),
\[
 \frac{1}{T}\sum_{t=0}^{T-1}\|\xi_t\|^2
 \le\sigma^2T^{\frac{2}{\pp}-1}
 \left(\frac{16}{\delta}\right)^{\frac{2}{\pp}}.
\]
Since \(T\ge10\),
\[
\begin{aligned}
 \log\frac{16}{\delta}
 &\le\log\frac{eT(1+H+\sigma^2)}{\delta},\\
 \log\left(1+\frac{1}{T}\sum_{t=0}^{T-1}\|\xi_t\|^2\right)
 &\le3\log\frac{eT(1+H+\sigma^2)}{\delta}.
\end{aligned}
\]
Using
\[
\begin{aligned}
 &1+\frac{4H}{v}+\frac{2}{Tv}\sum_{t=0}^{T-1}\|\xi_t\|^2
 \le\left(1+\frac{4}{v}\right)(1+H)
 \left(1+\frac{1}{T}\sum_{t=0}^{T-1}\|\xi_t\|^2\right)
\end{aligned}
\]
in \eqref{eq:stopped-Q} gives, simultaneously for all prefixes whose
updates start below height \(H\),
\begin{equation}
\label{eq:stopped-square-bound}
\begin{aligned}
 &\sum_{t=0}^{N-1}\sum_{i=1}^{d}\frac{g_{t,i}^2}{Tv_{t,i}}
 \le d\left(6+\log\left(1+\frac{4}{v}\right)\right)
 \log\frac{eT(1+H+\sigma^2)}{\delta}\\
 &\quad\le32d\left(1+\log\left(1+\frac{1}{v}\right)\right)
 \log\frac{eT(1+H+\sigma^2)}{\delta}.
\end{aligned}
\end{equation}
Apply \eqref{eq:hazard} to the deposit \(U_t\) in \eqref{eq:low-amplitude-deposit} and to
\(d^{-1}\sum_{i=1}^{d} g_{t,i}^2/(Tv_{t,i})\), each with \(u=\log(16/\delta)\).
The three events jointly fail with probability at most
\(\tfrac{3\delta}{16}\).  On their intersection, simultaneously for
all such stopped prefixes,
\begin{equation*}
\begin{aligned}
 &\sum_{t=0}^{N-1}P_t
 \le8\left[16d\left(1+\log\left(1+\frac{1}{v}\right)\right)+1\right]
 \log\frac{eT(1+H+\sigma^2)}{\delta},\\
 &\sum_{t=0}^{N-1}\sum_{i=1}^{d}\E\left[\frac{g_{t,i}^2}{Tv_{t,i}}\,\middle|\,\mathscr{F}_{t-1}\right]
 \le8d\left[17+16\log\left(1+\frac{1}{v}\right)\right]
 \log\frac{eT(1+H+\sigma^2)}{\delta}.
\end{aligned}
\end{equation*}

By the definition of \(P_t\) in \eqref{eq:low-amplitude-deposit}, the sum over the low bins
in \eqref{eq:dyadic-bias}, before its outer coefficient, is exactly
\[
\begin{aligned}
 &d^{1-\frac{\pp}{2}}\sigma^2T^{\frac{2}{\pp}-1}\sum_{t=0}^{N-1}P_t\\
 &\quad\le8d\sigma^2T^{\frac{2}{\pp}-1}
 \left[16d\left(1+\log\left(1+\frac{1}{v}\right)\right)+1\right]
 \log\frac{eT(1+H+\sigma^2)}{\delta}.
\end{aligned}
\]
For the high bins, conditional Markov and the budget for the full vector give
\[
\begin{aligned}
 \sum_{i=1}^{d}2^{k(2-\pp)}\Pp\!\left(|\xi_{t,i}|>2^{k-3}
 \,\middle|\,\mathscr{F}_{t-1}\right)
 &\le2^{3\pp+k(2-2\pp)}\sum_{i=1}^{d}
 \E\left[|\xi_{t,i}|^\pp\,\middle|\,\mathscr{F}_{t-1}\right]\\
 &\le d\sigma^\pp2^{6+k(2-2\pp)}.
\end{aligned}
\]
The geometric sum converges because \(\pp>1\). For \(\sigma>0\),
\[
 \sum_{k=\lfloor\log_2(\sigma T^{\frac{1}{\pp}})\rfloor+1}^{\infty}
 2^{k(2-2\pp)}
 \le\frac{T^{\frac{2}{\pp}-2}}{\sigma^{2\pp-2}(1-2^{2-2\pp})}.
\]
After summing over at most \(T\) clocks, the scale factors for the low and high bins
are controlled by \(\rho_T\) from \eqref{eq:rate-profiles}:
\[
 \frac{\sigma^2T^{\frac{2}{\pp}-1}}{\sqrt T}
 =\sigma^{2\pp}\sqrt T\frac{T^{\frac{2}{\pp}-2}}{\sigma^{2\pp-2}}
 =\sigma^2T^{\frac{2}{\pp}-\frac{3}{2}}\le\rho_T.
\]
Since \(\log(eT(1+H+\sigma^2)/\delta)\ge1\), summing
\eqref{eq:dyadic-bias} and multiplying by \(L\gamma\) gives the accumulated
bound on the conditional bias, in terms of \(\mathcal A_N\) from
\eqref{eq:adaptive-gradient-energy}:
\begin{equation}
\label{eq:bias-sum}
\begin{aligned}
 &(1-2^{-12})\mathcal A_N
 -L\gamma\sum_{t=0}^{N-1}\E\left[
 \sum_{i=1}^{d}
 \frac{\left(\nabla f(\mathbf x_t)\right)_i g_{t,i}}{\sqrt{v_{t,i}}+\epsilon}
 \,\middle|\,\mathscr F_{t-1}\right]\\
 &\quad\le\frac{2^{25}dL\gamma\sqrt T\rho_T}{\sqrt v}
 \log\frac{eT(1+H+\sigma^2)}{\delta}\\
 &\qquad\times
 \left[16d\left(1+\log\left(1+\frac{1}{v}\right)\right)
 +1+\frac{8}{1-2^{2-2\pp}}\right].
\end{aligned}
\end{equation}
On the same event, this holds for every stopped prefix, including
large predictable gradients, for which the positive remainder is zero.
The dyadic bins indexed by \(k\in\mathbb Z\) cover all positive sample
magnitudes for every \(\sigma>0\).

Let \(Z_t\) be the normalized gradient alignment, including the potential
scale \(L\), and let \(\Delta_t\) be its centered fluctuation:

\begin{equation}
\label{eq:normalized-martingale}
\begin{aligned}
 Z_t&=L\gamma\sum_{i=1}^{d}
 \frac{\left(\nabla f(\mathbf x_t)\right)_ig_{t,i}}
 {\sqrt{\beta_2v_{t-1,i}+\frac{g_{t,i}^2}{T}}+\epsilon},\\
 \Delta_t&=\E\left[Z_t\,\middle|\,\mathscr{F}_{t-1}\right]-Z_t.
\end{aligned}
\end{equation}

The stopping rule \eqref{eq:stopping-time} makes \(\{t<\tau_H\}\)
\(\mathscr{F}_{t-1}\)-measurable, so the centered increment \(\Delta_t\)
in \eqref{eq:normalized-martingale}, multiplied by
\(\one_{\{t<\tau_H\}}\), is a martingale difference.  On this stopped
region, current normalization, Cauchy--Schwarz over coordinates, and
\eqref{eq:self-bound-beta1} give

\begin{equation}
\label{eq:martingale-data}
\begin{gathered}
 |Z_t|\le L\gamma\sqrt{2dHT},\qquad
 |\Delta_t|\le2L\gamma\sqrt{2dHT},\\
 \E\left[\Delta_t^2\,\middle|\,\mathscr{F}_{t-1}\right]
 \le2L^2\gamma^2TH\sum_{i=1}^{d}\E\left[\frac{g_{t,i}^2}{Tv_{t,i}}\,\middle|\,\mathscr{F}_{t-1}\right].
\end{gathered}
\end{equation}

If a conditionally centered variable \(X\) satisfies
\(|X|\le R\) and
\(V_X=\E\left[X^2\,\middle|\,\mathscr{F}_{t-1}\right]\), expansion of the exponential gives, for
\(0\le\lambda<\tfrac{3}{R}\),

\[
 \E\left[e^{\lambda X}\,\middle|\,\mathscr{F}_{t-1}\right]
 \le\exp\left\{\frac{\lambda^2 V_X}
 {2(1-\frac{\lambda R}{3})}\right\}.
\]

Iteration, Markov's inequality, optimization in \(\lambda\), and application
to both signs yield

\begin{equation}
\label{eq:freedman}
\begin{aligned}
 &\Pp\left(
 \left|\sum_{t=0}^{n-1}X_t\right|>b,\
 \sum_{t=0}^{n-1}\E\left[X_t^2\,\middle|\,\mathscr{F}_{t-1}\right]\le F\right)\\
 &\qquad\le2\exp\left(-\frac{b^2}{2F+\frac{2Rb}{3}}\right).
\end{aligned}
\end{equation}

On the event where the predictable deposits are bounded for all prefixes, the variance and increment
bounds in \eqref{eq:martingale-data} are
\[
\begin{aligned}
 F&=16dL^2\gamma^2TH\left[17+16\log\left(1+\frac{1}{v}\right)\right]
 \log\frac{eT(1+H+\sigma^2)}{\delta},\\
 R&=2L\gamma\sqrt{2dHT}.
\end{aligned}
\]
Apply \eqref{eq:freedman} to
\(X_t=\one_{\{t<\tau_H\}}\Delta_t\).  For
\(N=\min\{n+1,\tau_H\}\), its prefix sum at the deterministic
endpoint \(n+1\) is exactly \(\sum_{t=0}^{N-1}\Delta_t\).
Take
\[
 w=\log\frac{8T}{\delta}
 \le2\log\frac{eT(1+H+\sigma^2)}{\delta}.
\]
The deviation
\[
\begin{aligned}
 \sqrt{2Fw}+\frac{2Rw}{3}
 &\le4L\gamma\sqrt{dTH}
 \left(1+\sqrt{136+128\log\left(1+\frac{1}{v}\right)}\right)\\
 &\quad\times\log\frac{eT(1+H+\sigma^2)}{\delta}
\end{aligned}
\]
makes the right side of \eqref{eq:freedman} at most
\(2e^{-w}=\tfrac{\delta}{4T}\).  A union bound over the \(T\) endpoints
therefore adds failure probability at most \(\tfrac{\delta}{4}\).
Thus, with total failure probability at most \(\tfrac{7\delta}{16}\),
\begin{equation}
\label{eq:martingale-sum}
\begin{aligned}
 \left|\sum_{t=0}^{N-1}\Delta_t\right|
 &\le4L\gamma\sqrt{dTH}
 \left(1+\sqrt{136+128\log\left(1+\frac{1}{v}\right)}\right)\\
 &\quad\times\log\frac{eT(1+H+\sigma^2)}{\delta}
\end{aligned}
\end{equation}
simultaneously for all stopped prefixes.  The conditional variance is
controlled through the bounded normalized scalar.

For the stopped endpoint \(N=\min\{n+1,\tau_H\}\), every update \(t<N\)
starts below height \(H\),
including the update that may produce the first crossing.
The centering identity \eqref{eq:normalized-martingale} gives
\[
 Z_t=\E\left[Z_t\,\middle|\,\mathscr F_{t-1}\right]-\Delta_t.
\]
Using \eqref{eq:momentum-descent} at time \(n+1\), the bound on normalized squares, and
\(L(f(\mathbf z_0)-f_*)=L(f(\mathbf x_0)-f_*)=L\Delta_f\), we obtain
\[
\begin{aligned}
 &L\bigl(f(\mathbf z_N)-f_*\bigr)\\
 &\quad\le L\Delta_f-\sum_{t=0}^{N-1}
 \E\left[Z_t\,\middle|\,\mathscr F_{t-1}\right]
 +\sum_{t=0}^{N-1}\Delta_t
 +L^2\gamma^2\sum_{t=0}^{N-1}\sum_{i=1}^{d}\frac{g_{t,i}^2}{v_{t,i}}\\
 &\qquad+\frac{128d^2}{(1-\beta_1)^2}
 (L\gamma\sqrt{T(H+1)}+L^2\gamma^2T)\\
 &\qquad\quad\times
 \left(1+\sum_{t=0}^{N-1}\sum_{i=1}^{d}\frac{g_{t,i}^2}{Tv_{t,i}}\right).
\end{aligned}
\]
On the joint event above, \eqref{eq:stopped-square-bound} and
\(\log(eT(1+H+\sigma^2)/\delta)\ge1\) give
\[
\begin{aligned}
 &1+\sum_{t=0}^{N-1}\sum_{i=1}^{d}\frac{g_{t,i}^2}{Tv_{t,i}}
 \le\left[1+32d\left(1+\log\left(1+\frac{1}{v}\right)\right)\right]
 \log\frac{eT(1+H+\sigma^2)}{\delta}.
\end{aligned}
\]
Combining this with \(\sqrt{H+1}\le2\sqrt H\),
\eqref{eq:bias-sum}, and \eqref{eq:martingale-sum}, using
\(\rho_T\) from \eqref{eq:rate-profiles}, gives
\begin{equation}
\label{eq:stopped-energy-expanded}
\begin{aligned}
 &L\bigl(f(\mathbf z_N)-f_*\bigr)+(1-2^{-12})\mathcal A_N
 \le L\Delta_f+L\gamma\sqrt T
 \log\frac{eT(1+H+\sigma^2)}{\delta}\,\Biggl\{\\
 &\qquad\frac{2^{25}d\rho_T}{\sqrt v}
 \left[16d\left(1+\log\left(1+\frac{1}{v}\right)\right)
 +1+\frac{8}{1-2^{2-2\pp}}\right]\\
 &\qquad+4\sqrt{dH}
 \left(1+\sqrt{136+128\log\left(1+\frac{1}{v}\right)}\right)\\
 &\qquad+32dL\gamma\sqrt T
 \left(1+\log\left(1+\frac{1}{v}\right)\right)\\
 &\qquad+\frac{128d^2}{(1-\beta_1)^2}
 \left[1+32d\left(1+\log\left(1+\frac{1}{v}\right)\right)\right]
 \left(2\sqrt H+L\gamma\sqrt T\right)\Biggr\}.
\end{aligned}
\end{equation}
The definition of \(C_{\mathrm{stop}}\) in \eqref{eq:stopping-constant}
dominates each coefficient of \(\rho_T\), \(\sqrt H\), and
\(L\gamma\sqrt T\) in \eqref{eq:stopped-energy-expanded}.
Since \(1-2^{-12}\ge1/16\) and the joint failure probability is at most
\(7\delta/16<\delta\), this proves \eqref{eq:stopped-energy}.
At \(\sigma=0\), the pathwise deposit and momentum bounds give
\eqref{eq:stopped-energy-expanded} directly.

The displacement identity and normalized caps give
\(\|\mathbf z_t-\mathbf x_t\|\le \frac{2\beta_1\gamma\sqrt{dT}}{1-\beta_1}\).
Smoothness and the gradient bound imply that, whenever
\(\|\mathbf u-\mathbf w\|\le \frac{2\beta_1\gamma\sqrt{dT}}{1-\beta_1}\),
\begin{equation}
\label{eq:height-transfer}
 L(f(\mathbf u)-f_*)\le2L(f(\mathbf w)-f_*)+\frac{4\beta_1^2dL^2\gamma^2T}{(1-\beta_1)^2}.
\end{equation}
Indeed, the descent inequality bounds the left side by
\[
 L(f(\mathbf w)-f_*)
 +\frac{2\beta_1L\gamma\sqrt{2dTL(f(\mathbf w)-f_*)}}{1-\beta_1}
 +\frac{2\beta_1^2dL^2\gamma^2T}{(1-\beta_1)^2},
\]
and Young's inequality gives the display.

Using the energy scale \(\mathcal E_T\) in \eqref{eq:energy-scale}, set
\begin{equation}
\label{eq:stopping-height}
 H_\delta=K\mathcal E_T(\gamma,\delta)
 +\frac{8\beta_1^2dL^2\gamma^2T}{(1-\beta_1)^2}+2.
\end{equation}
By \eqref{eq:tail-constants}, \(K\ge1\). Since the logarithm is at least one,
the height \eqref{eq:stopping-height} is at least
\(\max\{1,L\Delta_f\}\). To compare its logarithm uniformly in the initial gap
and base stepsize, the profile \(\rho_T\) in \eqref{eq:rate-profiles} gives,
for \(T\ge1\),
\[
\begin{gathered}
 \rho_T\le(1+\sigma^2)\sqrt T,\\
 (1+L\Delta_f)(1+L\gamma\sqrt T\rho_T+L^2\gamma^2T)
 \le(1+L\Delta_f)(1+\sigma^2)(1+L\gamma\sqrt T)^2\sqrt T\\
 \hfill\le(2+L\Delta_f+\sigma^2)^2(1+L\gamma\sqrt T)^2\sqrt T.
\end{gathered}
\]
Since \(T\ge K\), \(L^2\gamma^2T\le(1+L\Delta_f)(1+L\gamma\sqrt T\rho_T+L^2\gamma^2T)\),
and \(\log\bigl(eT(2+L\Delta_f+\sigma^2)(1+L\gamma\sqrt T)^2/\delta\bigr)\ge1\),
\[
\begin{aligned}
 1+H_\delta+\sigma^2
 &\le\left(6+\frac{8\beta_1^2d}{(1-\beta_1)^2}\right)(2+L\Delta_f+\sigma^2)^2(1+L\gamma\sqrt T)^2T^{\frac{3}{2}}\\
 &\quad\times
 \left[\log\frac{eT(2+L\Delta_f+\sigma^2)(1+L\gamma\sqrt T)^2}{\delta}\right]^2.
\end{aligned}
\]
Taking logarithms and using \(\log u\le u\) for \(u>0\) gives
\begin{equation*}
\begin{aligned}
 \log\frac{eT(1+H_\delta+\sigma^2)}{\delta}
 &\le\left[7+\log\left(6+\frac{8\beta_1^2d}{(1-\beta_1)^2}\right)\right]\\
 &\quad\times\log\frac{eT(2+L\Delta_f+\sigma^2)(1+L\gamma\sqrt T)^2}{\delta}.
\end{aligned}
\end{equation*}
Indeed, apart from the logarithm of the square and
\(\log\left(6+\frac{8\beta_1^2d}{(1-\beta_1)^2}\right)\), the terms are at most
\(\tfrac{5}{2}\log\bigl(eT(2+L\Delta_f+\sigma^2)(1+L\gamma\sqrt T)^2/\delta\bigr)\).
The logarithm of the square is at most twice the same
logarithm, which gives the stated coefficient.
In particular, the comparison constant does not depend on \(K\),
\(\Delta_f\), \(\gamma\), or \(\sigma\).

The height definition \eqref{eq:stopping-height} and the scale
\eqref{eq:energy-scale} give
\[
 \sqrt{H_\delta}
 \le\left(\sqrt K+
 \sqrt{2+\frac{8\beta_1^2d}{(1-\beta_1)^2}}\right)
 \sqrt{\mathcal E_T(\gamma,\delta)}.
\]
Indeed, \(\mathcal E_T(\gamma,\delta)\ge1+L^2\gamma^2T\).
The same definition gives the bounds
\[
\begin{aligned}
 &(1+L\Delta_f+L\gamma\sqrt T\rho_T+L^2\gamma^2T)
 \log^2\!\left(\frac{eT(2+L\Delta_f+\sigma^2)(1+L\gamma\sqrt T)^2}{\delta}\right)
 \le\mathcal E_T(\gamma,\delta),\\
 &L\gamma\sqrt T\sqrt{\mathcal E_T(\gamma,\delta)}
 \log\frac{eT(2+L\Delta_f+\sigma^2)(1+L\gamma\sqrt T)^2}{\delta}
 \le\mathcal E_T(\gamma,\delta).
\end{aligned}
\]
For the second inequality, square both sides and use
\(L^2\gamma^2T\le(1+L\Delta_f)(1+L\gamma\sqrt T\rho_T+L^2\gamma^2T)\).
Together with the logarithm comparison above, these inequalities bound
the right side of \eqref{eq:stopped-energy-expanded} at \(H=H_\delta\)
by \(C_{\mathrm{stop}}(1+\sqrt K)\mathcal E_T(\gamma,\delta)\).
The coefficient follows directly from \eqref{eq:stopping-constant} and
\[
\begin{aligned}
 \sqrt{2+\frac{8\beta_1^2d}{(1-\beta_1)^2}}+\sqrt K
 &\le\left(1+\sqrt{2+\frac{8\beta_1^2d}{(1-\beta_1)^2}}\right)(1+\sqrt K),\\
 1+2\sqrt{2+\frac{8\beta_1^2d}{(1-\beta_1)^2}}+2\sqrt K
 &\le\left(3+2\sqrt{2+\frac{8\beta_1^2d}{(1-\beta_1)^2}}\right)(1+\sqrt K).
\end{aligned}
\]
Thus, on the same event as \eqref{eq:stopped-energy-expanded},
\[
 L\bigl(f(\mathbf z_N)-f_*\bigr)+\frac{1}{16}\mathcal A_N
 \le C_{\mathrm{stop}}(1+\sqrt K)\mathcal E_T(\gamma,\delta),
 \qquad N=\min\{n+1,\tau_{H_\delta}\}.
\]
If the stopping time \eqref{eq:stopping-time} at height
\eqref{eq:stopping-height} satisfies \(\tau_{H_\delta}\le T\), then
\eqref{eq:height-transfer} at the crossing implies
\[
\begin{aligned}
 L\bigl(f(\mathbf z_{\tau_{H_\delta}})-f_*\bigr)
 &>\frac{H_\delta}{2}-\frac{2\beta_1^2dL^2\gamma^2T}{(1-\beta_1)^2}\\
 &>\frac{K}{2}\mathcal E_T(\gamma,\delta).
\end{aligned}
\]
Apply the stopped estimate, which holds for all prefixes, at \(n=T-1\).  Its left side is
at least the preceding quantity, whereas its right side has the upper
bound just proved. The choice of \(K\) in \eqref{eq:tail-constants}
makes these bounds incompatible because
\[
 \frac{K}{2}-C_{\mathrm{stop}}(1+\sqrt K)
 =8+11C_{\mathrm{stop}}+4C_{\mathrm{stop}}^2>0.
\]
There is consequently no crossing on the event where the stopped estimate holds, which
proves \eqref{eq:height-tail}.  Taking the endpoint \(N=T\) on that
same event and dropping \(L(f(\mathbf z_T)-f_*)\ge0\) proves
\eqref{eq:energy-tail}, with exactly
\(K_E=16C_{\mathrm{stop}}(1+\sqrt K)\), as in \eqref{eq:tail-constants}.

For the energy \(\mathcal A_T\) in \eqref{eq:adaptive-gradient-energy},
we pass from the tail to moments using the deterministic scale
\eqref{eq:energy-scale}. Its baseline logarithm is at least one, so
\[
 \mathcal E_T(\gamma,e^{-u})
 \le\mathcal E_T(\gamma,1)(1+u)^2,
 \qquad u\ge0.
\]
Setting \(\delta=e^{-u}\) in \eqref{eq:energy-tail} therefore gives
\[
 \Pp\!\left(\mathcal A_T>
 K_E\mathcal E_T(\gamma,1)(1+u)^2\right)\le e^{-u},
 \qquad u\ge0,
\]
where the bound at \(u=0\) is automatic. Equivalently,
\(\mathcal A_T\) is stochastically dominated by
\(K_E\mathcal E_T(\gamma,1)(1+E)^2\), where \(E\) has density
\(e^{-u}\) on \([0,\infty)\). Layer-cake integration gives
\[
\begin{aligned}
 \|\mathcal A_T\|_{L^q}
 &\le K_E\mathcal E_T(\gamma,1)
 \left(\int_0^\infty(1+u)^{2q}e^{-u}\,\dd u\right)^{\frac{1}{q}}\\
 &\le C_E\mathcal E_T(\gamma,1)
\end{aligned}
\]
for each of the three exponents specified in
\eqref{eq:explicit-energy-moment-constant}.
\end{proof}

\subsection{Removing preconditioning}

\begin{lemma}[Conversion to ordinary squared gradient]
\label{lem:depre}
For the gradient energy \(\mathcal A_T\) in \eqref{eq:adaptive-gradient-energy}, pathwise,
\begin{equation}
\label{eq:depre-path}
\begin{aligned}
 &\frac{1}{T}\sum_{t=0}^{T-1}\|\nabla f(\mathbf x_t)\|^2
 \le\frac{2\mathcal A_T}{L\gamma T}
 \left(\epsilon+\sqrt{dv+\frac{2}{T}\sum_{s=0}^{T-1}\|\xi_s\|^2}\right)
 +\frac{4\mathcal A_T^2}{L^2\gamma^2T^2}.
\end{aligned}
\end{equation}
\end{lemma}

\begin{proof}
Unrolling the second moment recursion, dropping its weights, and using
\((h+\xi)^2\le2h^2+2\xi^2\) in the predictable accumulator
\eqref{eq:predictable-accumulator} gives
\[
 \sum_{i=1}^{d}\bar v_{t,i}
 \le dv+\frac{1}{T}\sum_{s=0}^{T-1}
 \left(3\|\nabla f(\mathbf x_s)\|^2+2\|\xi_s\|^2\right).
\]
The energy definition \eqref{eq:adaptive-gradient-energy} therefore yields
\[
\begin{aligned}
 &\frac{1}{T}\sum_{t=0}^{T-1}\|\nabla f(\mathbf x_t)\|^2
 \le\frac{\mathcal A_T}{L\gamma T}
 \left(\epsilon+\sqrt{dv+\frac{1}{T}\sum_{s=0}^{T-1}
 \left(3\|\nabla f(\mathbf x_s)\|^2+2\|\xi_s\|^2\right)}\right).
\end{aligned}
\]
Separating the gradient contribution from the square root and applying
Young's inequality gives
\[
 \frac{\sqrt3\mathcal A_T}{L\gamma T}
 \sqrt{\frac{1}{T}\sum_{t=0}^{T-1}\|\nabla f(\mathbf x_t)\|^2}
 \le\frac{1}{2T}\sum_{t=0}^{T-1}\|\nabla f(\mathbf x_t)\|^2
 +\frac{3\mathcal A_T^2}{2L^2\gamma^2T^2}.
\]
Combining these inequalities yields
\[
\begin{aligned}
 &\frac{1}{T}\sum_{t=0}^{T-1}\|\nabla f(\mathbf x_t)\|^2
 \le\frac{2\mathcal A_T}{L\gamma T}
 \left(\epsilon+\sqrt{dv+\frac{2}{T}\sum_{s=0}^{T-1}\|\xi_s\|^2}\right)
 +\frac{3\mathcal A_T^2}{L^2\gamma^2T^2}.
\end{aligned}
\]
Enlarging the quadratic coefficient from three to four proves
\eqref{eq:depre-path}.
\end{proof}

\begin{proof}[Proof of Theorem~\ref{thm:upper-formal}]
For every \(L>0\), \(\Delta_f\ge0\), \(T\ge T_{\mathrm u}\), and \(\gamma>0\),
Proposition~\ref{prop:energy}, with \(\mathcal A_T\) from
\eqref{eq:adaptive-gradient-energy}, \(\mathcal E_T\) from
\eqref{eq:energy-scale}, and \(C_E\) from
\eqref{eq:explicit-energy-moment-constant}, gives
\[
 \|\mathcal A_T\|_{L^q}\le C_E\mathcal E_T(\gamma,1),
 \qquad q\in\left\{1,2,\frac{\pp}{\pp-1}\right\}.
\]
The noise moment bound \eqref{eq:noise-energy} implies
\[
\begin{aligned}
 &\left\|\left(\frac{1}{T}\sum_{t=0}^{T-1}\|\xi_t\|^2\right)^{\frac12}\right\|_{L^\pp}
 =\left(\E\left[\left(\frac{1}{T}\sum_{t=0}^{T-1}\|\xi_t\|^2\right)^{\frac{\pp}{2}}\right]\right)^{\frac{1}{\pp}}
 \le\sigma T^{\frac{1}{\pp}-\frac{1}{2}}.
\end{aligned}
\]
Take expectations in \eqref{eq:depre-path}, and use
\[
 \sqrt{dv+\frac{2}{T}\sum_{t=0}^{T-1}\|\xi_t\|^2}
 \le\sqrt{dv}+\sqrt2
 \left(\frac{1}{T}\sum_{t=0}^{T-1}\|\xi_t\|^2\right)^{\frac12}.
\]
H\"older's inequality with conjugate exponents
\(\pp/(\pp-1)\) and \(\pp\) gives
\[
 \E\left[\mathcal A_T
 \left(\frac{1}{T}\sum_{t=0}^{T-1}\|\xi_t\|^2\right)^{\frac12}\right]
 \le C_E\mathcal E_T(\gamma,1)\sigma T^{\frac1\pp-\frac12}.
\]
The first and second energy moments, after expanding the scale
\eqref{eq:energy-scale} with \(\rho_T\) from \eqref{eq:rate-profiles}, yield
\begin{equation*}
\begin{aligned}
 &\frac{1}{T}\sum_{t=0}^{T-1}\E\bigl[\|\nabla f(\mathbf x_t)\|^2\bigr]
 \le\frac{2C_E(1+L\Delta_f)}{\sqrt T}
 \left(\epsilon+\sqrt{dv}+\sqrt2\sigma T^{\frac{1}{\pp}-\frac{1}{2}}\right)
 \left(\rho_T+L\gamma\sqrt T+\frac{1}{L\gamma\sqrt T}\right)\\
 &\quad\times
 \left[\log\!\left(eT(2+L\Delta_f+\sigma^2)(1+L\gamma\sqrt T)^2\right)\right]^2\\
 &\quad+\frac{4C_E^2(1+L\Delta_f)^2}{T}
 \left(\rho_T+L\gamma\sqrt T+\frac{1}{L\gamma\sqrt T}\right)^2
 \left[\log\!\left(eT(2+L\Delta_f+\sigma^2)(1+L\gamma\sqrt T)^2\right)\right]^4.
\end{aligned}
\end{equation*}
This proves \eqref{eq:upper-all-gamma}, with \(T_{\mathrm u}\) and \(C_E\)
specified in \eqref{eq:explicit-horizon} and
\eqref{eq:explicit-energy-moment-constant}.
For fixed parameters, the inequality
\[
\begin{aligned}
 &\log\!\bigl(eT(2+L\Delta_f+\sigma^2)(1+L\gamma\sqrt T)^2\bigr)\\
 &\qquad\le[2+\log(2+L\Delta_f+\sigma^2)]
 \log\!\bigl(eT(1+L\gamma\sqrt T)\bigr)
\end{aligned}
\]
holds uniformly over \(\gamma>0\). Absorbing the fixed coefficients into
\(\mathcal O\) yields \eqref{eq:upper-order} and proves Theorem~\ref{thm:upper}.
\end{proof}

\section{Formal Statements and Proofs of Proposition~\ref{prop:upper-minimax} and Corollary~\ref{cor:simple-stepsize}}
\label{app:optimization}

This section gives stepsizes attaining the rates in
\eqref{eq:minimax-upper-main}.
We use the adaptive energy \(\mathcal A_N\) from
\eqref{eq:adaptive-gradient-energy}, the effective stepsizes
\eqref{eq:effective-stepsize}, and the stopping time
\eqref{eq:stopping-time}.  The estimates below are uniform over admissible
objectives and predictable oracle policies with the prescribed initial gap.
Constants and horizon thresholds in this section may depend on the fixed
parameters \((\pp,d,v,\epsilon,\beta_1,L,\sigma,\Delta_f)\).
In moment estimates, the generic constant \(C\) may also depend on the
fixed moment order.

{
\begin{proposition}[Formal statement of Proposition~\ref{prop:upper-minimax}]
\label{prop:upper-minimax-formal}
Fix \(1<\pp\le2\), \(d\ge1\), \(L,v,\sigma>0\), \(\epsilon\ge0\),
\(0\le\beta_1<1\), and \(\Delta_f\ge0\).
Under Assumptions~\ref{ass:objective}--\ref{ass:oracle}, use
\(\beta_2=1-1/T\) and the initialization in Algorithm~\ref{alg:adam}.
There exist \(C,T_0>0\), depending only on these fixed parameters,
such that for every integer \(T\ge T_0\), a constant base stepsize
depending only on the fixed parameters and \(T\) gives
\begin{equation}
\label{eq:optimized-rate-main}
 \frac1T\sum_{t=0}^{T-1}\E\|\nabla f(\mathbf x_t)\|^2
 \le C\begin{cases}
  {1},&{1<\pp\le\frac65},\\[1mm]
  T^{\frac3\pp-\frac52},&\frac65<\pp<\frac43,\\[1mm]
  \sqrt{\log(eT)}\,T^{\frac1\pp-1},&\frac43\le\pp<2,\\[1mm]
  T^{-1/2},&\pp=2.
 \end{cases}
\end{equation}
uniformly over all such instances.
For \(\pp>6/5\), the stepsize can be chosen as in
Corollary~\ref{cor:simple-stepsize-formal}.
\end{proposition}
}

\subsection{Stopped deposits and maximal concentration}
\label{app:optimized-deposits}

The following estimates retain the amplitude weights in the conditional
bias and control every stopped prefix on one probability event.

{
For \(u\ge0\), \(H\ge\max\{1,L\Delta_f\}\), and \(0\le n\le T\),
put \(N=n\wedge\tau_H\), as in Lemma~\ref{lem:momentum-surcharge}.
The indicator \(\one_{\{t<\tau_H\}}\) is predictable, and
\(\|\nabla f(\mathbf x_t)\|^2\le2H\) on \(\{t<\tau_H\}\), by
\eqref{eq:self-bound-beta1}.

We first record two maximal exponential inequalities.
For an adapted sequence \(0\le Y_t\le1\), the chord inequality
\(e^y\le1+(e-1)y\), \(0\le y\le1\), shows that
\[
 \exp\left(\sum_{t<n}Y_t
 -(e-1)\sum_{t<n}
       \E[Y_t\mid\mathscr F_{t-1}]\right)
\]
is a nonnegative supermartingale starting from one. Stopping at its first
crossing gives
\begin{equation}
\label{eq:opt-positive-maximal}
 \Pp\left(\sum_{t<n}Y_t>
       (e-1)\sum_{t<n}\E[Y_t\mid\mathscr F_{t-1}]+u
             \text{ for some }n\le T\right)\le e^{-u}.
\end{equation}
The compensator in this inequality need not have a deterministic bound.

For centered increments \(X_t\) with \(|X_t|\le R\), the conditional
exponential bound used for \eqref{eq:freedman} makes
\[
 \exp\left(\lambda\sum_{t<n}X_t
       -\frac{\lambda^2}{2(1-\lambda R/3)}
              \sum_{t<n}\E[X_t^2\mid\mathscr F_{t-1}]\right),
 \qquad 0\le\lambda<3/R,
\]
a nonnegative supermartingale. Stopping at a crossing before the variance
exceeds a deterministic \(F\), and optimizing \(\lambda\), gives
\begin{equation}
\label{eq:opt-maximal-freedman}
\begin{aligned}
 \Pp\biggl(&\left|\sum_{t<n}X_t\right|>
       \sqrt{2Fs}+\frac{2Rs}{3},\
       \sum_{t<n}\E[X_t^2\mid\mathscr F_{t-1}]\le F\\
       &\hspace{38mm}\text{for some }n\le T\biggr)\le2e^{-s}.
\end{aligned}
\end{equation}
This is one event for all endpoints.

Equations \eqref{eq:stopped-Q} and \eqref{eq:noise-energy}, followed by
Markov's inequality and \eqref{eq:hazard} applied to
\(\one_{\{t<\tau_H\}}d^{-1}\sum_{i=1}^d g_{t,i}^2/(Tv_{t,i})\),
imply that, with failure probability at most a fixed multiple of
\(e^{-u}\), simultaneously over stopped prefixes,
\begin{equation}
\label{eq:opt-square-compensator}
 \sum_{s=0}^{N-1}\sum_{i=1}^d
 \left(\frac{g_{s,i}^2}{Tv_{s,i}}
       +\E\left[\frac{g_{s,i}^2}{Tv_{s,i}}
                   \,\middle|\,\mathscr F_{s-1}\right]\right)
 \le C\bigl[\log(eT)+\log(1+H)+u\bigr].
\end{equation}
To see the horizon dependence explicitly, \eqref{eq:noise-energy} gives
\[
 \frac1T\sum_{t<T}\|\xi_t\|^2
 \le C\sigma^2T^{2/\pp-1}e^{2u/\pp}
\]
outside an event of probability at most \(Ce^{-u}\); insertion in
\eqref{eq:stopped-Q} proves the realized-square bound, and
\eqref{eq:hazard} proves its predictable counterpart.
When \(\pp=2\), the same argument instead gives
\begin{equation}
\label{eq:opt-square-finite-variance}
 \sum_{s=0}^{N-1}\sum_{i=1}^d
 \left(\frac{g_{s,i}^2}{Tv_{s,i}}
       +\E\left[\frac{g_{s,i}^2}{Tv_{s,i}}
                   \,\middle|\,\mathscr F_{s-1}\right]\right)
 \le C\bigl[1+\log(1+H)+u\bigr],
\end{equation}
because \(\E[T^{-1}\sum_{t<T}\|\xi_t\|^2]\le\sigma^2\).

Use the centered alignment increments \(\Delta_t\) in
\eqref{eq:normalized-martingale}. Equation~\eqref{eq:martingale-data}
gives, for the stopped increments \(\one_{\{t<\tau_H\}}\Delta_t\),
\[
 \left|\one_{\{t<\tau_H\}}\Delta_t\right|\le CL\gamma\sqrt{TH},
 \qquad
 \sum_{t<N}\E[\Delta_t^2\mid\mathscr F_{t-1}]
 \le CL^2\gamma^2TH
 \sum_{s=0}^{N-1}\sum_{i=1}^d
 \E\left[\frac{g_{s,i}^2}{Tv_{s,i}}
                   \,\middle|\,\mathscr F_{s-1}\right].
\]
Apply \eqref{eq:opt-maximal-freedman} with the deterministic variance
threshold supplied by \eqref{eq:opt-square-compensator}. A union bound
with the complement of that variance event yields
\begin{equation}
\label{eq:opt-alignment-maximal}
 \left|\sum_{t<N}\Delta_t\right|
 \le CL\gamma\sqrt{TH}\left[
 \sqrt{\bigl(\log(eT)+\log(1+H)+u\bigr)(1+u)}+1+u\right]
\end{equation}
for every stopped prefix, with failure probability at most \(Ce^{-u}\).
At \(\pp=2\), replace \(\log(eT)\) in this display by \(1\), using
\eqref{eq:opt-square-finite-variance}.
All joint events below are assigned total failure probability \(e^{-u}\):
replace each confidence parameter by \(u+\log C\) for a fixed numerical
\(C\), and absorb these fixed shifts into \(1+u\).
}

\subsection{A fractional potential for the conditional bias}
\label{app:optimized-bias}

The scalar chord inequality controls the bias through a weighted deposit.
A power potential sums those deposits before the stopping argument.

{
For \(1<\pp<2\) and a fixed coordinate \(i\), unrolling the
accumulator gives
\[
 Tv_{t,i}\ge\frac14\sum_{s=0}^t g_{s,i}^2
             \one_{\{|g_{s,i}|\le2\sigma T^{1/\pp}\}},
 \qquad t<T.
\]
With zero summands interpreted as zero,
\begin{equation}
\label{eq:opt-fractional-potential}
\begin{aligned}
 &\sum_{t<N}|g_{t,i}|^{2-\pp}
 \frac{g_{t,i}^2}{Tv_{t,i}}
       \one_{\{|g_{t,i}|\le2\sigma T^{1/\pp}\}}\\
 &\quad\le4\sum_{t<N}
 \frac{|g_{t,i}|^{4-\pp}
       \one_{\{|g_{t,i}|\le2\sigma T^{1/\pp}\}}}
      {\displaystyle\sum_{s=0}^t g_{s,i}^2
       \one_{\{|g_{s,i}|\le2\sigma T^{1/\pp}\}}}\\
 &\quad\le4\sum_{t<N}g_{t,i}^2
       \one_{\{|g_{t,i}|\le2\sigma T^{1/\pp}\}}
       \left(\sum_{s=0}^t g_{s,i}^2
       \one_{\{|g_{s,i}|\le2\sigma T^{1/\pp}\}}\right)^{-\pp/2}\\
 &\quad\le\frac4{1-\pp/2}
       \left(\sum_{t<N}g_{t,i}^2
       \one_{\{|g_{t,i}|\le2\sigma T^{1/\pp}\}}\right)^{1-\pp/2}.
\end{aligned}
\end{equation}
The last inequality integrates the decreasing function \(x^{-\pp/2}\)
over each interval with endpoints
\[
 \sum_{s=0}^{t-1}g_{s,i}^2
       \one_{\{|g_{s,i}|\le2\sigma T^{1/\pp}\}}
 \quad\text{and}\quad
 \sum_{s=0}^{t}g_{s,i}^2
       \one_{\{|g_{s,i}|\le2\sigma T^{1/\pp}\}}.
\]
The bound is pathwise and therefore applies at stopped endpoints.

The stopped truncated-square increments obey
\[
 0\le\one_{\{t<\tau_H\}}\sum_{i=1}^d g_{t,i}^2
       \one_{\{|g_{t,i}|\le2\sigma T^{1/\pp}\}}
 \le4d\sigma^2T^{2/\pp}.
\]
The scalar inequality
\[
 (h+\xi)^2\one_{\{|h+\xi|\le2\sigma T^{1/\pp}\}}
 \le2h^2+4(\sigma T^{1/\pp})^{2-\pp}|\xi|^\pp
\]
and \eqref{eq:marginal-budget} give
\[
\begin{aligned}
 &\E\left[\one_{\{t<\tau_H\}}\sum_{i=1}^d g_{t,i}^2
       \one_{\{|g_{t,i}|\le2\sigma T^{1/\pp}\}}
                  \,\middle|\,\mathscr F_{t-1}\right]\\
 &\qquad\le\one_{\{t<\tau_H\}}
       \bigl(4H+4d^{1-\pp/2}\sigma^2T^{2/\pp-1}\bigr).
\end{aligned}
\]
Apply \eqref{eq:opt-positive-maximal} to the normalized increments
\[
 \frac{\one_{\{t<\tau_H\}}}{4d\sigma^2T^{2/\pp}}
       \sum_{i=1}^d g_{t,i}^2
       \one_{\{|g_{t,i}|\le2\sigma T^{1/\pp}\}}.
\]
With probability at least \(1-e^{-u}\),
\begin{equation}
\label{eq:opt-truncated-squares}
 \sum_{t<N}\sum_{i=1}^d g_{t,i}^2
       \one_{\{|g_{t,i}|\le2\sigma T^{1/\pp}\}}
 \le C\bigl[TH+\sigma^2T^{2/\pp}(1+u)\bigr]
 \quad\text{for every stopped prefix}.
\end{equation}

Use \(U_t,P_t\) from \eqref{eq:low-amplitude-deposit}. Their normalization
is \(d^{1-\pp/2}\sigma^2T^{2/\pp-1}\), and \(0\le U_t\le1\).
Every low bin lies in \(\{|g_{t,i}|\le2\sigma T^{1/\pp}\}\),
and its weight \(2^{k(2-\pp)}\) is at most \(|g_{t,i}|^{2-\pp}\).
Thus \eqref{eq:opt-fractional-potential} and the concavity inequality
\(\sum_i z_i^{1-\pp/2}\le
d^{\pp/2}(\sum_i z_i)^{1-\pp/2}\) for \(z_i\ge0\) give
\[
 \sum_{t<N}U_t
 \le C\left(
 \frac{\displaystyle\sum_{t<N}\sum_{i=1}^d g_{t,i}^2
       \one_{\{|g_{t,i}|\le2\sigma T^{1/\pp}\}}}
      {\sigma^2T^{2/\pp}}
 \right)^{1-\pp/2}.
\]
Apply \eqref{eq:hazard} to the predictable stopping of \(U_t\) from
\eqref{eq:low-amplitude-deposit}, and use
\eqref{eq:opt-truncated-squares}. With total failure probability at most
\(e^{-u}\),
\begin{equation}
\label{eq:opt-low-compensator}
 \sum_{t<N}P_t
 \le C\left[
 \left(\frac{H}{\sigma^2T^{2/\pp-1}}+1+u\right)^{1-\pp/2}+1+u
 \right]
\end{equation}
simultaneously for all stopped prefixes. The conditional probabilities
may depend arbitrarily on the past.

For the high bins in \eqref{eq:dyadic-bias}, conditional Markov and
\eqref{eq:marginal-budget} bound their sum over time and coordinates by
\[
 CT\sigma^{2\pp}\sum_{2^k>\sigma T^{1/\pp}}2^{k(2-2\pp)}
 \le CT\sigma^{2\pp}(\sigma T^{1/\pp})^{2-2\pp}
 =C\sigma^2T^{2/\pp-1}.
\]
Combining this with \eqref{eq:opt-low-compensator} in
\eqref{eq:dyadic-bias}, and recalling the normalization of
\(Z_t\) in \eqref{eq:normalized-martingale}, gives
\begin{equation}
\label{eq:opt-weighted-bias}
\begin{aligned}
 &(1-2^{-12})\mathcal A_N
 -\sum_{t<N}\E[Z_t\mid\mathscr F_{t-1}]\\
 &\qquad\le CL\gamma\sigma^2T^{2/\pp-1}
 \left[
 \left(\frac{H}{\sigma^2T^{2/\pp-1}}+1+u\right)^{1-\pp/2}+1+u
 \right]
\end{aligned}
\end{equation}
on the same type of joint event for every stopped prefix.
}

\subsection{Conditional control of momentum variation}
\label{app:optimized-momentum}

The next estimate uses the square ledger to sum the variation of the
effective stepsizes against the inherited momentum.

{
From \eqref{eq:lambda-down}--\eqref{eq:lambda-up},
\[
 \frac{|\lambda_{t,i}-\lambda_{t-1,i}|}{\lambda_{t-1,i}}
 \le\frac{g_{t,i}^2}{Tv_{t,i}}+\frac2T.
\]
The accumulator floor in \eqref{eq:accumulator-floor} implies
\[
 \frac{g_{t,i}^2}{Tv_{t,i}}
 \le\min\left\{
 \frac{4((\nabla f(\mathbf x_t))_i+\xi_{t,i})^2}{Tv},1\right\}
 \le\frac{8(\nabla f(\mathbf x_t))_i^2}{Tv}
       +\min\left\{\frac{8\xi_{t,i}^2}{Tv},1\right\}.
\]
Using \(\min\{z^2,1\}\le|z|^\pp\) and the conditional moment budget gives
\begin{equation}
\label{eq:opt-conditional-variation}
 \one_{\{t<\tau_H\}}\E\left[
 \frac{|\lambda_{t,i}-\lambda_{t-1,i}|}{\lambda_{t-1,i}}
 \,\middle|\,\mathscr F_{t-1}\right]
 \le C\one_{\{t<\tau_H\}}
       \left[\frac{H+1}{T}+\sigma^\pp T^{-\pp/2}\right].
\end{equation}
No independence from the past momentum is required.

The initial variation increment is zero because \(\mathbf m_{-1}=0\).
Equation~\eqref{eq:variation-cap} gives, for \(T\ge4\),
\[
 0\le L\one_{\{t<\tau_H\}}
       \sum_{i=1}^d|(\lambda_{t-1,i}-\lambda_{t,i})m_{t-1,i}|
 \le3dL\gamma\sqrt T.
\]
By Cauchy--Schwarz and \eqref{eq:momentum-square-ledger},
\begin{equation}
\label{eq:opt-first-moment-ledger}
\begin{aligned}
 L\sum_{t<N,i}\lambda_{t-1,i}|m_{t-1,i}|
 &\le L\sqrt{dT}
 \left(\sum_{t<N}\|\boldsymbol\lambda_{t-1}
                      \odot\mathbf m_{t-1}\|^2\right)^{1/2}\\
 &\le\sqrt{8d}\,L\gamma T
 \left(\sum_{s=0}^{N-1}\sum_{i=1}^d
                   \frac{g_{s,i}^2}{Tv_{s,i}}\right)^{1/2}.
\end{aligned}
\end{equation}
Condition on the history in each stopped variation increment,
apply \eqref{eq:opt-conditional-variation}, and then sum
\eqref{eq:opt-first-moment-ledger}.
Apply the bounded-positive inequality \eqref{eq:opt-positive-maximal}
to the normalized increments
\[
 \frac{\one_{\{t<\tau_H\}}}{3d\gamma\sqrt T}
       \sum_{i=1}^d|(\lambda_{t-1,i}-\lambda_{t,i})m_{t-1,i}|.
\]
It yields
\begin{equation}
\label{eq:opt-variation-sum}
\begin{aligned}
 &L\sum_{t<N}\sum_{i=1}^d
             |(\lambda_{t-1,i}-\lambda_{t,i})m_{t-1,i}|\\
 &\quad\le CL\gamma\sqrt T\left\{
 \left(\sum_{s=0}^{N-1}\sum_{i=1}^d
                   \frac{g_{s,i}^2}{Tv_{s,i}}\right)^{1/2}
 \left[\frac{H+1}{\sqrt T}
              +\sigma^\pp T^{(1-\pp)/2}\right]+u\right\}
\end{aligned}
\end{equation}
with probability at least \(1-e^{-u}\), simultaneously for every stopped
prefix.

For use in descent, retain the linear variation in
\eqref{eq:aux-recursion}. The displacement identity
\eqref{eq:aux-displacement}, the square ledger
\eqref{eq:momentum-square-ledger}, and Cauchy--Schwarz give
\[
\begin{aligned}
 &L\sum_{t<N}|\langle\nabla f(\mathbf z_t)-\nabla f(\mathbf x_t),
                        \boldsymbol\lambda_t\odot g_t\rangle|\\
 &\qquad\le CL^2\sum_{t<N}\|\boldsymbol\lambda_t\odot g_t\|^2
 \le CL^2\gamma^2T
       \sum_{s=0}^{N-1}\sum_{i=1}^d\frac{g_{s,i}^2}{Tv_{s,i}}.
\end{aligned}
\]
Squaring \eqref{eq:variation-cap} and using
\(g_{t,i}^2/(Tv_{t,i})\le1\) similarly gives
\[
\begin{aligned}
 &\frac{\beta_1^2L^2}{(1-\beta_1)^2}
 \sum_{t<N}\|(\boldsymbol\lambda_{t-1}
                 -\boldsymbol\lambda_t)\odot\mathbf m_{t-1}\|^2\\
 &\qquad\le CL^2\gamma^2T
 \left(1+\sum_{s=0}^{N-1}\sum_{i=1}^d
                   \frac{g_{s,i}^2}{Tv_{s,i}}\right).
\end{aligned}
\]
Finally \eqref{eq:z-x-bound} bounds
\(\|\nabla f(\mathbf z_t)\|\) by \(\sqrt{2H}+CL\gamma\sqrt T\).
The smoothness expansion along \eqref{eq:aux-recursion} therefore proves
the pathwise estimate
\begin{equation}
\label{eq:opt-precise-descent}
\begin{aligned}
 L(f(\mathbf z_N)-f_*)
 &\le L\Delta_f-\sum_{t<N}Z_t
       +CL^2\gamma^2T\left(1+
       \sum_{s=0}^{N-1}\sum_{i=1}^d
                   \frac{g_{s,i}^2}{Tv_{s,i}}\right)\\
 &\quad+CL(\sqrt H+L\gamma\sqrt T)
       \sum_{t<N}\sum_{i=1}^d
             |(\lambda_{t-1,i}-\lambda_{t,i})m_{t-1,i}|.
\end{aligned}
\end{equation}
All coefficients depending on \(\beta_1\) are finite for every fixed
\(\beta_1<1\), and the estimate also holds when \(\beta_1=0\).
}

\subsection{Energy moments for \texorpdfstring{\(6/5<\pp<4/3\)}{6/5 < p < 4/3}}
\label{app:optimized-low-moments}

We first apply the weighted bias estimate at
\(\gamma=1/(L\sqrt T)\).

{
Here \(L\gamma\sqrt T=1\) and
\(\rho_T=1+\sigma^2T^{2/\pp-3/2}\) from \eqref{eq:rate-profiles}.
Combine \eqref{eq:opt-weighted-bias} with
\eqref{eq:momentum-descent}, \eqref{eq:opt-square-compensator}, and
\eqref{eq:opt-alignment-maximal}. Since
\(1+u\le C[\log(eT)+\log(1+H)+u]\), the result, with failure probability
at most \(e^{-u}\), is
\begin{equation}
\label{eq:opt-low-stopped}
\begin{aligned}
 L(f(\mathbf z_N)-f_*)+\frac{\mathcal A_N}{16}
 &\le L\Delta_f+
 C\rho_T\left[
 \left(\frac{H}{\sigma^2T^{2/\pp-1}}+1+u\right)^{1-\pp/2}+1+u
 \right]\\
 &\quad+C(\sqrt H+1)\bigl[\log(eT)+\log(1+H)+u\bigr]
\end{aligned}
\end{equation}
for every stopped prefix.

Take \(H\) to be a fixed multiple of \(\rho_T(1+u)^2\), with
\begin{equation}
\label{eq:opt-low-height}
 \frac{H}{\rho_T(1+u)^2}\ge1,
\end{equation}
where this ratio is chosen independently of \(T,u\) below.
The definition of \(\rho_T\) in \eqref{eq:rate-profiles} gives
\[
 \frac{H}{\sigma^2T^{2/\pp-1}}
 =\frac{H}{\rho_T}
       \left(T^{-1/2}+\sigma^{-2}T^{1-2/\pp}\right)
 \le(1+\sigma^{-2})\frac{H}{\rho_T}.
\]
Also \(\rho_T\le(1+\sigma^2)\sqrt T\), and
\[
 \sup_{T\ge2}\frac{\log(eT)}{\sqrt{\rho_T}}<\infty,
\]
because \(2/\pp-3/2>0\) and \(\sigma>0\) is fixed.
Using \eqref{eq:opt-low-height}, division of the right side of
\eqref{eq:opt-low-stopped} by \(H\) therefore bounds it by
\[
\begin{aligned}
 C\biggl[&
 \frac{\rho_T(1+u)^2}{H}
 +\left(\frac{\rho_T(1+u)^2}{H}\right)^{\pp/2}\\
 &+\sqrt{\frac{\rho_T(1+u)^2}{H}}
       \left(1+\log\frac{H}{\rho_T(1+u)^2}\right)\biggr].
\end{aligned}
\]
Here \(C\) is independent of the ratio in \eqref{eq:opt-low-height}.
This bound tends to zero as that ratio tends to infinity.
Choose the ratio large enough to make
\eqref{eq:opt-low-stopped} strictly less than \(H/4\), including the
initial gap, and to absorb the fixed height-transfer offset in
\eqref{eq:height-transfer}.
At a first crossing, that inequality would give
\(L(f(\mathbf z_{\tau_H})-f_*)>H/2-C>H/4\).
There is no crossing on the stated event. Taking \(N=T\) and dropping
the nonnegative objective term proves
\[
 \Pp\bigl(\mathcal A_T>C\rho_T(1+u)^2\bigr)\le e^{-u}
 \qquad(u\ge0).
\]
Layer-cake integration consequently yields
\begin{equation}
\label{eq:opt-low-energy-moments}
 \|\mathcal A_T\|_{L^q}\le C\rho_T
 \qquad\text{for every fixed }1\le q<\infty.
\end{equation}
}

\subsection{Energy moments for \texorpdfstring{\(4/3\le\pp<2\)}{4/3 <= p < 2}}
\label{app:optimized-middle-moments}

In this range, the base stepsize is
\(\gamma=1/(L\sqrt{T\log(eT)})\).

{
Thus \(L\gamma\sqrt T=[\log(eT)]^{-1/2}\).
Use \eqref{eq:opt-precise-descent}, the centering identity for
\(Z_t\) in \eqref{eq:normalized-martingale},
\eqref{eq:opt-weighted-bias}, and \eqref{eq:opt-alignment-maximal}.
The bias prefactor satisfies
\(L\gamma\sigma^2T^{2/\pp-1}\le C[\log(eT)]^{-1/2}\),
because \(\pp\ge4/3\).
In \eqref{eq:opt-variation-sum}, take \(H\) to be a fixed multiple
of \((1+u)^2\), with
\begin{equation}
\label{eq:opt-middle-height}
 \frac{H}{(1+u)^2}\ge1,\qquad 0\le u\le\log(eT),
\end{equation}
where this ratio is chosen independently of \(T,u\) below.
On the event \eqref{eq:opt-square-compensator},
\[
 \sum_{s=0}^{N-1}\sum_{i=1}^d\frac{g_{s,i}^2}{Tv_{s,i}}
 \le C\left(1+\log\frac{H}{(1+u)^2}\right)\log(eT).
\]
The height is at most \(4[\log(eT)]^2\) times the fixed ratio in
\eqref{eq:opt-middle-height}. Since \(\pp>1\), for sufficiently large
\(T\), depending on this ratio,
\begin{equation}
\label{eq:opt-small-compensator}
 \left(\sum_{s=0}^{N-1}\sum_{i=1}^d
                   \frac{g_{s,i}^2}{Tv_{s,i}}\right)^{1/2}
 \left[\frac{H+1}{\sqrt T}
                 +\sigma^\pp T^{(1-\pp)/2}\right]\le1.
\end{equation}
Fixed shifts of \(u\) used to combine probability events allow the same
argument up to \(u=\log(eT)+O(1)\).
Thus \eqref{eq:opt-variation-sum} gives
\[
 L\sum_{t<N}\sum_{i=1}^d
             |(\lambda_{t-1,i}-\lambda_{t,i})m_{t-1,i}|
 \le\frac{C(1+u)}{\sqrt{\log(eT)}},
\]
with \(C\) independent of the ratio in \eqref{eq:opt-middle-height};
only the horizon threshold in \eqref{eq:opt-small-compensator}
depends on that ratio.

Combining these estimates gives, with failure probability at most
\(e^{-u}\), simultaneously for all stopped prefixes,
\begin{equation}
\label{eq:opt-middle-stopped}
\begin{aligned}
 L(f(\mathbf z_N)-f_*)+\frac{\mathcal A_N}{16}
 &\le L\Delta_f+
 \frac{C}{\sqrt{\log(eT)}}\left[
 \left(\frac{H}{\sigma^2T^{2/\pp-1}}+1+u\right)^{1-\pp/2}+1+u
 \right]\\
 &\quad+\frac{C}{\log(eT)}
       \bigl[1+\log(eT)+\log(1+H)+u\bigr]\\
 &\quad+C\sqrt{\frac{H}{\log(eT)}}\left[
       \sqrt{\bigl(\log(eT)+\log(1+H)+u\bigr)(1+u)}+1+u\right]\\
 &\quad+C\left(\sqrt{\frac{H}{\log(eT)}}+
                         \frac1{\log(eT)}\right)(1+u).
\end{aligned}
\end{equation}
The height and confidence range are from \eqref{eq:opt-middle-height}.

At that height,
\[
\begin{aligned}
 \frac{H}{\sigma^2T^{2/\pp-1}}
 &=\sigma^{-2}HT^{1-2/\pp}\le CH,\\
 \log(eT)+\log(1+H)+u
 &\le C\left[\log(eT)+\log\frac{H}{(1+u)^2}+1+u\right].
\end{aligned}
\]
Since \(L\gamma\sqrt T=[\log(eT)]^{-1/2}\), \(1+u\ge1\), and
\(0<1-\pp/2<1/2\), division by \(H\) bounds the four terms after
the initial gap in \eqref{eq:opt-middle-stopped}, respectively, by
\[
\begin{gathered}
 C\left[\frac{(1+u)^2}{H}
       +\left(\frac{(1+u)^2}{H}\right)^{\pp/2}\right],\\
 C\frac{(1+u)^2}{H}
       \left(1+\log\frac{H}{(1+u)^2}\right),\\
 C\sqrt{\frac{(1+u)^2}{H}}
       \left[1+\sqrt{1+\log\frac{H}{(1+u)^2}}\right],\\
 C\left[\frac{(1+u)^2}{H}
       +\sqrt{\frac{(1+u)^2}{H}}\right].
\end{gathered}
\]
For the third bound, divide the logarithmic bracket by
\(\log(eT)\ge1\) and use
\[
 \sqrt{\left(2+\log\frac{H}{(1+u)^2}+u\right)(1+u)}
 \le\left(\sqrt{1+\log\frac{H}{(1+u)^2}}+1\right)(1+u).
\]
The constants in these bounds are independent of the ratio in
\eqref{eq:opt-middle-height}, and every bound tends to zero as that
ratio tends to infinity.
Choose it sufficiently large to make the right side of
\eqref{eq:opt-middle-stopped} less than \(H/4\), including
\(L\Delta_f\), and to absorb the height-transfer offset
\(C/\log(eT)\) in \eqref{eq:height-transfer}.
Then choose \(T\) sufficiently large for
\eqref{eq:opt-small-compensator}.
A first crossing would give
\(L(f(\mathbf z_{\tau_H})-f_*)>H/2-C/\log(eT)>H/4\),
a contradiction. Therefore
\begin{equation}
\label{eq:opt-moderate-tail}
 \Pp\bigl(\mathcal A_T>C(1+u)^2\bigr)\le e^{-u},
 \qquad 0\le u\le\log(eT).
\end{equation}

To obtain moments, use the all-confidence tail
\eqref{eq:energy-tail}. At the current stepsize and
\(\pp\ge4/3\), \(\rho_T=1+\sigma^2\) is fixed, and the energy scale
\eqref{eq:energy-scale} at confidence one is \(O([\log(eT)]^2)\).
That tail and the layer-cake calculation in the proof of
Proposition~\ref{prop:energy} give
\begin{equation}
\label{eq:opt-coarse-all-moments}
 \|\mathcal A_T\|_{L^r}\le C[\log(eT)]^2
 \qquad\text{for every fixed }1\le r<\infty.
\end{equation}
Indeed, the integral
\(\int_0^\infty(1+u)^{2r}e^{-u}\,\dd u\) is finite for every such
\(r\); no additional moment of the oracle is used.

Use the truncation level \(C[1+\log(eT)]^2\), with \(C\) fixed as in
\eqref{eq:opt-moderate-tail} in every occurrence of this level below.
Layer-cake integration of \eqref{eq:opt-moderate-tail} bounds
\(\|\min\{\mathcal A_T,C[1+\log(eT)]^2\}\|_{L^q}\) by a constant.
At \(u=\log(eT)\), the same tail gives
\(\Pp(\mathcal A_T>C[1+\log(eT)]^2)\le(eT)^{-1}\).
H\"older's inequality and \eqref{eq:opt-coarse-all-moments} with
\(r=2q\) yield
\[
\begin{aligned}
 \|\mathcal A_T
       \one_{\{\mathcal A_T>C[1+\log(eT)]^2\}}\|_{L^q}
 &\le\|\mathcal A_T\|_{L^{2q}}
       \Pp(\mathcal A_T>C[1+\log(eT)]^2)^{1/(2q)}\\
 &\le C[\log(eT)]^2(eT)^{-1/(2q)}\le C.
\end{aligned}
\]
Consequently
\begin{equation}
\label{eq:opt-middle-energy-moments}
 \|\mathcal A_T\|_{L^q}\le C
 \qquad\text{for every fixed }1\le q<\infty.
\end{equation}
}

\subsection{Energy moments at \texorpdfstring{\(\pp=2\)}{p = 2}}
\label{app:optimized-variance-moments}

At the finite-variance endpoint, take
\(\gamma=1/(L\sqrt T)\).

{
Here \(L\gamma\sqrt T=1\). Use \eqref{eq:opt-square-finite-variance} and the
finite-variance version of \eqref{eq:opt-alignment-maximal}.
The deposit \(U_t\) in \eqref{eq:low-amplitude-deposit} is still
bounded by \(\sum_{i=1}^d g_{t,i}^2/(Tv_{t,i})\), and its normalization at \(\pp=2\) is
\(\sigma^2\).
Thus \eqref{eq:hazard} and
\eqref{eq:opt-square-finite-variance} give
\[
 \sum_{t<N}P_t\le C[1+\log(1+H)+u].
\]
The high-bin geometric sum in \eqref{eq:dyadic-bias}, summed over
\(T\) clocks, is at most \(C\sigma^2\).
Multiplication by \(L\gamma=T^{-1/2}\) therefore yields
\[
 (1-2^{-12})\mathcal A_N
 -\sum_{t<N}\E[Z_t\mid\mathscr F_{t-1}]
 \le\frac{C\sigma^2}{\sqrt T}[1+\log(1+H)+u].
\]
Combine this estimate with \eqref{eq:momentum-descent},
\eqref{eq:opt-square-finite-variance}, and the maximal alignment bound.
Since \(1+u\le1+\log(1+H)+u\), with failure probability at most \(e^{-u}\),
\begin{equation}
\label{eq:opt-variance-stopped}
 L(f(\mathbf z_N)-f_*)+\frac{\mathcal A_N}{16}
 \le L\Delta_f+C(\sqrt H+1)[1+\log(1+H)+u]
\end{equation}
simultaneously for all stopped prefixes.

Take \(H\) to be a fixed multiple of \((1+u)^2\), with
\(H/(1+u)^2\ge1\). Dividing the right side of
\eqref{eq:opt-variance-stopped} by \(H\) bounds it by
\[
 C\left[\frac{(1+u)^2}{H}
       +\sqrt{\frac{(1+u)^2}{H}}\right]
       \left(1+\log\frac{H}{(1+u)^2}\right),
\]
where \(C\) is independent of \(H/(1+u)^2\).
Choose this ratio large enough to make the bound less than \(1/4\)
and to absorb the fixed height-transfer offset.
The first-crossing argument using \eqref{eq:height-transfer} gives
\[
 \Pp\bigl(\mathcal A_T>C(1+u)^2\bigr)\le e^{-u}
 \qquad(u\ge0).
\]
Integration proves
\begin{equation}
\label{eq:opt-variance-energy-moments}
 \|\mathcal A_T\|_{L^q}\le C
 \qquad\text{for every fixed }1\le q<\infty.
\end{equation}
}

\subsection{Stationarity rates}
\label{app:optimized-upper-rate}

The energy estimates translate to the ordinary squared gradient through
Lemma~\ref{lem:depre}.

{
For any of the three stepsizes above, \eqref{eq:noise-energy},
H\"older's inequality, and \eqref{eq:depre-path} give
\begin{equation}
\label{eq:opt-energy-conversion}
\begin{aligned}
 \frac1T\sum_{t<T}\E\|\nabla f(\mathbf x_t)\|^2
 &\le\frac{C}{L\gamma T}
 \left[
   (\epsilon+\sqrt{dv})\|\mathcal A_T\|_{L^1}
   +\sigma T^{1/\pp-1/2}
            \|\mathcal A_T\|_{L^{\pp/(\pp-1)}}\right]\\
 &\quad+\frac{C}{L^2\gamma^2T^2}\|\mathcal A_T\|_{L^2}^2 .
\end{aligned}
\end{equation}
For \(6/5<\pp<4/3\), use
\eqref{eq:opt-low-energy-moments} and \(\gamma=1/(L\sqrt T)\).
Since \(\rho_T\le C T^{2/\pp-3/2}\),
\[
 \frac1T\sum_{t<T}\E\|\nabla f(\mathbf x_t)\|^2
 \le C\left(T^{2/\pp-2}
       +T^{3/\pp-5/2}+T^{4/\pp-4}\right)
 \le CT^{3/\pp-5/2}.
\]
The dominant exponent exceeds the other two by
\(1/\pp-1/2>0\) and \(3/2-1/\pp>0\), respectively.
For \(4/3\le\pp<2\), use
\eqref{eq:opt-middle-energy-moments} and \(\gamma=1/(L\sqrt{T\log(eT)})\):
\[
\begin{aligned}
 \frac1T\sum_{t<T}\E\|\nabla f(\mathbf x_t)\|^2
 &\le C\left[
 \sqrt{\log(eT)}\,T^{-1/2}
 +\sqrt{\log(eT)}\,T^{1/\pp-1}+\frac{\log(eT)}{T}\right]\\
 &\le C\sqrt{\log(eT)}\,T^{1/\pp-1}.
\end{aligned}
\]
For \(\pp=2\), \eqref{eq:opt-variance-energy-moments} and \(\gamma=1/(L\sqrt T)\)
give \(C(T^{-1/2}+T^{-1})\le CT^{-1/2}\).

{For \(1<\pp\le6/5\), take
\begin{equation}
\label{eq:opt-def-small-stepsize}
 \gamma=\frac{1}{LT^2}.
\end{equation}
The normalized momentum cap \eqref{eq:normalized-caps} bounds
\(\|\mathbf x_t-\mathbf x_0\|\) by
\(2\gamma T\sqrt{dT}\).  Therefore, pathwise,
\[
 \|\nabla f(\mathbf x_t)\|
 \le\sqrt{2L\Delta_f}+
      L\|\mathbf x_t-\mathbf x_0\|
 \le\sqrt{2L\Delta_f}+\frac{2\sqrt d}{\sqrt T}.
\]
Its squared expectation is bounded by a constant uniform over all
admissible instances. This gives the constant bound for
\(1<\pp\le6/5\) in \eqref{eq:optimized-rate-main}.}
Together, the four ranges prove
Proposition~\ref{prop:upper-minimax-formal}.
}

\subsection{Explicit stepsize choices}
\label{app:simple-stepsize}

The three convergent ranges admit the following fixed formulas.

{
\begin{corollary}[Formal statement of Corollary~\ref{cor:simple-stepsize}]
\label{cor:simple-stepsize-formal}
Under the fixed-parameter assumptions of
Proposition~\ref{prop:upper-minimax-formal}, let \(6/5<\pp\le2\) and set
\begin{equation}
\label{eq:opt-piecewise-stepsize}
 \gamma_T=
 \begin{cases}
 \displaystyle\frac{1}{L\sqrt T},
       &6/5<\pp<4/3\ \text{or }\pp=2,\\[2mm]
 \displaystyle\frac{1}{L\sqrt{T\log(eT)}},
       &4/3\le\pp<2.
 \end{cases}
\end{equation}
There are \(C,T_0>0\), depending only on the fixed parameters, such that
for every \(T\ge T_0\) this stepsize gives
\[
 \frac1T\sum_{t=0}^{T-1}\E\|\nabla f(\mathbf x_t)\|^2
 \le C\begin{cases}
  T^{\frac3\pp-\frac52},&\frac65<\pp<\frac43,\\[1mm]
  \sqrt{\log(eT)}\,T^{\frac1\pp-1},&\frac43\le\pp<2,\\[1mm]
  T^{-1/2},&\pp=2.
 \end{cases}
\]
uniformly over all admissible objectives and oracle policies.
\end{corollary}
\begin{proof}
The stepsizes in
\eqref{eq:opt-piecewise-stepsize} are exactly those used in
\eqref{eq:opt-low-energy-moments},
\eqref{eq:opt-middle-energy-moments}, and
\eqref{eq:opt-variance-energy-moments}.
Their substitution in \eqref{eq:opt-energy-conversion} gives the three
bounds proved in Section~\ref{app:optimized-upper-rate}.
\end{proof}
}

\section{Formal Statement and Proof of the Constructive Lower Bound}
\label{app:lower}
\label{app:minimax-lower}

Take \(L=1\). Fix \(1<\pp\le2\), \(v>0\), \(\epsilon\ge0\),
\(\sigma>0\), and the first-moment coefficient \(\beta_1\) in
Section~\ref{sec:setup-momentum}, independently of \((T,\gamma)\).
The base stepsize \(\gamma>0\) is arbitrary. Run Algorithm~\ref{alg:adam}
from \(x_0=0\), \(m_{-1}=0\), and \(v_{-1}=v\).
Constants \(c,C>0\) and horizon thresholds depend only on
\((\pp,v,\epsilon,\beta_1,\sigma)\), unless stated otherwise.
They do not depend on \((T,\gamma)\), and \(\asymp\) has this convention.
Construction parameters are local to their defining equations.

We give scalar objectives and predictable noise policies with exact unit
initial gap, then embed them into any fixed dimension. A harmonic sequence
of centered shocks preserves a nonzero gradient over the horizon.
Charging an affine region gives the lower bound below \(\pp=4/3\);
a scalar staircase gives the square-root logarithm for
\(4/3\le\pp<2\). The deterministic plateau and exact-gap completion also
apply when \(\sigma=0\).

\subsection{Scalar path bounds}

For \(T\ge2\), put
\begin{equation}
\label{eq:lower-def-stepsize}
 \lambda_t=\frac{\gamma}{\sqrt{v_t}+\epsilon}
 \qquad(-1\le t<T),\qquad v_{-1}=v.
\end{equation}
Unrolling the two moment recursions gives
\[
 m_t=(1-\beta_1)\sum_{k=0}^t\beta_1^{t-k}g_k,\qquad
 v_t=\beta_2^{t+1}v+\frac{1}{T}
       \sum_{k=0}^t\beta_2^{t-k}g_k^2.
\]
Since \(\beta_2^T\ge\tfrac{1}{4}\),
\begin{equation}
\label{eq:lower-memory-floor}
 v_t\ge\frac{v}{4},\qquad
 \sqrt{v_t}+\epsilon\ge\epsilon+\frac{\sqrt v}{2}>0.
\end{equation}
For \(-1\le k\le h<T\), the same expansion gives
\(v_h\ge\beta_2^{h-k}v_k\), hence
\(\lambda_h\le2\lambda_k\).  Also
\(v_t\ge g_t^2/T\).  Combining these facts with the nonnegative
geometric weights in \(m_t\) gives
\begin{equation}
\label{eq:lower-step-caps}
 \lambda_h\le2\lambda_k\quad(-1\le k\le h<T),\qquad
 |\lambda_tg_t|\le\gamma\sqrt T,\qquad
 |\lambda_tm_t|\le2\gamma\sqrt T.
\end{equation}
In particular, every history satisfies
\begin{equation}
\label{eq:lower-trajectory-region}
 |x_t|\le2\gamma T\sqrt T\qquad(0\le t\le T).
\end{equation}
When \(T=1\), this last bound follows directly from
\(v_0=g_0^2\), \(m_0=(1-\beta_1)g_0\), and the convention for zero denominators in
Algorithm~\ref{alg:adam}.  All stochastic horizon thresholds below are
chosen to be at least two.

\subsection{Deterministic gap contribution and exact gap completion}

\begin{samepage}
\begin{lemma}[Deterministic plateau lower bound]
\label{lem:gap-plateau}
For every integer \(T\ge1\) and every \(\gamma>0\),
there is a scalar, nonnegative, continuously differentiable objective with
a derivative of Lipschitz constant one and initial gap \(\Delta_f=1\), together with the
noiseless oracle, such that Adam in Algorithm~\ref{alg:adam} satisfies
\begin{equation}
\label{eq:gap-plateau-lower}
 \frac{1}{T}\sum_{t=0}^{T-1}\E\left[|f'(x_t)|^2\right]
 =\min\left\{1,\frac{\epsilon+\frac{\sqrt v}{2}}{2\gamma T}\right\}.
\end{equation}
The same conclusion holds in every fixed dimension \(d\ge1\).
\end{lemma}
\end{samepage}

\begin{proof}
Define
\begin{equation}
\label{eq:lower-def-plateau-parameters}
 a^2=\min\left\{1,\frac{\epsilon+\frac{\sqrt v}{2}}{2\gamma T}\right\},
 \qquad a>0,
 \qquad \ell=\frac{1-\frac{a^2}{2}}{a}.
\end{equation}
In particular, \(a^2\le 1\) and \(\ell\ge1/(2a)>0\).
Set
\begin{equation}
\label{eq:lower-def-plateau-objective}
 f(x)=
 \begin{cases}
 0,&x\le-\ell-a,\\[1mm]
 \frac{1}{2}(x+\ell+a)^2,&-\ell-a\le x\le-\ell,\\[1mm]
 a(x+\ell)+\frac{1}{2}a^2,&x\ge-\ell.
 \end{cases}
\end{equation}
Figure~\ref{fig:plateau-hard-instance} illustrates the construction and
the interval containing the observed iterates.

\begin{figure}[!htbp]
 \centering
 \includegraphics[width=\linewidth]{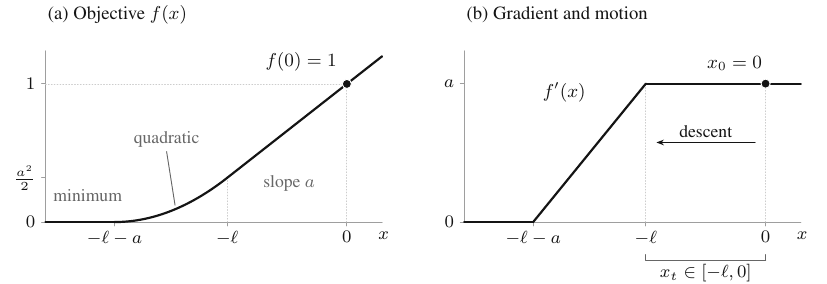}
 \caption{The scalar hard instance in Lemma~\ref{lem:gap-plateau}, shown
 for \(a=\tfrac45\) and \(\ell=\tfrac{17}{20}\).
 Left: a quadratic transition joins the flat minimum to an affine region.
 Right: the derivative equals \(a\) throughout \([-\ell,0]\).
 The arrow indicates the direction of noiseless Adam updates;
 all observed squared derivatives equal \(a^2\),
 while \(f(0)-\inf f=1\).}
 \label{fig:plateau-hard-instance}
\end{figure}

The values and first derivatives agree at both junctions.  Its derivative
is the clipped affine function
\(f'(x)=\min\{a,\max\{0,x+\ell+a\}\}\), and therefore has Lipschitz constant one.
Moreover, \(f\ge0\), \(\inf f=0\), and
\(f(0)=a\ell+a^2/2=1\).
These properties verify Assumptions~\ref{ass:objective}
and~\ref{ass:smoothness}.  Assumption~\ref{ass:oracle} follows by taking
\(\xi_t\equiv0\), since
\[
 \E\left[\xi_t\,\middle|\,\mathscr{F}_{t-1}\right]=0,\qquad
 \E\left[|\xi_t|^\pp\,\middle|\,\mathscr{F}_{t-1}\right]=0\le\sigma^\pp.
\]

The parameter choice in \eqref{eq:lower-def-plateau-parameters} also gives
\begin{equation}
\label{eq:gap-plateau-travel}
 \frac{\gamma aT}{\epsilon+\frac{\sqrt v}{2}}
 \le\frac{1}{2a}\le \ell.
\end{equation}
Indeed, the first inequality is equivalent to
\(a^2\le(\epsilon+\sqrt v/2)/(2\gamma T)\), which follows directly from the
definition of \(a\), in both branches of the minimum.

If \(T=1\), the only observed derivative is \(f'(0)=a\), so the claimed equality holds.
For the objective in \eqref{eq:lower-def-plateau-objective} and \(T\ge2\), we claim that every update start
\(x_t\), \(0\le t<T\), lies in \([-\ell,0]\), where \(f'(x_t)=a\).
This follows by induction.  As long as all earlier update starts lie in
this interval, their gradients equal \(a\), so
\[
 m_t=a(1-\beta_1^{t+1})\in[0,a].
\]
By \eqref{eq:lower-memory-floor}, the denominator is at least \(\epsilon+\sqrt v/2\), and hence
\[
 0\le x_t-x_{t+1}
 =\frac{\gamma m_t}{\sqrt{v_t}+\epsilon}
 \le\frac{\gamma a}{\epsilon+\frac{\sqrt v}{2}}.
\]
Starting from \(x_0=0\), summation and
\eqref{eq:gap-plateau-travel} give
\[
 -\ell\le-\frac{\gamma a(t+1)}{\epsilon+\frac{\sqrt v}{2}}
 \le x_{t+1}\le0
 \qquad(0\le t<T).
\]
This closes the induction, including the last updated iterate.  Every
observed derivative consequently equals \(a\), proving
\eqref{eq:gap-plateau-lower} exactly.

For \(d\ge1\), define
\(F(x_1,\ldots,x_d)=f(x_1)\) and use
\(\xi_t\equiv0\).  Then
\[
 \|\nabla F(\mathbf x)-\nabla F(\mathbf y)\|
 =|f'(x_1)-f'(y_1)|
 \le|x_1-y_1|\le\|\mathbf x-\mathbf y\|.
\]
The initial gap remains \(1\).  All coordinates other than the first
remain zero, and the first coordinate follows the scalar recursion
exactly.  Thus
\[
 \frac{1}{T}\sum_{t=0}^{T-1}\|\nabla F(\mathbf x_t)\|^2=a^2,
\]
proving
\eqref{eq:gap-plateau-lower} in every fixed dimension.
\end{proof}

\begin{lemma}[Prescribing the initial gap outside a scalar trajectory region]
\label{lem:exact-gap-padding}
Let \(f:\R\to\R\) be continuously differentiable and bounded below,
with a derivative of Lipschitz constant one and initial gap \(\Delta_f\le1\)
at \(x_0=0\), as defined in Section~\ref{sec:setup-assumptions}.
For every finite \(A<0\), there is a
nonnegative, continuously differentiable objective \(\widetilde f\) with
a derivative of Lipschitz constant one such that
\[
 \widetilde f'(x)=f'(x)\quad\text{for all }x\ge A,
 \qquad
 \widetilde f(0)-\inf\widetilde f=1.
\]
\end{lemma}

\begin{proof}
Put \(m=\inf f\), \(r=f'(A)\), \(B=A-|r|\), and
\[
 q=f(0)-1\le m,
 \qquad V=f(A)-\frac{1}{2}r|r|.
\]
Smoothness and boundedness below give
\(f(A)-r^2/2\ge m\), by applying the descent inequality at \(A-r\).
Therefore \(V\ge m\): for \(r\ge0\) this is the preceding inequality,
and for \(r<0\) it follows from \(V=f(A)+r^2/2\).

Keep \(f\) unchanged on \([A,\infty)\).  If \(r\ne0\), extend its
derivative to \([B,A]\) by
\[
 u(x)=\frac{r}{|r|}(x-B).
\]
This derivative starts at zero, ends at \(r\), and has Lipschitz constant
one.  The corresponding function value at \(B\) is \(V\), and all
values on \([B,A]\) are at least \(m\).  If \(r=0\), this extension
interval is empty and \(B=A\), \(V=f(A)\).

Since \(V-q\ge0\), put \(b=\sqrt{V-q}\).  To the left of \(B\),
join the constant value \(q\) to \(V\) using a nonnegative triangular
derivative on \([B-2b,B]\): it increases linearly from zero to \(b\)
on \([B-2b,B-b]\) and decreases linearly to zero on \([B-b,B]\).
Its area is \(b^2=V-q\), and both slopes have absolute value one.
When \(b=0\), the triangle is empty.  Set the function equal to \(q\)
on the remaining left half-line.

The resulting function \(F\) equals \(f\) on
\([A,\infty)\).  Its derivative is continuous at every junction and
globally Lipschitz with constant one.  Its global minimum is \(q\), attained on its
constant left tail.  Thus
\(\widetilde f=F-q\) is nonnegative and has
\[
 \widetilde f(0)-\inf\widetilde f=f(0)-q=1.
\]
On \([A,\infty)\), the two objectives have identical derivatives.
Using the same noise policy, induction over the updates therefore gives
identical gradients, first and second moment states, and iterates on every
history that remained in this region for the original instance.  This
also preserves the centered conditional noise law and its moment budget.
\end{proof}

\begin{remark}
By \eqref{eq:lower-trajectory-region}, a deterministic choice
\(A<-2\gamma T\sqrt T\) lies strictly to the left of every scalar
trajectory.  Lemma~\ref{lem:exact-gap-padding} therefore completes any
auxiliary objective with initial gap at most one to initial gap exactly
one, without changing the complete finite horizon process or its
conditional noise budget.
\end{remark}

\subsection{Occupation after rare shocks}

\begin{lemma}[Uniform occupation after rare shocks]
\label{lem:minimax-rare}
Fix \(1<\pp\le2\) and \(\sigma>0\).  There are \(c,T_0>0\), depending only on
\((\pp,v,\epsilon,\beta_1,\sigma)\), such that for every \(T\ge T_0\) and every
\(\gamma>0\), a scalar admissible instance satisfies
\begin{equation}
\label{eq:minimax-rare}
 \frac{1}{T}\sum_{t=0}^{T-1}\E\left[|f'(x_t)|^2\right]\ge c\left[
 \gamma^2+
 \min\left\{\gamma^2T,\,
 \gamma T^{\frac{1}{\pp}-\frac{1}{2}},\,T^{\frac{2}{\pp}-1}\right\}\right].
\end{equation}
\end{lemma}

\begin{proof}
Take \(f(x)=x^2/2\), put
\begin{equation}
\label{eq:lower-def-rare-scales}
 a_\sigma=\min\{1,\sigma^\pp\},\qquad q=\frac{a_\sigma}{16T},\qquad M=(16T)^{\frac{1}{\pp}},
\end{equation}
and use independent rows
\begin{equation}
\label{eq:lower-def-rare-row}
 \Pp(\xi_t=M)=\Pp(\xi_t=-M)=\frac {q}{2},\qquad
 \Pp(\xi_t=0)=1-q.
\end{equation}
The objective is nonnegative with derivative \(f'(x)=x\), so
Assumptions~\ref{ass:objective} and~\ref{ass:smoothness} hold.
Its initial gap is zero.  Independence of the rows gives
\[
 \E\left[\xi_t\,\middle|\,\mathscr{F}_{t-1}\right]=0,\qquad
 \E\left[|\xi_t|^\pp\,\middle|\,\mathscr{F}_{t-1}\right]
 =qM^\pp=a_\sigma\le\sigma^\pp,
\]
verifying Assumption~\ref{ass:oracle}.
Let \(E_\tau\) be the event that \(+M\) is the
unique nonzero atom and occurs at
\(\tau<\lfloor T/4\rfloor\).  The events are disjoint and
\begin{equation}
\label{eq:minimax-rare-prob}
 \sum_{\tau=0}^{\lfloor \frac{T}{4}\rfloor-1}\Pp(E_\tau)
 =\lfloor \frac{T}{4}\rfloor\frac {q}{2}(1-q)^{T-1}
 \ge2^{-10}a_\sigma.
\end{equation}

On the event \(E_\tau\) in \eqref{eq:minimax-rare-prob}, which contains a single shock,
the iterate and first moment state are zero before the shock and
\[
 v_\tau=\beta_2^{\tau+1}v+\frac{M^2}{T},\qquad
 m_\tau=(1-\beta_1)M.
\]
Since \(M^2/T\ge16\),
\begin{equation*}
 c\gamma\sqrt T\le
 |x_{\tau+1}|=
 \frac{(1-\beta_1)\gamma M}
 {\sqrt{\beta_2^{\tau+1}v+\frac{M^2}{T}}+\epsilon}
 \le C\gamma\sqrt T.
\end{equation*}
The clock \(\tau+1<T\) therefore contributes
at least \(c\gamma^2\) to the average squared derivative on the event.

It remains to prove the occupation term.  Suppose first that
\(\gamma\sqrt T\le c_0M\).  Fix an integer \(J_0\), depending only on
\(\beta_1\), with \(J_0\ge1\) and \(\beta_1^{J_0+1}\le1/4\), and fix a sufficiently large
constant \(B\), depending only on the fixed problem parameters.  We then
choose \(c_0,c_1>0\) sufficiently small, in that order after \(B\), and put
\begin{equation}
\label{eq:lower-def-rare-occupation-length}
n=\left\lfloor c_1\min\left\{T,\frac{M}{\gamma\sqrt T}\right\}
\right\rfloor.
\end{equation}
We also take \(c_1\le1/4\), so that all clocks below remain before \(T\) whenever
\(\tau<T/4\).
If \(n<2J_0\), the bound from one clock dominates the desired
occupation term after reducing \(c\).  We may therefore assume
\(n\ge2J_0\).  We claim that, for all \(1\le r\le n+1\),
\begin{equation}
\label{eq:minimax-rare-tube}
 |x_{\tau+r}|\le B\gamma\sqrt T,
\end{equation}
where \(B\) is the constant fixed above.

Indeed, on a prefix satisfying \eqref{eq:minimax-rare-tube}, the exact
accumulator recursion gives, for \(0\le j\le n\),
\[
 v_{\tau+j}=\beta_2^jv_\tau+
 \frac{1}{T}\sum_{r=1}^j\beta_2^{j-r}x_{\tau+r}^2.
\]
Here \(j\le c_1T\), and
\[
 \frac{1}{T}\sum_{r=1}^jx_{\tau+r}^2
 \le B^2\gamma^2j
 \le C B^2c_1\frac{M^2}{T}.
\]
Using the occupation length in \eqref{eq:lower-def-rare-occupation-length},
the last inequality follows from either
\(j\le c_1T\) and \(\gamma\le M/T^{3/2}\), or
\(j\le c_1M/(\gamma\sqrt T)\) and
\(\gamma\sqrt T\le c_0M\).  With \(B\) fixed first, the stipulated small
choices of \(c_0,c_1\), together with \eqref{eq:lower-def-stepsize}, give
\begin{equation}
\label{eq:minimax-rare-memory}
 c\frac{M^2}{T}\le v_{\tau+j}\le C\frac{M^2}{T},
 \qquad
 c\frac{\gamma\sqrt T}{M}\le\lambda_{\tau+j}
 \le C\frac{\gamma\sqrt T}{M}.
\end{equation}

For \(j\ge0\), the exact momentum expansion is
\[
 m_{\tau+j}=(1-\beta_1)\beta_1^jM+
 (1-\beta_1)\sum_{r=1}^j\beta_1^{j-r}x_{\tau+r}.
\]
Summing the updates and substituting this identity yields
\[
\begin{aligned}
 x_{\tau+j+1}
 & =-(1-\beta_1)M\sum_{k=0}^j
       \beta_1^k\lambda_{\tau+k}\\
 &\quad-(1-\beta_1)\sum_{k=0}^j\lambda_{\tau+k}
       \sum_{r=1}^k\beta_1^{k-r}x_{\tau+r}.
\end{aligned}
\]
By \eqref{eq:minimax-rare-memory}, the first line has magnitude between
\(c\gamma\sqrt T(1-\beta_1^{j+1})\) and
\(C\gamma\sqrt T\).  Reversing the two finite sums bounds the second line
by
\[
 C\frac{\gamma\sqrt T}{M}
 \sum_{r=1}^j|x_{\tau+r}|
 \le CBc_1\gamma\sqrt T.
\]
The prior choice of \(B\), followed by a further reduction of \(c_0,c_1\)
if necessary, makes the last constant smaller than one quarter of the
lower constant for the main term and makes \(B\) larger than twice the upper
constant for that term.  Considering the first possible failure closes
\eqref{eq:minimax-rare-tube}; the same calculation also gives
\[
 |x_{\tau+j+1}|\ge c\gamma\sqrt T
 \qquad(J_0\le j\le n).
\]
Summing over the occupation length in
\eqref{eq:lower-def-rare-occupation-length} gives, on every \(E_\tau\),
\[
 \frac{1}{T}\sum_{t=0}^{T-1}|f'(x_t)|^2\ge
 c\gamma^2+
 c\gamma^2
 \min\left\{T,\frac{M}{\gamma\sqrt T}\right\}.
\]
If \(\gamma\sqrt T>c_0M\), the contribution from one clock,
\(c\gamma^2\), dominates \(cM^2/T\).  In this regime both
\(\gamma^2T\) and \(\gamma M/\sqrt T\) are at least constant multiples of
\(M^2/T\), so the minimum of three terms in
\eqref{eq:minimax-rare} is itself bounded by a constant multiple of
\(M^2/T\).  Thus the contribution from one clock proves the required pathwise bound.
For the row law \eqref{eq:lower-def-rare-row}, the parameter choice
\eqref{eq:lower-def-rare-scales} gives \(0<a_\sigma\le1\), hence \(q\le1/(16T)\) and
\((1-q)^{T-1}\ge1-(T-1)q\ge15/16\).
Thus \eqref{eq:minimax-rare-prob} bounds the total success probability
below by a fixed positive multiple of \(a_\sigma\).  Multiplying the
pathwise bounds by that probability and using
\(M=(16T)^{1/\pp}\) from \eqref{eq:lower-def-rare-scales} gives
\[
 \frac{1}{T}\sum_{t=0}^{T-1}\E\left[|f'(x_t)|^2\right]\ge c a_\sigma\left[
 \gamma^2+\min\left\{\gamma^2T,
 \gamma T^{\frac{1}{\pp}-\frac{1}{2}},T^{\frac{2}{\pp}-1}\right\}\right].
\]
The trajectory constants are independent of \(\sigma\), and absorbing
its fixed positive factor \(a_\sigma\) proves \eqref{eq:minimax-rare}.
Finally, the normalized update cap makes
the average squared derivative finite on every complementary history.
\end{proof}

\subsection{Harmonic shocks and total variation}

The next estimate applies after a predictable restart and is uniform over
the slope of the objective. This permits both fixed and vanishing target
gradients.

{\begin{lemma}[Total variation under harmonic shocks]
\label{lem:harmonic-bank}
Suppose \(f\) has a derivative satisfying \(|f'|\le a\le1\) globally.
At a predictable clock \(\tau<T\), suppose
\(|m_{\tau-1}|\le2a\). There is a centered oracle, with conditional
\(\pp\)-moment exactly \(\sigma^\pp\) at every subsequent clock, such that
{\begin{equation}
\label{eq:harmonic-variation}
 \E\left[\sum_{t=\tau}^{T-1}|x_{t+1}-x_t|
       \,\middle|\,\mathscr F_{\tau-1}\right]
 \le C\gamma\left[aT^{3/2-1/\pp}
                 +\sqrt T\log(eT)+a\right].
\end{equation}
}
The constant is independent of \(a\), \(\tau\), and the inherited
accumulator, subject to the floor in \eqref{eq:lower-memory-floor}.
\end{lemma}

\begin{proof}
For the local clock \(j=t-\tau\), use the rows
{\begin{equation}
\label{eq:harmonic-row}
\begin{aligned}
 &\Pp\left(\xi_{\tau+j}=
   \pm\sigma\left(\frac{j+\lceil\max\{8,4(2/\sigma)^\pp\}\rceil}{4}\right)^{1/\pp}
           \,\middle|\,\mathscr F_{\tau+j-1}\right)\\
 &\qquad=\frac{2}{j+\lceil\max\{8,4(2/\sigma)^\pp\}\rceil},\\
 &\Pp(\xi_{\tau+j}=0\mid\mathscr F_{\tau+j-1})
 =1-\frac{4}{j+\lceil\max\{8,4(2/\sigma)^\pp\}\rceil}.
\end{aligned}
\end{equation}
}
The first equality holds separately for each sign.
Use fresh independent random variables for these rows after the restart.
Their conditional mean is zero and their conditional \(\pp\)-moment is
\(\sigma^\pp\). The explicit offset in \eqref{eq:harmonic-row}
ensures that every nonzero atom has magnitude at least \(2\ge2a\).
Thus every shock obeys \(|g_{\tau+j}|\ge|\xi_{\tau+j}|/2\), on every history.

If the last local shock by clock \(j\) occurs at \(s\), the accumulator
recursion and \(\beta_2^T\ge1/4\) imply
\[
\begin{aligned}
 v_{\tau+j}&\ge\frac{\sigma^2}{16T}
 \left(\frac{s+\lceil\max\{8,4(2/\sigma)^\pp\}\rceil}{4}\right)^{2/\pp},\\
 \frac1{\sqrt{v_{\tau+j}}+\epsilon}&\le C\sqrt T(s+1)^{-1/\pp}.
\end{aligned}
\]
Conditionally on the state at the restart, independence of the rows in
\eqref{eq:harmonic-row} gives
\[
\begin{aligned}
 &\Pp(\xi_{\tau+s}\ne0,\ \xi_{\tau+s+1}=\cdots=\xi_{\tau+j}=0
             \mid\mathscr F_{\tau-1})\\
 &\quad\le \frac{C}{s+1}
 \exp\left(-4\sum_{k=s+1}^j
       \frac1{k+\lceil\max\{8,4(2/\sigma)^\pp\}\rceil}\right)
 \le C\frac{(s+1)^3}{(j+1)^4}.
\end{aligned}
\]
The probability of no shock is at most \(C(j+1)^{-4}\). The constants
absorb the fixed explicit offset in \eqref{eq:harmonic-row}. Combining
the preceding reciprocal bound with the fixed floor
\eqref{eq:lower-memory-floor} on the no-shock event yields
{\begin{equation}
\label{eq:harmonic-reciprocal}
\begin{aligned}
 \E\left[\frac1{\sqrt{v_{\tau+j}}+\epsilon}
       \,\middle|\,\mathscr F_{\tau-1}\right]
 &\le C(j+1)^{-4}
  +C\sqrt T(j+1)^{-4}\sum_{s=0}^j(s+1)^{3-1/\pp}\\
 &\le C\sqrt T(j+1)^{-1/\pp}.
\end{aligned}
\end{equation}
}
In particular, the sum of these conditional expectations over any
remaining horizon of length at most \(T\) is at most
\(CT^{3/2-1/\pp}\).

Expand the first-moment recursion from \(\tau\), separate the inherited
momentum, and reverse the finite geometric sums. With \(\lambda_t\)
defined in \eqref{eq:lower-def-stepsize}, the inequality
\(\lambda_h\le2\lambda_k\) from \eqref{eq:lower-step-caps} gives
\begin{equation}
\label{eq:harmonic-convolution}
 \sum_{t=\tau}^{T-1}|x_{t+1}-x_t|
 \le C\gamma a
      +2a\sum_{t=\tau}^{T-1}\lambda_t
      +2\sum_{t=\tau}^{T-1}\lambda_t|\xi_t|.
\end{equation}
For a shock, \(|g_t|\ge|\xi_t|/2\) and \(v_t\ge g_t^2/T\), so its
contribution obeys \(\lambda_t|\xi_t|\le2\gamma\sqrt T\).
The expected number of shocks from \eqref{eq:harmonic-row} is at most
\(C\log(eT)\). Taking conditional expectations in
\eqref{eq:harmonic-convolution} and summing
\eqref{eq:harmonic-reciprocal} proves \eqref{eq:harmonic-variation}.
Every constant uses the bound \(a\le1\), not a lower bound on \(a\).
The proof consequently holds for horizon-dependent slopes and for
predictable restarts on arbitrary admissible histories.
\end{proof}
}

\subsection{A charged affine region}

The following scalar construction raises the objective along a shallow
positive slope, crosses to a negative slope, and then uses harmonic
shocks to retain that gradient.

{\begin{lemma}[Charging and retention]
\label{lem:charged-plateau}
Fix \(1<\pp<{4/3}\). For all sufficiently large \(T\) and every
\(\gamma\ge T^{1/\pp-3/2}\), there is a scalar admissible objective with
exact initial gap one and a predictable oracle satisfying
{\begin{equation}
\label{eq:charged-plateau-lower}
 \frac1T\sum_{t=0}^{T-1}\E|f'(x_t)|^2
 \ge c\min\{1,{T^{3/\pp-5/2}}\}.
\end{equation}
}
The constants and horizon threshold are uniform over this entire
stepsize range.
\end{lemma}

\begin{proof}
Choose the construction parameters
\begin{equation}
\label{eq:charged-parameters}
 \begin{gathered}
 M=\min\{1,\sigma/2\}\,T^{1/\pp-1},\qquad
 h=M/4,\\
 a^2=c\min\{1,{T^{3/\pp-5/2}}\},\qquad a>0,
 \end{gathered}
\end{equation}
where the fixed positive \(c\) in the definition of \(a\) will be
chosen sufficiently small. In particular, take \(a\le1/16\).
For all sufficiently large \(T\), \(M\le a\): when \(\pp\le6/5\)
this follows from \(M\to0\), {and when \(\pp>6/5\)
\(M/a\asymp T^{1/4-1/(2\pp)}\to0\).}

Let \(x_{\mathrm r}\) be the position at clock \(\lfloor T/8\rfloor\) of the deterministic reference
recursion with constant stochastic gradient \(-3M/4\). Its accumulator
lies between \(v/4\) and \(v+(3M/4)^2\), and its first moment is
\(-3M(1-\beta_1^{t+1})/4\). Hence
\begin{equation}
\label{eq:charged-geometry}
 x_{\mathrm r}\asymp\gamma MT,\qquad
 \ell=\frac{1-h^2/2}{h}.
\end{equation}
Here \(x_{\mathrm r}\) is a deterministic function of the announced \((T,\gamma)\),
so it defines the objective before any randomness is sampled.
Prescribe its derivative by
{\begin{equation}
\label{eq:charged-profile}
\begin{gathered}
 f'(x)=
 \begin{cases}
 0,&x\le-\ell-h,\\
 x+\ell+h,&-\ell-h\le x\le-\ell,\\
 h,&-\ell\le x\le x_{\mathrm r},\\
 h-(x-x_{\mathrm r}),&x_{\mathrm r}\le x\le x_{\mathrm r}+h+a,
 \end{cases}\\[1mm]
 f'(x_{\mathrm r}+h+a+x)=
 \begin{cases}
 -a,&0\le x\le hx_{\mathrm r}/(4a),\\
 x-hx_{\mathrm r}/(4a)-a,&hx_{\mathrm r}/(4a)\le x\le hx_{\mathrm r}/(4a)+a,\\
 0,&x\ge hx_{\mathrm r}/(4a)+a.
 \end{cases}
\end{gathered}
\end{equation}
}
Normalize \(f=0\) on its left tail. The derivative is continuous and
one-Lipschitz, and \(|f'|\le a\) globally. Its initial value, using
\(\ell\) from \eqref{eq:charged-geometry}, is
\(h\ell+h^2/2=1\). Its right-tail value is
\[
 1+hx_{\mathrm r}+(h^2-a^2)/2-hx_{\mathrm r}/4-a^2/2
 =1+3hx_{\mathrm r}/4+h^2/2-a^2>0.
\]
The derivative in \eqref{eq:charged-profile} is first nonnegative and
then nonpositive. Thus \(f\ge0\), \(\inf f=0\), and the initial gap is
exactly one.

Until activation, use the centered row
{\begin{equation}
\label{eq:charged-row}
 \Pp(\xi_t=-M\mid\mathscr F_{t-1})=1-1/T,
 \qquad
 \Pp(\xi_t=(T-1)M\mid\mathscr F_{t-1})=1/T.
\end{equation}
}
Its conditional \(\pp\)-moment is at most
\[
 M^\pp+T^{\pp-1}M^\pp
 \le2\min\{1,\sigma/2\}^{\pp}\le\sigma^\pp,
\]
by \eqref{eq:charged-parameters}. Stop this row on the first positive
atom, or when the position first reaches \(x_{\mathrm r}+h+a+hx_{\mathrm r}/(8a)\), or at clock \(\lfloor T/4\rfloor\).
A positive atom or a timeout is followed by zero noise forever. If the
position reaches \(x_{\mathrm r}+h+a+hx_{\mathrm r}/(8a)\) before either failure, switch permanently to
the harmonic rows \eqref{eq:harmonic-row}, with local clock reset to
zero. These decisions use only the preceding history, and every branch
has centered noise with the required conditional moment budget.

Consider the deterministic path on which every charging row takes its
negative atom. Its first \(\lfloor T/8\rfloor\) updates follow the reference recursion
defining \(x_{\mathrm r}\) in \eqref{eq:charged-geometry}, since they stay in the
region with derivative \(h\). Thus \(x_{\lfloor T/8\rfloor}=x_{\mathrm r}\). Before this path reaches
\(x_{\mathrm r}+h+a+hx_{\mathrm r}/(8a)\), its stochastic gradients satisfy
\[
 g_t=f'(x_t)-M\le h-M=-3M/4,
 \qquad |g_t|\le a+M.
\]
The accumulator is at most \(v+(a+M)^2\). After a fixed number of
initial clocks, every update moves right by at least \(c\gamma M\),
and every update has magnitude at most \(C\gamma(a+M)\).
Let \(\tau\) be its first clock with \(x_\tau\ge x_{\mathrm r}+h+a+hx_{\mathrm r}/(8a)\). The distances
in \eqref{eq:charged-geometry} give
{\begin{equation}
\label{eq:charged-activation-time}
 \tau-\lfloor T/8\rfloor
 \le C\left[1+\frac{h+a+hx_{\mathrm r}/(4a)}{\gamma M}\right]
 \le C\left[1+\frac a{\gamma M}+\frac{MT}{a}\right]
 =o(T).
\end{equation}
}
This estimate is uniform over \(\gamma\ge T^{1/\pp-3/2}\).
Indeed, when \(1<\pp\le6/5\), the two nonconstant terms are at most
\(CT^{5/2-2/\pp}\) and \(CT^{1/\pp}\), respectively, both \(o(T)\).
{When \(6/5<\pp<4/3\), substituting \(a\) from
\eqref{eq:charged-parameters} makes both terms at most
\(CT^{5/4-1/(2\pp)}=o(T)\).}
Consequently \(\tau<T/4\), and this quiet charging path occurs with
probability
\begin{equation}
\label{eq:charged-success}
 (1-1/T)^\tau\ge(1-1/T)^{T/4}\ge c>0.
\end{equation}

Its crossing overshoot is at most \(C\gamma(a+M)\). Using
\(M\le a\) and the plateau width in \eqref{eq:charged-profile},
\begin{equation}
\label{eq:charged-overshoot}
 \frac{4\gamma a(a+M)}{hx_{\mathrm r}}
 \le C a^2T^{1-2/\pp}=o(1).
\end{equation}
The last limit follows directly from \(a\) in
\eqref{eq:charged-parameters}: its exponent is \(1-2/\pp<0\) when
\(\pp\le6/5\), {and \(1/\pp-3/2<0\) otherwise.}
Thus the activation position satisfies
\[
 x_{\mathrm r}+h+a+\frac{hx_{\mathrm r}}{8a}
 \le x_\tau\le
 x_{\mathrm r}+h+a+\frac{5hx_{\mathrm r}}{32a},
\]
and has distance at least \(3hx_{\mathrm r}/(32a)\) from either edge
of the negative affine region.
The inherited momentum has magnitude at most \(a+M\le2a\).

Condition on any successful activation history and apply
Lemma~\ref{lem:harmonic-bank}. Divide \eqref{eq:harmonic-variation}
by the width \(hx_{\mathrm r}/(4a)\) in \eqref{eq:charged-profile}, recalling
\(hx_{\mathrm r}\asymp\gamma M^2T\). This gives
{\begin{equation}
\label{eq:charged-retention}
 \frac{4a}{hx_{\mathrm r}}\E\left[\sum_{t=\tau}^{T-1}|x_{t+1}-x_t|
        \,\middle|\,\mathscr F_{\tau-1}\right]
 \le C\left[
   a^2T^{5/2-3/\pp}
   +aT^{3/2-2/\pp}\log(eT)
   +a^2T^{1-2/\pp}\right].
\end{equation}
}
For \(\pp\le6/5\), the first term is at most the small constant
in \eqref{eq:charged-parameters}, and the other two tend to zero.
{For \(6/5<\pp<4/3\), the first term equals that constant, while the
other terms have orders
\(T^{1/4-1/(2\pp)}\log(eT)\) and \(T^{1/\pp-3/2}\), respectively,
and tend to zero.} Choose the constant in
\eqref{eq:charged-parameters} sufficiently small, and then the horizon
threshold sufficiently large, so that the right side of
\eqref{eq:charged-retention} is at most \(1/16\).
Markov's inequality gives conditional probability at least \(3/4\)
that the remaining total variation is at most \(hx_{\mathrm r}/(16a)\). By
\eqref{eq:charged-overshoot}, all subsequent iterates then remain in
the negative affine region, with squared derivative \(a^2\).
At least \(3T/4\) observed clocks remain. Combining this event with
\eqref{eq:charged-success} and the definition of \(a\) in
\eqref{eq:charged-parameters} proves
\eqref{eq:charged-plateau-lower}.
\end{proof}
}

\subsection{A staircase followed by a rare launch}
\label{app:scalar-staircase}

A sequence of calibrated shocks raises the objective along a scalar staircase.
A subsequent shock moves the iterate onto a negative-gradient plateau and
simultaneously supplies the second-moment deposit that keeps it there.

\begin{lemma}[Scalar staircase lower bound]
\label{lem:scalar-staircase}
Fix \(4/3\le\pp<2\), \(0\le\beta_1<1\), \(v,\sigma>0\), and
\(\epsilon\ge0\). There are \(c,T_0>0\), depending only on these fixed
parameters, such that, for every \(T\ge T_0\) and every \(\gamma>0\) with
\[
 [\log(eT)]^{-1/2}\le\gamma\sqrt T\le[\log(eT)]^{1/2},
\]
there is a scalar admissible instance with \(f(0)-\inf f=1\) for which
{\begin{equation}
\label{eq:scalar-staircase-lower}
 \frac1T\sum_{t=0}^{T-1}\E|f'(x_t)|^2
 \ge c\gamma\sqrt T\log(eT)\,T^{1/\pp-1}.
\end{equation}
}
The objective is globally continuously differentiable with a derivative
of Lipschitz constant one. The oracle is conditionally centered and
satisfies the conditional \(\pp\)-moment bound \(\sigma^\pp\) on every
history. The instance may depend on \((T,\gamma)\).
\end{lemma}

\begin{proof}
All constants depend only on the fixed parameters in the statement.
All limits below are uniform over its stepsize interval. For sufficiently
large \(T\),
\begin{equation}
\label{eq:staircase-scales}
 \frac{\beta_1}{\sqrt{\beta_2}}\le\frac{1+\beta_1}{2}<1,\qquad
 1\le\frac{1-\beta_1}{1-\beta_1/\sqrt{\beta_2}}\le2.
\end{equation}
Permit at most
\begin{equation}
\label{eq:staircase-counts}
 \left\lfloor\frac{(2-\pp)\log T}{4\pp\log(16/7)}\right\rfloor
\end{equation}
staircase events. Their integer counter will stop at its first value
greater than or equal to
\begin{equation}
\label{eq:staircase-counter-threshold}
 \left\lfloor
 \frac{6\sqrt{3/7}-3}{2(1+3\sqrt{3/7})}
 \left\lfloor\frac{(2-\pp)\log T}{4\pp\log(16/7)}\right\rfloor
 \right\rfloor .
\end{equation}
Both integers are comparable to \(\log(eT)\), with the allowed fixed
parameter dependence. After every preliminary or staircase event use
\begin{equation}
\label{eq:staircase-cooldown}
 \left\lceil\frac{40\log(eT)}{1-\beta_1}\right\rceil
\end{equation}
further zero-noise clocks. Their total number over the event budget is
\(O([\log(eT)]^2)=o(T)\).

Choose the negative plateau slope \(a>0\) by the explicit formula
\begin{equation}
\label{eq:staircase-geometry}
\begin{aligned}
 a^2={}&
 \frac{\sigma(1-\beta_1)^2\gamma T^{1/\pp-1/2}}
      {2^{24}(1-\beta_1/\sqrt{\beta_2})^2}\\
 &{}\cdot
 \left\lfloor
 \frac{6\sqrt{3/7}-3}{2(1+3\sqrt{3/7})}
 \left\lfloor\frac{(2-\pp)\log T}{4\pp\log(16/7)}\right\rfloor
 \right\rfloor .
\end{aligned}
\end{equation}
In particular,
\begin{equation}
\label{eq:staircase-parameter-limits}
\begin{gathered}
 {a^2\asymp\gamma T^{1/\pp-1/2}\log(eT)},\qquad a=o(1),\\
 \frac{a}{\gamma\sqrt T}=o(1),\qquad
 \frac{256aT^{1-1/\pp}}{\sigma}\longrightarrow\infty,\qquad
 \gamma T^{3/2-1/\pp}\longrightarrow\infty .
\end{gathered}
\end{equation}
These conclusions follow directly from the two endpoints of the
stepsize interval. Increase the fixed horizon threshold so that the
integer in \eqref{eq:staircase-counter-threshold} exceeds ten.

We first construct the objective with initial gap zero, then apply
Lemma~\ref{lem:exact-gap-padding}. Set \(f(0)=1\) and \(f'=0\) on the
negative half-line. For every integer cell index \(k\) from zero through
the integer in \eqref{eq:staircase-counter-threshold}, prescribe
\begin{equation}
\label{eq:staircase-positive-profile}
\begin{aligned}
 &f'\left(\frac{(1-\beta_1)\gamma\sqrt T}
                  {4(1-\beta_1/\sqrt{\beta_2})}(k+x)\right)\\
 &\qquad=
 \frac{(1-\beta_1)\gamma\sqrt T}
      {32(1-\beta_1/\sqrt{\beta_2})}
 \max\{0,\min\{x-1/8,7/8-x\}\},
 \qquad 0\le x\le1.
\end{aligned}
\end{equation}
The derivative is \(1/8\)-Lipschitz. Every cell contributes the area
\[
 \frac{9(1-\beta_1)^2\gamma^2T}
      {8192(1-\beta_1/\sqrt{\beta_2})^2}.
\]
Every integer node has a flat neighborhood of radius
\((1-\beta_1)\gamma\sqrt T/[32(1-\beta_1/\sqrt{\beta_2})]\).
At the final cell index \(k\), keep the derivative zero for one further
cell after its right endpoint and then prescribe, for \(x\ge0\),
\begin{equation}
\label{eq:staircase-negative-profile}
\begin{aligned}
 &f'\left(\frac{(k+2)(1-\beta_1)\gamma\sqrt T}
                   {4(1-\beta_1/\sqrt{\beta_2})}+x\right)\\
 &\qquad=
 \begin{cases}
 -x,&0\le x\le a,\\
 -a,&a\le x\le a+256\gamma aT^{3/2-1/\pp}/\sigma,\\
 x-2a-256\gamma aT^{3/2-1/\pp}/\sigma,
   &a+256\gamma aT^{3/2-1/\pp}/\sigma\le x
          \le2a+256\gamma aT^{3/2-1/\pp}/\sigma,\\
 0,&x\ge2a+256\gamma aT^{3/2-1/\pp}/\sigma.
 \end{cases}
\end{aligned}
\end{equation}
The two ramps and plateau spend objective height
\(a^2+256\gamma a^2T^{3/2-1/\pp}/\sigma\).
By \eqref{eq:staircase-geometry}, the staircase has raised the objective
by at least \({72\cdot256\gamma a^2T^{3/2-1/\pp}/\sigma}\).
The last limit in \eqref{eq:staircase-parameter-limits} therefore shows
that the right tail remains above one. The derivative is continuous
at every join and globally one-Lipschitz. At this point the objective
has infimum one and initial gap zero.

Apply Lemma~\ref{lem:exact-gap-padding} at any
\(A<-2\gamma T\sqrt T\), retaining the name \(f\) for its completed
objective. It is globally one-smooth and has exact initial gap one.
By \eqref{eq:lower-trajectory-region}, every history of the completed
objective satisfies \(|x_t|\le2\gamma T\sqrt T\), so its iterates never
visit the modified region. Hence all profiles above remain unchanged
at every iterate, and
\begin{equation}
\label{eq:staircase-global-objective}
 f(0)-\inf f=1,\qquad
 |f'(x)|\le
 \max\left\{
 \frac{3(1-\beta_1)\gamma\sqrt T}
      {256(1-\beta_1/\sqrt{\beta_2})},a\right\}
 \le C\gamma\sqrt T
 \quad (|x|\le2\gamma T\sqrt T).
\end{equation}
Every reachable negative node remains flat. The update cap used here
holds without a gradient bound, so this reachable-region bound is
available on every actual prefix before any packet or landing analysis.

The oracle is a predictable phase rule. All failures, timeouts,
cooldowns, and clocks not explicitly assigned a law use zero noise.
The charging phase must finish by clock \(\lfloor T/8\rfloor\).
Until its first nonzero atom, use
\begin{equation}
\label{eq:staircase-warmup-law}
\begin{aligned}
 &\Pp\bigl(\xi_t=[\log(eT)]^4\sqrt{T\beta_2v_{t-1}}
                       \mid\mathscr F_{t-1}\bigr)\\
 &\quad=\Pp\bigl(\xi_t=-[\log(eT)]^4\sqrt{T\beta_2v_{t-1}}
                       \mid\mathscr F_{t-1}\bigr)\\
 &\quad=\frac{\sigma^\pp}
 {16[\log(eT)]^{4\pp}(T\beta_2v_{t-1})^{\pp/2}},
\end{aligned}
\end{equation}
with the remaining probability at zero. Before this event,
\(x_t=m_{t-1}=0\) and \(v_{t-1}=v\beta_2^t\). Its total event
probability is at least \(cT^{-\pp/2}[\log(eT)]^{-4\pp}\).
For all sufficiently large \(T\), the law is a probability distribution,
is centered, and has conditional \(\pp\)-moment \(\sigma^\pp/8\).

Accept either sign, use the cooldown in \eqref{eq:staircase-cooldown},
and initialize the integer counter at \(+4\) after a negative atom
and at \(-4\) after a positive atom. If this event and cooldown do not
finish by the charging deadline, stop unsuccessfully. If the event
clock is \(w\), then
\begin{equation}
\label{eq:staircase-warmup-bank}
 v_w=v\beta_2^{w+1}\bigl(1+[\log(eT)]^8\bigr),\qquad
 v_t\ge \frac v4[\log(eT)]^8\quad(w\le t<T).
\end{equation}
Ignoring true gradients and damping, its full momentum packet moves by
\[
 \pm\frac{(1-\beta_1)\gamma\sqrt T}
          {1-\beta_1/\sqrt{\beta_2}}\,
       \frac{[\log(eT)]^4}{\sqrt{1+[\log(eT)]^8}}.
\]
This is four cells of \eqref{eq:staircase-positive-profile}, with error
\(O(\gamma\sqrt T[\log(eT)]^{-8})\).

We compare this ideal packet with the actual one using
\eqref{eq:staircase-global-objective}, which applies on every actual
prefix. Over the cooldown, additional squared gradients perturb the
pure-decay accumulator by a relative amount at most
\(C\gamma^2\log(eT)\), using \eqref{eq:lower-memory-floor}.
Damping changes reciprocal denominators by at most a relative
\(C[\log(eT)]^{-4}\), using \eqref{eq:staircase-warmup-bank}.
The total gradient-driven displacement is at most
\(C\gamma^2\sqrt T\log(eT)\).
The geometric ideal tail during the final half-cooldown is at most
\(C\gamma\sqrt T\,T^{-10}\), since
\[
 \left(\frac{\beta_1}{\sqrt{\beta_2}}\right)^{
       20\log(eT)/(1-\beta_1)-1}\le CT^{-10}.
\]
For \(\beta_1=0\), this tail is zero. Thus throughout the final
half-cooldown the distance to the prescribed node is at most
\begin{equation}
\label{eq:staircase-warmup-error}
 C\gamma\sqrt T\left(
 [\log(eT)]^{-4}
 +\gamma\log(eT)+\gamma^2\log(eT)+T^{-10}\right)
 =o(\gamma\sqrt T).
\end{equation}
By \eqref{eq:staircase-scales}, this is within its flat neighborhood.
Flatness is therefore established before it is used to decay momentum.
The warmup shock has magnitude at most \(C[\log(eT)]^4\sqrt T\le T\).
At the first waiting clock \(t\) after this cooldown,
\begin{equation}
\label{eq:staircase-flushed-momentum}
 |m_{t-1}|\le T^{-18}.
\end{equation}
Indeed the raw moment before the flat half is at most \(CT\), and
\(\beta_1^{20\log(eT)/(1-\beta_1)-O(1)}CT\le T^{-18}\).
When \(\beta_1=0\), the outgoing moment is zero.

At a later waiting clock, while the counter is below
\eqref{eq:staircase-counter-threshold}, use
{\begin{equation}
\label{eq:staircase-event-law}
\begin{gathered}
 H=\sqrt{T\beta_2v_{t-1}/3},\qquad
 q=\frac{\sigma^\pp(1+3\sqrt{3/7})}
 {8[3\sqrt{3/7}+(3\sqrt{3/7})^\pp]H^\pp},\\
 \Pp(\xi_t=-H\mid\mathscr F_{t-1})
    =\frac{3\sqrt{3/7}}{1+3\sqrt{3/7}}q,\qquad
 \Pp(\xi_t=3\sqrt{3/7}H\mid\mathscr F_{t-1})
    =\frac{q}{1+3\sqrt{3/7}},
\end{gathered}
\end{equation}
}
and put the remaining mass at zero. The law is centered and has
conditional moment \(\sigma^\pp/8\). The floor
\eqref{eq:lower-memory-floor} ensures \(q\le1\) on every active history.
A nonzero atom increases the counter by \(+2\) or \(-3\), respectively.
After the cooldown in \eqref{eq:staircase-cooldown}, declare success
if the counter has reached \eqref{eq:staircase-counter-threshold};
otherwise resume waiting. Stop unsuccessfully upon exhausting the
budget \eqref{eq:staircase-counts}, or if the charging deadline prevents
completion. A first successful counter equals the threshold or the
next integer.

Suppose an event starts at clock \(s\) at a flat point, with
\(|m_{s-1}|\le T^{-18}\). Its accumulator is
\(v_s=\beta_2v_{s-1}+\xi_s^2/T\), and its exact shock multipliers
relative to \(\beta_2v_{s-1}\) are \(4/3\) and \(16/7\).
The ideal displacement through the update at \(s+j\) is
\begin{equation}
\label{eq:staircase-ideal-packet}
 -\frac{\gamma(1-\beta_1)\xi_s}{\sqrt{v_s}}
 \sum_{r=0}^j\left(\frac{\beta_1}{\sqrt{\beta_2}}\right)^r .
\end{equation}
For the two atoms, \(|\xi_s|/\sqrt{v_s}\) equals
\(\sqrt T/2\) or \(3\sqrt T/4\), so the full ideal displacements
are exactly two cells to the right or three cells to the left in
\eqref{eq:staircase-positive-profile}.
For every cooldown prefix the actual accumulator satisfies
\[
 v_{s+j}=\beta_2^jv_s+
       \frac1T\sum_{r=1}^j\beta_2^{j-r}f'(x_{s+r})^2,
\]
and its moment differs from the shock-only moment by
\[
 \beta_1^{j+1}m_{s-1}
 +(1-\beta_1)\sum_{r=1}^j\beta_1^{j-r}f'(x_{s+r}).
\]
The reachable-region bound \eqref{eq:staircase-global-objective},
the fixed floor, and \eqref{eq:staircase-warmup-bank} therefore give
the uniform displacement error
\begin{equation}
\label{eq:staircase-packet-error}
 C\gamma\sqrt T\left(
 \gamma\log(eT)+\gamma^2\log(eT)+[\log(eT)]^{-4}\right)
 +C\gamma|m_{s-1}|.
\end{equation}
These comparisons use no flatness during the cooldown.

The errors from the warmup, all allowed packets, their final-half
geometric tails, and quiet waiting have total size, divided by
\(\gamma\sqrt T\), at most
\begin{equation}
\label{eq:staircase-accumulated-error}
 C\log(eT)\left(
 [\log(eT)]^{-4}+\gamma\log(eT)
       +\gamma^2\log(eT)+T^{-9}\right)=o(1).
\end{equation}
For example, the two terms involving the stepsize are bounded by
\(C[\log(eT)]^{5/2}/\sqrt T\) and \(C[\log(eT)]^3/T\).
These estimates close an induction over the actual events: every
waiting point is within \(o(\gamma\sqrt T)\) of its counter node,
every final half-cooldown is flat, and every outgoing waiting
moment satisfies \eqref{eq:staircase-flushed-momentum}.

The needed raw-amplitude bound is available within the same induction.
The verified earlier shock multipliers and reachable gradient bound
give, through the event budget \eqref{eq:staircase-counts},
\begin{equation}
\label{eq:staircase-coarse-bank}
 v_t\le CT^{1/8}\bigl([\log(eT)]^8+\gamma^2T\bigr),\qquad
 |\xi_t|\le CT^{9/16}
                 \bigl([\log(eT)]^4+\gamma\sqrt T\bigr)\le T.
\end{equation}
Here
\((16/7)^{\lfloor(2-\pp)\log T/[4\pp\log(16/7)]\rfloor}
 \le T^{1/8}\).
Thus the raw momentum before each flat half-cooldown is at most \(CT\),
which gives \eqref{eq:staircase-flushed-momentum} without any later
calendar estimate. Quiet waiting remains flat: before a purported
first exit, its gradient is zero and its residual movement is at most
\begin{equation}
\label{eq:staircase-quiet-displacement}
 C\gamma T^{-18}\sum_{j\ge0}\beta_1^j\le C\gamma T^{-18}.
\end{equation}
This is smaller than the flat-neighborhood margin, excluding the
first exit and justifying its contribution in
\eqref{eq:staircase-accumulated-error}.

Truncation causes no boundary problem. Before the first hit, an upward
target is at most one node beyond the threshold in
\eqref{eq:staircase-counter-threshold}. The ideal packet moves monotonically
between its two nodes, and its deviation is controlled by
\eqref{eq:staircase-packet-error}. That last target node has a flat
neighborhood by \eqref{eq:staircase-negative-profile}. The warmup
targets are the nodes \(+4\) and \(-4\), below the positive threshold.
The event budget bounds every possible counter node and its flat
neighborhood in absolute value by \(C\gamma\sqrt T\log(eT)\).
For large \(T\) these neighborhoods lie inside
\([-2\gamma T\sqrt T,2\gamma T\sqrt T]\), entirely to the right
of the gap-completion cutoff.

We next estimate charging time. Apart from the preliminary shock and
later shock multipliers, nonzero true-gradient deposits occur only
during at most \(C[\log(eT)]^2\) cooldown clocks. Their total before
later shock multiplications is at most
\(C\gamma^2[\log(eT)]^2=o(1)\). After \(j\) staircase events,
the exact shock multipliers therefore give the refined bound
\begin{equation}
\label{eq:staircase-refined-bank}
 v_t\le C[\log(eT)]^8(16/7)^j.
\end{equation}
The next event hazard in \eqref{eq:staircase-event-law} is at least
\begin{equation}
\label{eq:staircase-hazard}
 cT^{-\pp/2}[\log(eT)]^{-4\pp}(16/7)^{-\pp j/2}.
\end{equation}
The preliminary event has the same bound with \(j=0\). Couple the
actual waiting times, only until success or failure, to geometric
variables with these lower hazards. Summing their expectations through
the explicit event budget \eqref{eq:staircase-counts}, and adding all
cooldowns, bounds the expected dominating duration by
\begin{equation}
\label{eq:staircase-calendar}
 CT^{(3\pp+2)/8}[\log(eT)]^{4\pp}
       +C[\log(eT)]^2=o(T).
\end{equation}
Indeed the sum is geometric, and its last reciprocal hazard is at
most \(CT^{\pp/2+(2-\pp)/8}[\log(eT)]^{4\pp}\).
The exponent \((3\pp+2)/8\) is strictly less than one.

Each staircase event sign can be sampled independently of its event
indicator and previous signs. Its counter increment is \(+2\) with
probability \(3\sqrt{3/7}/(1+3\sqrt{3/7})\), and \(-3\) otherwise.
Its positive mean is
\({(6\sqrt{3/7}-3)/(1+3\sqrt{3/7})}\).
The threshold in \eqref{eq:staircase-counter-threshold} is one half of
this mean times the allowed number of events, rounded down. Hoeffding's
inequality, including either initial counter \(+4\) or \(-4\), bounds
the probability that the abstract final counter falls below that
threshold by \(\exp[-c\log T]=o(1)\).

For precision, pre-sample the allowed independent signs and the
uniforms for the geometric waiting comparison. The actual process
uses them only until its first threshold hit, or the event budget.
Unused signs and waiting variables are abstract and do not continue
Adam past the truncated staircase. If the abstract walk hits within
the budget and the dominating duration is at most \(T/8-O(1)\),
the actual process completes that hit and cooldown by the charging
deadline. The hazard bounds are needed only before this hit and
before the deadline. Markov's inequality in
\eqref{eq:staircase-calendar} and the preceding Hoeffding bound show
that charging succeeds with probability \(1-o(1)\), without assuming
independence between these two events.

On success and during subsequent quiet waiting, the state satisfies
\begin{equation}
\label{eq:staircase-charged-state}
\begin{gathered}
 x_t=\frac{k(1-\beta_1)\gamma\sqrt T}
               {4(1-\beta_1/\sqrt{\beta_2})}+o(\gamma\sqrt T),
 \qquad f'(x_t)=0,\qquad |m_{t-1}|\le T^{-18},\\
 v_{t-1}\le C[\log(eT)]^8T^{(2-\pp)/(4\pp)},
\end{gathered}
\end{equation}
where the actual integer counter \(k\) equals the threshold in
\eqref{eq:staircase-counter-threshold} or its successor.
All charging failures use zero noise thereafter. On success wait
quietly until clock \(\lfloor T/4\rfloor\). From then until, but not
including, \(\lfloor T/2\rfloor\), use
\begin{equation}
\label{eq:staircase-launch-law}
 M=\sigma T^{1/\pp},\qquad
 \Pp(\xi_t=M\mid\mathscr F_{t-1})
 =\Pp(\xi_t=-M\mid\mathscr F_{t-1})=\frac1{16T},
\end{equation}
with remaining mass at zero, until its first nonzero event.
After either sign, or the end of the window, stop noise permanently.
This law is centered and has conditional moment \(\sigma^\pp/8\).
Conditional on every successful charging history, the first launch
is negative within its window with probability
\begin{equation}
\label{eq:staircase-launch-probability}
 \frac12\left[
 1-\left(1-\frac1{8T}\right)^{
          \lfloor T/2\rfloor-\lfloor T/4\rfloor}\right]\ge c>0.
\end{equation}
Thus charging followed by a favorable launch has constant positive
probability.

Let this negative launch occur at clock \(s\). By
\eqref{eq:staircase-charged-state}, its starting true gradient is zero,
and
\begin{equation}
\label{eq:staircase-launch-bank}
 v_s=\beta_2v_{s-1}+\sigma^2T^{2/\pp-1},\qquad
 v_t\ge\frac{\sigma^2}{4}T^{2/\pp-1}\quad(s\le t<T).
\end{equation}
Moreover,
\begin{equation}
\label{eq:staircase-launch-bank-ratio}
 \frac{v_{s-1}}{\sigma^2T^{2/\pp-1}}
 \le C[\log(eT)]^8T^{-3(2-\pp)/(4\pp)}=o(1).
\end{equation}
The complete undamped ideal packet has displacement
\begin{equation}
\label{eq:staircase-launch-displacement}
\begin{aligned}
 &\frac{\gamma(1-\beta_1)M}
        {(1-\beta_1/\sqrt{\beta_2})\sqrt{v_s}}\\
 &\quad=
 \frac{(1-\beta_1)\gamma\sqrt T}{1-\beta_1/\sqrt{\beta_2}}
 \left(1+\frac{\beta_2v_{s-1}}{\sigma^2T^{2/\pp-1}}\right)^{-1/2}
 =
 \frac{(1-\beta_1)\gamma\sqrt T}{1-\beta_1/\sqrt{\beta_2}}
       +o(\gamma\sqrt T).
\end{aligned}
\end{equation}
It therefore advances four cells, up to a vanishing relative error,
from either possible charged node.

For the cooldown length \eqref{eq:staircase-cooldown}, compare this
launch to its ideal packet as in \eqref{eq:staircase-packet-error},
now using the denominator floor
\(\sigma T^{1/\pp-1/2}/2\) from \eqref{eq:staircase-launch-bank}.
The reachable gradient bound \eqref{eq:staircase-global-objective}
holds even while crossing the last positive bump and the negative
ramp. Added squared gradients perturb the pure-decay denominator by
a relative amount at most
\(C\gamma^2T^{1-2/\pp}\log(eT)\); damping perturbs its reciprocal
by at most \(CT^{1/2-1/\pp}\). The true-gradient and incoming-momentum
displacements are at most
\(C\gamma^2T^{1-1/\pp}\log(eT)\) and
\(C\gamma T^{-18}T^{1/2-1/\pp}\), respectively.
Consequently the uniform displacement error is at most
\begin{equation}
\label{eq:staircase-launch-error}
\begin{aligned}
 C\gamma\sqrt T\bigl[
 &\gamma^2T^{1-2/\pp}\log(eT)+T^{1/2-1/\pp}\\
 &+\gamma T^{1/2-1/\pp}\log(eT)\bigr]
 +C\gamma T^{-18}T^{1/2-1/\pp}
 =o(\gamma\sqrt T).
\end{aligned}
\end{equation}
Here \(\pp<2\) and the given stepsize interval make every normalized
term tend to zero. The ideal tail during the final half-cooldown is
again \(O(\gamma\sqrt T\,T^{-10})\). Thus each iterate in that half
satisfies
{\begin{equation}
\label{eq:staircase-launch-landing}
 x_t=\frac{(k+4)(1-\beta_1)\gamma\sqrt T}
                {4(1-\beta_1/\sqrt{\beta_2})}+o(\gamma\sqrt T).
\end{equation}
}
The counter \(k\) is the threshold or its successor, so these
landings are two or three cells beyond the origin of the negative
profile \eqref{eq:staircase-negative-profile}. By
\eqref{eq:staircase-parameter-limits}, they are at least
\(\gamma\sqrt T/4\) past the plateau's left endpoint and at least
\(128\gamma aT^{3/2-1/\pp}/\sigma\) before its right endpoint.
Hence the true gradient is exactly \(-a\) throughout the final
half-cooldown. This proves entry before using the constant gradient
in the momentum recursion.

The launch amplitude in \eqref{eq:staircase-launch-law} is at most
\(T\) for large \(T\), so the raw moment entering this half is at
most \(CT\). On it, \(m_t+a=\beta_1(m_{t-1}+a)\), giving
\begin{equation}
\label{eq:staircase-launch-momentum}
 m_{s+\lceil40\log(eT)/(1-\beta_1)\rceil}=-a+O(T^{-18}).
\end{equation}
For \(\beta_1=0\), equality with \(-a\) is exact.
The slope in \eqref{eq:staircase-geometry} satisfies \(a\gg T^{-18}\),
so this moment is negative with magnitude at most \(2a\).

Until a hypothetical first exit after the cooldown, the gradient
is \(-a\), so \(-2a\le m_t<0\). Every update moves right, excluding
a left exit. By \eqref{eq:staircase-launch-bank}, the total remaining
rightward movement is at most
{\begin{equation}
\label{eq:staircase-retention}
 \frac{4\gamma aT^{3/2-1/\pp}}{\sigma}
 <\frac{128\gamma aT^{3/2-1/\pp}}{\sigma}.
\end{equation}
}
The right side is the available margin just established.
Applying this bound through a first possible exit excludes a right
exit too. Thus the gradient remains \(-a\) for every remaining
scored iterate.

The launch occurs before \(T/2\), and the cooldown
\eqref{eq:staircase-cooldown} is \(o(T)\). At least \(T/3\) scored
iterates therefore have squared gradient \(a^2\) on an event of
constant positive probability. By \eqref{eq:staircase-geometry},
\[
 \frac1T\sum_{t=0}^{T-1}\E|f'(x_t)|^2
 \ge ca^2\ge c\gamma T^{1/\pp-1/2}\log(eT),
\]
which proves \eqref{eq:scalar-staircase-lower}.

Finally, each noise law
\eqref{eq:staircase-warmup-law}, \eqref{eq:staircase-event-law},
and \eqref{eq:staircase-launch-law} is centered with conditional
moment \(\sigma^\pp/8\). At most one is active per clock, and all
other clocks use zero noise, including failed and stopped histories.
Every phase decision uses only the preceding state, observed event,
integer counter, and fixed deadlines, so the policy is predictable.
The exact gap and global smoothness follow from the completed objective
in \eqref{eq:staircase-global-objective}; every actual-prefix comparison
uses only its unchanged reachable region.
\end{proof}

\subsection{Combining the stepsize ranges}

We now combine the scalar constructions over every positive base
stepsize.

{\begin{proposition}[Scalar lower bound at every stepsize]
\label{prop:minimax-normalized}
For every fixed \(1<\pp\le2\), there are \(c,T_0>0\), depending only
on the fixed problem parameters, such that for every \(T\ge T_0\)
and every \(\gamma>0\), a scalar admissible objective and predictable
oracle with exact unit initial gap satisfy
\begin{equation}
\label{eq:lower-spliced-bound}
 \frac1T\sum_{t=0}^{T-1}\E|f'(x_t)|^2\ge c\begin{cases}
  {1,}&{1<\pp\le\frac65,}\\[1mm]
  {T^{\frac3\pp-\frac52},}&{\frac65<\pp<\frac43,}\\[1mm]
  {{\sqrt{\log(eT)}\,T^{\frac1\pp-1}},}&{\frac43\le\pp<2,}\\[1mm]
  {T^{-1/2},}&{\pp=2.}
 \end{cases}
\end{equation}
\end{proposition}

\begin{proof}
For the small-stepsize constructions, use the objective
\eqref{eq:lower-def-plateau-objective}, now with any slope \(a\in(0,1]\)
specified below and
\begin{equation}
\label{eq:harmonic-plateau-width}
 \ell=\frac{1-a^2/2}{a}\asymp\frac1a.
\end{equation}
It has exact unit initial gap, derivative \(a\) on
\([-\ell,\infty)\), and \(|f'|\le a\) globally. Apply the harmonic
oracle from clock zero. Lemma~\ref{lem:harmonic-bank} and
\eqref{eq:harmonic-plateau-width} imply
\begin{equation}
\label{eq:harmonic-plateau-retention}
 \frac1\ell\E\left[\sum_{t=0}^{T-1}|x_{t+1}-x_t|\right]
 \le C\left[a^2\gamma T^{3/2-1/\pp}
       +a\gamma\sqrt T\log(eT)+\gamma a^2\right].
\end{equation}
Whenever the right side is at most \(1/8\), Markov's inequality gives
probability at least \(3/4\) of total variation at most \(\ell/2\).
On this event every observed derivative equals \(a\), giving expected
average squared derivative at least \(3a^2/4\).

First let \(1<\pp<{4/3}\). For
\(\gamma\le T^{1/\pp-3/2}\), take \(a\) to be a sufficiently small
fixed positive constant. The right side of
\eqref{eq:harmonic-plateau-retention} is at most
\[
 C\left[a^2+aT^{1/\pp-1}\log(eT)
              +a^2T^{1/\pp-3/2}\right].
\]
The last two terms vanish because \(\pp>1\). Choosing \(a\) small
and then \(T\) large gives a constant lower bound throughout this
stepsize range. For every
\(\gamma\ge T^{1/\pp-3/2}\),
Lemma~\ref{lem:charged-plateau} gives
\(c\min\{1,{T^{3/\pp-5/2}}\}\). These bounds prove
\eqref{eq:lower-spliced-bound} for \(1<\pp<{4/3}\), including the
constant branch \(1<\pp\le6/5\).

{The same events give lower bounds for the expected gradient
norm. In the small-stepsize range, every observed derivative equals the
fixed positive slope \(a\) with probability at least \(3/4\).
In the remaining range, \eqref{eq:charged-success} and
\eqref{eq:charged-retention} retain \(|f'(x_t)|=a\), with \(a\) from
\eqref{eq:charged-parameters}, for at least \(3T/4\) clocks with
probability at least \(c\). The expected average absolute derivative is
therefore at least \(ca\), giving \(\Omega(1)\) for \(1<\pp\le6/5\)
and \(\Omega(T^{3/(2\pp)-5/4})\) for \(6/5<\pp<4/3\), uniformly over
\(\gamma>0\). The scalar embedding below preserves these payoffs.}

{Next let \(4/3\le\pp<2\). For
\(\gamma\sqrt T\le[\log(eT)]^{-1/2}\), choose the slope in
\eqref{eq:harmonic-plateau-width} by
\begin{equation}
\label{eq:harmonic-highp-slope}
 a^2=c\sqrt{\log(eT)}\,T^{1/\pp-1},\qquad a>0,
\end{equation}
with a sufficiently small fixed positive constant. Then
\(a\le1\) for large \(T\), and the first term in
\eqref{eq:harmonic-plateau-retention} is at most a fixed constant
times the chosen constant in \eqref{eq:harmonic-highp-slope}.
The second term is at most
\(Ca\sqrt{\log(eT)}
 =O([\log(eT)]^{3/4}T^{(1/\pp-1)/2})=o(1)\),
and the third also tends to zero. The preceding retention argument
therefore gives the target
\(c\sqrt{\log(eT)}T^{1/\pp-1}\).
For
\[
 [\log(eT)]^{-1/2}\le\gamma\sqrt T
                          \le[\log(eT)]^{1/2},
\]
Lemma~\ref{lem:scalar-staircase} gives
\(c\gamma\sqrt T\log(eT)T^{1/\pp-1}\), which is at least the same
target. Finally, for
\(\gamma\ge\sqrt{\log(eT)/T}\), apply
Lemma~\ref{lem:minimax-rare}. At this joining stepsize the three
entries of its minimum in \eqref{eq:minimax-rare} are
\[
 \log(eT),\qquad
 \sqrt{\log(eT)}T^{1/\pp-1},\qquad T^{2/\pp-1}.
\]
Each dominates the target, and each is nondecreasing in \(\gamma\).
This covers every remaining stepsize.

At \(\pp=2\), for \(\gamma\le T^{-1/2}\), use the plateau
\eqref{eq:harmonic-plateau-width} with
\begin{equation}
\label{eq:harmonic-p2-slope}
 a^2=cT^{-1/2},\qquad a>0.
\end{equation}
The right side of \eqref{eq:harmonic-plateau-retention} is at most
the small fixed constant times \(C\), plus
\(O(T^{-1/4}\log(eT))=o(1)\). This gives \(cT^{-1/2}\).
For \(\gamma\ge T^{-1/2}\), the three entries of
\eqref{eq:minimax-rare} at the joining point are
\(1,T^{-1/2},1\), and they are nondecreasing in \(\gamma\).
The same target follows from Lemma~\ref{lem:minimax-rare}.

}{All plateau and staircase instances above already have exact initial
gap one. The quadratic used by Lemma~\ref{lem:minimax-rare} has gap
zero; apply Lemma~\ref{lem:exact-gap-padding} at any deterministic
\(A<-2\gamma T\sqrt T\). By \eqref{eq:lower-trajectory-region},
this gives exact gap one without changing any trajectory, oracle law,
or payoff. The constants and thresholds in all the finitely many
stepsize ranges depend only on the fixed parameters. Taking their
minimum and maximum, respectively, proves the proposition uniformly
over \(\gamma>0\).
}\end{proof}
}

\subsection{Formal statement and arbitrary fixed dimension}
\label{app:gap-transfer}
\label{app:fixed-embedding}

{\begin{theorem}[Formal statement of Theorem~\ref{thm:lower}]
\label{thm:lower-formal}
Set \(L=1\). Fix \(1<\pp\le2\), an integer \(d\ge1\),
\(v,\sigma>0\), \(\epsilon\ge0\), and \(0\le\beta_1<1\),
independently of \((T,\gamma)\), and set \(\beta_2=1-1/T\).
There are \(c,T_{\mathrm l}>0\), depending only on these fixed
parameters, such that, for every \(T\ge T_{\mathrm l}\) and every
\(\gamma>0\), an objective and a predictable oracle satisfying
Assumptions~\ref{ass:objective}--\ref{ass:oracle}, with exact initial
gap \(\Delta_f=1\), give
\begin{equation}
\label{eq:minimax-lower-explicit}
\begin{aligned}
 &\frac1T\sum_{t=0}^{T-1}\E\|\nabla f(\mathbf x_t)\|^2\\
 &\quad\ge c\begin{cases}
  {1,}&{1<\pp\le\frac65,}\\[1mm]
  {\max\left\{\min\{1,(\gamma T)^{-1}\},T^{\frac3\pp-\frac52}\right\},}
       &{\frac65<\pp<\frac43,}\\[1mm]
  {\max\left\{\min\{1,(\gamma T)^{-1}\},
       {\sqrt{\log(eT)}\,T^{\frac1\pp-1}}\right\},}&{\frac43\le\pp<2,}\\[1mm]
  {\max\left\{\min\{1,(\gamma T)^{-1}\},T^{-1/2}\right\},}&{\pp=2.}
 \end{cases}
\end{aligned}
\end{equation}
The objective and complete oracle policy may depend on the announced
\((T,\gamma)\), but are fixed before the run. In particular, every
positive stepsize rule independent of the instance has worst-case
risk bounded below by the corresponding rate in
\eqref{eq:lower-spliced-bound} in every fixed dimension.
\end{theorem}

\begin{proof}
For each announced \((T,\gamma)\),
Proposition~\ref{prop:minimax-normalized} supplies a scalar objective
with exact initial gap one and the payoff in
\eqref{eq:lower-spliced-bound}.
Lemma~\ref{lem:gap-plateau} independently supplies a scalar objective
with exact unit gap and payoff
\[
 \min\left\{1,
       \frac{\epsilon+\sqrt v/2}{2\gamma T}\right\}
 \ge c\min\{1,1/(\gamma T)\}.
\]
Select the construction with the larger guaranteed payoff before
sampling its oracle. Both have the same prescribed initialization,
smoothness, and conditional noise budget.

{For its scalar objective \(f^{(1)}\) and noise \(\xi_t^{(1)}\), set
\[
 f(x_1,\ldots,x_d)=f^{(1)}(x_1),\qquad
 \xi_t=(\xi_t^{(1)},0,\ldots,0).
\]
The initial gap stays one, and
\[
 \|\nabla f(\mathbf x)-\nabla f(\mathbf y)\|
 =|(f^{(1)})'(x_1)-(f^{(1)})'(y_1)|
 \le|x_1-y_1|\le\|\mathbf x-\mathbf y\|.
\]
The conditional mean is zero and the full-vector moment satisfies
\[
 \E[\|\xi_t\|^\pp\mid\mathscr F_{t-1}]
 =\E[|\xi_t^{(1)}|^\pp\mid\mathscr F_{t-1}]
 \le\sigma^\pp.
\]
Every inactive coordinate has zero iterate and first moment; its
second moment is \(\beta_2^{t+1}v\). The first coordinate consequently
follows the scalar recursion exactly, and its payoff is unchanged.
This proves \eqref{eq:minimax-lower-explicit} with constants uniform
over \(\gamma>0\). The translation argument in
Appendix~\ref{app:formal} gives the same conclusion for any prescribed
initial point. Applying the construction at each announced
\(\gamma=\gamma(T)>0\) proves the final assertion.
}\end{proof}
}

\subsection{Comparison in the squared-gradient criterion}
\label{app:squared-comparison}

For the same normalization \(L=\Delta_f=1\) and fixed \(\sigma>0\),
\citet[Theorem~3.1]{nguyen2023improved} provides a clipped-SGD
high-probability bound on the average squared gradient norm.
Its proof uses conditional centering, conditional \(\pp\)-moment bounds,
and conditional exponential-moment estimates, so the same argument
applies to the predictable oracle policies of Assumption~\ref{ass:oracle}.
Take its failure probability to be \(T^{-4}\), for \(T\ge2\).
Writing \(\eta\) and \(\lambda\) for that algorithm's stepsize and
clipping threshold, its prescribed parameters satisfy
\[
 \|x_{t+1}-x_t\|\le\eta\lambda
 =\frac{T^{-(\pp-1)/(3\pp-2)}}{32\log T}.
\]
Smoothness and the unit initial gap give, on every sample path,
\[
 \max_{0\le t<T}\|\nabla f(x_t)\|^2
 \le\bigl(\sqrt2+T\eta\lambda\bigr)^2=O(T^2).
\]
Splitting the expectation over the success and failure events therefore yields
\[
 \frac1T\sum_{t=0}^{T-1}\E\|\nabla f(x_t)\|^2
 \le O\!\left((\log T)^{\pp/(\pp-1)}
                   T^{-2(\pp-1)/(3\pp-2)}\right)+O(T^{-2})
 =\wtO\!\left(T^{-2(\pp-1)/(3\pp-2)}\right),
\]
uniformly over the admissible instances. Here \(\wtO\) suppresses
logarithmic factors. This rate vanishes for every \(\pp>1\), whereas
Theorem~\ref{thm:lower-formal} gives constant Adam risk for \(\pp\le6/5\).
For \(6/5<\pp<4/3\),
\[
 \frac{2(\pp-1)}{3\pp-2}
 >\frac{\pp-1}{\pp}>\frac52-\frac3\pp,
\]
and for \(4/3\le\pp<2\),
\[
 \frac{2(\pp-1)}{3\pp-2}-\frac{\pp-1}{\pp}
 =\frac{(\pp-1)(2-\pp)}{\pp(3\pp-2)}>0.
\]
Thus the polynomial gap dominates all logarithmic factors, proving
strict suboptimality throughout \(1<\pp<2\) in the expected average
squared-gradient criterion, even after optimizing Adam's constant
base stepsize. The comparison concerns the parameter family of
Section~\ref{sec:setup-momentum}.

\clearpage
\begingroup
\hypersetup{linkcolor=black,citecolor=black,urlcolor=black}
\section{Complete Bias Correction}
\label{app:bias-correction}

Algorithm~\ref{alg:adam-bias-correction} gives the completely corrected
iteration in the notation of Algorithm~\ref{alg:adam}. Throughout this
appendix, $\beta_2=1-1/T$ and $\beta_1\in[0,1)$ is fixed independently
of $T$; all vector operations are coordinatewise.

\begin{algorithm}[H]
\caption{Adam with complete bias correction}
\label{alg:adam-bias-correction}
\begin{algorithmic}[1]
\setlength{\itemsep}{2pt}
\State \textbf{Input:} Stochastic oracle satisfying Assumption~\ref{ass:oracle};
  initial point \(\mathbf x_0\in\R^d\);
  nominal stepsizes \(\{\alpha_t\}_{t=0}^{T-1}\);
  coefficients \(\beta_1,\beta_2\in[0,1)\);
  \(v,\epsilon\ge0\) with \(v+\epsilon>0\); number of iterations \(T\).
\State \textbf{Initialize:} \(\mathbf x_{-1}=\mathbf x_0\),
  \(\mathbf m_{-1}=0\), \(\mathbf v_{-1}=v\one\).
\For{\(t=0\) \textbf{to} \(T-1\)}
  \State Draw \(\xi_t\) from the selected conditional row and compute
    \(g_t\gets\nabla f(\mathbf x_t)+\xi_t\).
  \State Update the first moment state:
    \(\mathbf m_t\gets\beta_1\mathbf m_{t-1}+(1-\beta_1)g_t\).
  \State Update the second moment state:
    \(\mathbf v_t\gets\beta_2\mathbf v_{t-1}+(1-\beta_2)(g_t\odot g_t)\).
  \State Correct both moment states:
    \(\widehat{\mathbf m}_t\gets\mathbf m_t/(1-\beta_1^{t+1})\),
    \(\widehat{\mathbf v}_t\gets\mathbf v_t/(1-\beta_2^{t+1})\).
  \State Update the iterate:
    \(\mathbf x_{t+1}\gets\mathbf x_t-
      \alpha_t\frac{\widehat{\mathbf m}_t}
      {\sqrt{\widehat{\mathbf v}_t}+\epsilon\one}\).
\EndFor
\State \textbf{Output:} Final iterate \(\mathbf x_T\).
\end{algorithmic}
\end{algorithm}

Bias correction and its interaction with initialization and stepsizes
have been studied under several conventions
\citep{kingma2015adam,zou2019sufficient,chen2022practical,
defossez2022simple,zhang2022adam,li2023convergence,hong2024convergence}.
Two treatments are particularly relevant here: incorporating the
correction factors into a deterministic learning-rate schedule with
positive second-moment initialization, and retaining a constant nominal
learning rate with zero-initialized moments. We analyze both settings
under the objective and conditional full-vector noise assumptions of
Section~\ref{sec:setup-assumptions}.

\paragraph{Positive initialization and a compensating learning rate.}
Using the effective-learning-rate reparameterization of
\citet[Remark~1]{zou2019sufficient} and
\citet[Remark~1]{chen2022practical}, choose
\begin{equation}
\label{eq:bc-scheduled-reduction}
\begin{gathered}
 \alpha_t=\gamma\frac{1-\beta_1^{t+1}}
                         {\sqrt{1-\beta_2^{t+1}}},\qquad v>0,\\
 \mathbf x_{t+1}=\mathbf x_t-\gamma
 \frac{\mathbf m_t}
 {\sqrt{\mathbf v_t}+\epsilon\sqrt{1-\beta_2^{t+1}}\one}.
\end{gathered}
\end{equation}
The second line follows exactly by substituting the two bias corrections.
For $\epsilon=0$, it is Algorithm~\ref{alg:adam} with identical trajectories.
For fixed $\epsilon>0$, the effective damping
$\epsilon\sqrt{1-\beta_2^{t+1}}$ is bounded and nondecreasing, with
total variation at most $\epsilon$. For $T\ge2$, the floor
$v_{t,i}\ge v/4$ bounds its additional momentum-variation term by
$O(\gamma\sqrt{T/v}\,\epsilon)$, which the existing descent estimates
absorb. The chord estimate of
Lemma~\ref{lem:chord} applies at each clock, and monotonicity preserves
the forward stepsize comparison used by the lower-bound constructions.
Thus the sharp rates of Proposition~\ref{prop:upper-minimax} and
Theorem~\ref{thm:lower} carry over to this family indexed by $\gamma>0$.

\paragraph{Zero initialization and a constant nominal learning rate.}
Zero initialization with both correction factors and a constant nominal
learning rate is used in Algorithm~1 of \citet{kingma2015adam} and
the analyses of \citet{li2023convergence,hong2024convergence}.
We take $v=0$, $\alpha_t=\gamma$, and fixed $\epsilon>0$.
We retain the core chord cancellation and replace the positive initial
accumulator floor by damping-regularized deposits. We track
$T(1-\beta_2^{t+1})\asymp t+1$ in the momentum coefficients and
use the geometric momentum weights to control their variation.
Prefix averages of squared noise then control the denominator when
converting adaptive energy into the squared-gradient risk; see
\eqref{bc:eq:zero-poly-deposits}, \eqref{bc:eq:zero-poly-forward}, and
\eqref{bc:eq:zero-poly-risk-conversion}.
The resulting upper and lower bounds preserve the polynomial minimax
rates and the phase transition at $\pp=6/5$; see
Section~\ref{bc:app:zero-init-complete-bc}.

Generic positive constants $c,C$ and horizon thresholds may depend on
the fixed model parameters, but not on $T$, the base scale $\gamma$, the
admissible objective, or the predictable oracle policy. Auxiliary
sequences are local to the proof in which they are defined.

\subsection{Zero initialization with a constant learning rate}
\label{bc:app:zero-init-complete-bc}

We retain complete standard bias correction and a constant nominal
learning rate, and initialize both raw moment states at zero. With a
fixed positive nominal damping, the polynomial minimax rates and the
phase transition at $\pp=6/5$ are preserved. The following upper and
lower estimates use the same conditional central $\pp$-moment oracle
class as the preceding results.

\subsubsection{Upper bounds}
\label{bc:sec:zero-poly-upper}

This subsection considers complete standard bias correction with zero
raw moment states and a positive damping parameter fixed independently
of the horizon. All vector operations in the updates are coordinatewise.

\begin{theorem}[Polynomial upper rates with zero initialization]
\label{bc:thm:zero-poly-upper}
Fix $1<\pp\le2$, $d\ge1$, $0\le\beta_1<1$, $L,\sigma,\epsilon>0$,
and $\Delta_f\ge0$, independently of $T$. Let $f$ be lower bounded and
$L$-smooth, with $f(x_0)-\inf f=\Delta_f$, and suppose that
\[
 \E[g_t\mid\mathscr F_{t-1}]=\nabla f(x_t),\qquad
 \E[\|g_t-\nabla f(x_t)\|^\pp\mid\mathscr F_{t-1}]\le\sigma^\pp.
\]
Run
\begin{equation}
\label{bc:eq:zero-poly-algorithm}
\begin{gathered}
 m_{-1}=v_{-1}=0,\qquad \beta_2=1-1/T,\\
 m_t=\beta_1m_{t-1}+(1-\beta_1)g_t,\qquad
 v_t=\beta_2v_{t-1}+g_t^2/T,\\
 x_{t+1}=x_t-
 \frac{\gamma m_t}{(1-\beta_1^{t+1})
 (\sqrt{v_t/(1-\beta_2^{t+1})}+\epsilon)},
 \qquad 0\le t<T.
\end{gathered}
\end{equation}
There are constants $C$ and a horizon threshold depending only on the
fixed parameters above such that
\begin{equation}
\label{bc:eq:zero-poly-upper-rate}
 \inf_{\gamma>0}\sup_{f,\,\mathrm{oracle}}
 \frac1T\sum_{t<T}\E\|\nabla f(x_t)\|^2
 \le C
 \begin{cases}
 1,&1<\pp\le6/5,\\
 \log^3(eT)\,T^{3/\pp-5/2},&6/5<\pp<4/3,\\
 \log^3(eT)\,T^{1/\pp-1},&4/3\le \pp\le2.
 \end{cases}
\end{equation}
For $\pp>6/5$, the displayed bound holds with the constant nominal
stepsize $\gamma=1/(L\sqrt T)$. For $1<\pp\le6/5$, one may instead take
$\gamma=1/(LT^{3/2})$. The supremum includes arbitrary predictable
oracle laws satisfying the stated conditional moment bound.
\end{theorem}

\begin{proof}
Write $f_* =\inf f$ and $\xi_t=g_t-\nabla f(x_t)$.
Generic constants $c,C$ may depend on the fixed parameters in the
theorem. We take $T$ sufficiently large that $\beta_2\ge(1+\beta_1^2)/2$.
The following sequence and regularized deposits will be used throughout:
\begin{equation}
\label{bc:eq:zero-poly-deposits}
 A_t=T(1-\beta_2^{t+1}),\qquad
 Q_{t,i}=\frac{g_{t,i}^2}{Tv_{t,i}+\epsilon^2 A_t}.
\end{equation}
They are analysis quantities; the damping in the actual update remains
outside the square root as in \eqref{bc:eq:zero-poly-algorithm}. For
$0\le t<T$,
\begin{equation}
\label{bc:eq:zero-poly-basic}
 \frac{t+1}{4}\le A_t\le t+1,\qquad A_t\ge1,\qquad
 Tv_{t,i}=\sum_{s=0}^t\beta_2^{t-s}g_{s,i}^2
 \ge\frac14\sum_{s=0}^t g_{s,i}^2,\qquad 0\le Q_{t,i}\le1.
\end{equation}

\paragraph{A scalar alignment estimate.}
{We first verify the estimate needed when the previous accumulator is
zero. For $a\ge0$, $e>0$, set}
\[
 D(z)=\sqrt{a+z^2}+e,\qquad
 Q(z)=\frac{z^2}{a+e^2+z^2}.
\]
If $g=h+\xi$, $\E\xi=0$, and $\E|\xi|^\pp<\infty$, then
\begin{equation}
\label{bc:eq:zero-poly-scalar-chord}
 \left[\frac{h}{D(h)}-\E\frac{g}{D(g)}\right]_+^2
 \le
 \frac{C\E|\xi|^\pp}{(\sqrt a+e)D(h)}
 \E[|g|^{2-\pp}Q(g)]\qquad(h\ge0).
\end{equation}
At $\pp=2$, the integrand on the right is $Q(g)$, including at $g=0$.
Here and below reflection gives the corresponding alignment estimate
when $h<0$.

For completeness, consider a chord $\ell<h<u$, write
$r=h-\ell$, $s=u-h$, and $Z=\max\{|\ell|,u\}$, and let $S_-$ and
$S_+$ be the secant slopes of $z/D(z)$ on $[\ell,h]$ and $[h,u]$.
This increasing response has derivative Lipschitz constant at most
$3/(\sqrt a+e)^2$, also when $a=0$. Direct subtraction of the secants
gives $D(h)S_-\le2$. Consequently, by splitting at
$Z=\sqrt a+e$,
\[
 D(h)(S_--S_+)_+^2\le\frac{C}{\sqrt a+e}Q(Z).
\]
Indeed, below that threshold the left side is at most
$CZ^2/(\sqrt a+e)^3$, while $Q(Z)\ge
Z^2/[2(\sqrt a+e)^2]$. Above the threshold, $Q(Z)\ge1/2$,
$D(h)\ge\sqrt a+e$, and $D(h)S_-\le2$ suffice. The elementary
endpoint inequality
\[
 (r^{\pp-1}+s^{\pp-1})
 \left(\frac{|\ell|^{2-\pp}Q(\ell)}r+
       \frac{|u|^{2-\pp}Q(u)}s\right)\ge\frac12Q(Z)
\]
therefore bounds the squared loss on each mean-$h$ two-point chord by
$C/[(\sqrt a+e)D(h)]$ times its centered $\pp$-moment and its weighted
deposit. Every law of mean $h$ is an exact mixture of these chords and
a possible atom at $h$: pair the measures
$(h-\ell)\Pp(g\in d\ell)$ and $(u-h)\Pp(g\in du)$ by their product,
and give $(\ell,u)$ weight
\[
 \frac{r+s}{rs\,\E[(h-g)_+]}
 (h-\ell)\Pp(g\in d\ell)\,(u-h)\Pp(g\in du).
\]
The two endpoint weights within that chord are $s/(r+s)$ and
$r/(r+s)$. The degenerate case $\E[(h-g)_+]=0$ is immediate.
Cauchy--Schwarz over this exact mixture proves
\eqref{bc:eq:zero-poly-scalar-chord}.

In the algorithm, use the predictable response
\begin{equation}
\label{bc:eq:zero-poly-response}
 D_{t,i}(z)=
 \sqrt{\frac{T\beta_2v_{t-1,i}+z^2}{A_t}}+\epsilon.
\end{equation}
{Apply \eqref{bc:eq:zero-poly-scalar-chord} to $g_{t,i}/\sqrt{A_t}$,
with $a=T\beta_2v_{t-1,i}/A_t$ and $e=\epsilon$.
The powers of $A_t$ cancel, and $\sqrt a+e\ge\epsilon$.}
Young's inequality then gives, conditionally on $\mathscr F_{t-1}$,
\begin{equation}
\label{bc:eq:zero-poly-alignment}
\begin{aligned}
 &\frac{\gamma}{1-\beta_1^{t+1}}
 \nabla_i f(x_t)\,
 \E\!\left[\frac{g_{t,i}}{D_{t,i}(g_{t,i})}
             \,\middle|\,\mathscr F_{t-1}\right]\\
 &\quad\ge
 \frac{3\gamma\,\nabla_i f(x_t)^2}
 {4(1-\beta_1^{t+1})D_{t,i}(\nabla_i f(x_t))}
 -C\gamma\sigma^\pp
 \E[|g_{t,i}|^{2-\pp}Q_{t,i}\mid\mathscr F_{t-1}].
\end{aligned}
\end{equation}
The constant here can depend on the fixed positive $\epsilon$.

\paragraph{Momentum and its changing coefficient.}
Define the actual coefficient of raw momentum and its usual auxiliary
iterate by
\begin{equation}
\label{bc:eq:zero-poly-momentum}
 {\lambda_{t,i}=
 \frac{\gamma\sqrt{A_t}}
 {(1-\beta_1^{t+1})(\sqrt{Tv_{t,i}}+\epsilon\sqrt{A_t})}},
 \qquad
 z_t=\frac{x_t-\beta_1x_{t-1}}{1-\beta_1},\qquad x_{-1}=x_0.
\end{equation}
Products involving $\lambda_{-1}m_{-1}$ are zero. The exact identities
are
\begin{equation}
\label{bc:eq:zero-poly-auxiliary}
\begin{aligned}
 z_{t+1}-z_t
 &=-\lambda_t\odot g_t+
 \frac{\beta_1}{1-\beta_1}
 (\lambda_{t-1}-\lambda_t)\odot m_{t-1},\\
 z_t-x_t&=-\frac{\beta_1}{1-\beta_1}
 \lambda_{t-1}\odot m_{t-1}.
\end{aligned}
\end{equation}
For $0\le s\le t<T$, monotonicity of $A_t$ and decay of the raw
accumulator give
\begin{equation}
\label{bc:eq:zero-poly-forward}
 \frac{\lambda_{t,i}}{\lambda_{s,i}}
 \le{2\sqrt{\frac{A_t}{A_s}}}
 \le{2\sqrt{\frac{t+1}{s+1}}}
 \le{2\sqrt{1+t-s}}.
\end{equation}
{The last factor, rather than a uniform ratio, is what is needed in the
fixed geometric momentum convolution.} Expanding
$m_t=(1-\beta_1)\sum_{s\le t}\beta_1^{t-s}g_s$ and applying
Cauchy--Schwarz and then summing the geometric kernel proves, for every
endpoint $N\le T$,
\begin{equation}
\label{bc:eq:zero-poly-square-ledger}
\begin{aligned}
 &\sum_{t<N}\|\lambda_t\odot m_t\|^2+
 \sum_{t<N}\|\lambda_{t-1}\odot m_{t-1}\|^2
 \le C\sum_{t<N}\|\lambda_t\odot g_t\|^2,\\
 &\sum_{t<N}\|\lambda_t\odot g_t\|^2
 \le C\gamma^2T\sum_{t<N,i}Q_{t,i},\qquad
 \|\lambda_t\odot m_t\|\le C\gamma\sqrt{t+1}.
\end{aligned}
\end{equation}
For the last bound one can also use
$|m_{t,i}|\le C\sqrt{Tv_{t,i}}$, which follows from
$\sum_{j\ge0}\beta_1^{2j}\beta_2^{-j}<\infty$.

The coefficient variation obeys
\begin{equation}
\label{bc:eq:zero-poly-variation-local}
 |(\lambda_{t-1,i}-\lambda_{t,i})m_{t-1,i}|
 \le C\gamma\sqrt{t+1}
 \left(Q_{t,i}+{\frac1{t+1}}+\frac1T+{\beta_1^t}\right).
\end{equation}
The left side at $t=0$ is zero; the convention $\beta_1^0=1$ is harmless.
Here is a direct verification for $t\ge1$. Split the change into the
accumulator decay, the insertion of $g_{t,i}^2$, the increase of $A_t$,
and the change of $(1-\beta_1^{t+1})^{-1}$. For the insertion, use
$|m_{t-1,i}|\le C\sqrt{T\beta_2v_{t-1,i}}$ and the scalar inequality
\[
 s\left(\frac1{s+e}-\frac1{r+e}\right)
 \le\frac{r^2-s^2}{r^2+e^2}\qquad(0\le s\le r,\ e>0).
\]
With $s^2=T\beta_2v_{t-1,i}$, $r^2=Tv_{t,i}$, and
$e=\epsilon\sqrt{A_t}$ this is precisely the $Q_{t,i}$ term of
\eqref{bc:eq:zero-poly-variation-local}. Accumulator decay has relative
size at most $C/T$. {For the change in $A_t$, the logarithmic derivative
of $\sqrt A/(\sqrt{Tv}+\epsilon\sqrt A)$ is at most $1/(2A)$,
and $(A_t-A_{t-1})/A_{t-1}\le C/(t+1)$. Finally the change of the
first-moment correction factor is at most $C\beta_1^t$.}
This proves \eqref{bc:eq:zero-poly-variation-local}. Summing it and its
square, using $Q_{t,i}^2\le Q_{t,i}$, gives
\begin{equation}
\label{bc:eq:zero-poly-variation-sums}
\begin{aligned}
 \sum_{t<N}\|(\lambda_{t-1}-\lambda_t)\odot m_{t-1}\|
 &\le C\gamma\sqrt T\left(1+\sum_{t<N,i}Q_{t,i}\right),\\
 \sum_{t<N}\|(\lambda_{t-1}-\lambda_t)\odot m_{t-1}\|^2
 &\le C\gamma^2T\left(1+\sum_{t<N,i}Q_{t,i}\right).
\end{aligned}
\end{equation}

\paragraph{Stopped deposits and the bias budget.}
For $H\ge\max\{1,\Delta_f\}$, let
\[
 \tau_H=\inf\{0\le t\le T:f(x_t)-f_*>H\},
 \qquad \inf\varnothing=T+1.
\]
Thus $\{t<\tau_H\}\in\mathscr F_{t-1}$ and
$\|\nabla f(x_t)\|^2\le2LH$ before stopping. From
\eqref{bc:eq:zero-poly-basic} and the logarithmic integral bound,
\begin{equation}
\label{bc:eq:zero-poly-log-potential}
 \sum_{t<N,i}Q_{t,i}
 \le4\sum_i\log\left(1+
                \frac{\sum_{t<N}g_{t,i}^2}{\epsilon^2}\right)
 \qquad(N\le T).
\end{equation}
For the stopped noise,
\[
 \E\left(\sum_{t<T}{\bf1}_{\{t<\tau_H\}}\|\xi_t\|^2
     \right)^{\pp/2}
 \le\sum_{t<T}\E[{\bf1}_{\{t<\tau_H\}}\|\xi_t\|^\pp]
 \le T\sigma^\pp.
\]
Markov's inequality at failure probability $T^{-8}$, followed by
\eqref{bc:eq:zero-poly-log-potential}, bounds the stopped realized
deposit sum by $C[\log(eT)+\log(1+H)]$.
The same bound holds for its predictable compensator with an additional
failure probability $T^{-8}$. To see this directly, for any adapted
$0\le Y_t\le1$, the process
\[
 \exp\left((1-e^{-1})\sum_{t<n}\E[Y_t\mid\mathscr F_{t-1}]
                    -\sum_{t<n}Y_t\right)
\]
is a nonnegative supermartingale. Apply its maximal inequality with
$Y_t=d^{-1}{\bf1}_{\{t<\tau_H\}}\sum_iQ_{t,i}$.
Consequently, with probability at least $1-2T^{-8}$, simultaneously
for all $0\le n\le T$,
\begin{equation}
\label{bc:eq:zero-poly-deposit-event}
\begin{aligned}
 &\sum_{t<n}{\bf1}_{\{t<\tau_H\}}\sum_iQ_{t,i}
 +\sum_{t<n}{\bf1}_{\{t<\tau_H\}}
       \sum_i\E[Q_{t,i}\mid\mathscr F_{t-1}]\\
 &\hspace{30mm}\le C[\log(eT)+\log(1+H)].
\end{aligned}
\end{equation}

Suppose also that $2LH\le\sigma^2T^{2/\pp}/4$.
Before stopping, $|\nabla_i f(x_t)|\le\sigma T^{1/\pp}/2$.
For $\pp<2$, split the weighted deposit in
\eqref{bc:eq:zero-poly-alignment} at $|g_{t,i}|=2\sigma T^{1/\pp}$.
Below that threshold, use $|g_{t,i}|^{2-\pp}\le
(2\sigma T^{1/\pp})^{2-\pp}$. Above it, $|\xi_{t,i}|\ge
3|g_{t,i}|/4$, so the conditional moment bound gives
\[
 \E[|g_{t,i}|^{2-\pp}{\bf1}_{\{|g_{t,i}|>2\sigma T^{1/\pp}\}}
       \mid\mathscr F_{t-1}]
 \le C\sigma^\pp(\sigma T^{1/\pp})^{2-2\pp}.
\]
At $\pp=2$ no split is needed. In either case,
\begin{equation}
\label{bc:eq:zero-poly-bias-budget}
\begin{aligned}
 &\gamma\sigma^\pp\sum_{t<n}{\bf1}_{\{t<\tau_H\}}
      \sum_i\E[|g_{t,i}|^{2-\pp}Q_{t,i}\mid\mathscr F_{t-1}]\\
 &\quad\le C\gamma\sigma^2T^{2/\pp-1}
 \left(1+\sum_{t<n}{\bf1}_{\{t<\tau_H\}}
       \sum_i\E[Q_{t,i}\mid\mathscr F_{t-1}]\right).
\end{aligned}
\end{equation}

\paragraph{Stopping the height and the weighted energy.}
Define the nonnegative predictable energy
\begin{equation}
\label{bc:eq:zero-poly-energy}
 \mathcal A_N=
 \sum_{t<N}\frac{\gamma}{1-\beta_1^{t+1}}
 \sum_i\frac{\nabla_i f(x_t)^2}
 {D_{t,i}(\nabla_i f(x_t))}.
\end{equation}
Smoothness, the exact identities \eqref{bc:eq:zero-poly-auxiliary},
and \eqref{bc:eq:zero-poly-square-ledger}--\eqref{bc:eq:zero-poly-variation-sums}
give, for every stopped endpoint $N=n\wedge\tau_H$,
\begin{equation}
\label{bc:eq:zero-poly-pathwise-descent}
\begin{aligned}
 f(z_N)-f_*
 &\le\Delta_f-\sum_{t<N}\langle\nabla f(x_t),\lambda_t\odot g_t\rangle\\
 &\quad+C(\gamma\sqrt{TH}+\gamma^2T)
                     \left(1+\sum_{t<N,i}Q_{t,i}\right).
\end{aligned}
\end{equation}
Indeed, replacing $\nabla f(z_t)$ by $\nabla f(x_t)$ costs at most
$CL\sum_{t<N}\|\lambda_{t-1}\odot m_{t-1}\|
                         \|\lambda_t\odot g_t\|$, which is controlled
by the square ledger. The remaining linear variation term is bounded
by $C(\sqrt H+\gamma\sqrt T)$ times the first sum in
\eqref{bc:eq:zero-poly-variation-sums}; the quadratic remainder uses its
second sum. These estimates also show
\begin{equation}
\label{bc:eq:zero-poly-height-transfer}
 \|z_t-x_t\|\le C\gamma\sqrt T,\qquad
 f(x_t)-f_*\le2(f(z_t)-f_*)+C\gamma^2T.
\end{equation}

The centered terms in
\[
 \sum_{t<n}{\bf1}_{\{t<\tau_H\}}
 \left(\langle\nabla f(x_t),\lambda_t\odot g_t\rangle
 -\E[\langle\nabla f(x_t),\lambda_t\odot g_t\rangle
                       \mid\mathscr F_{t-1}]\right)
\]
form a martingale. Their absolute values are at most
$C\gamma\sqrt{TH}$, and their predictable squared-increment sum is
at most
\[
 C\gamma^2TH\sum_{t<n}{\bf1}_{\{t<\tau_H\}}
                       \sum_i\E[Q_{t,i}\mid\mathscr F_{t-1}].
\]
The maximal Bernstein--Freedman inequality, with the deterministic
variance bound supplied by \eqref{bc:eq:zero-poly-deposit-event}, therefore
bounds the absolute value of this martingale by
$C\gamma\sqrt{TH}[\log(eT)+\log(1+H)]$, simultaneously in $n$, with
one further failure probability at most $2T^{-8}$. One can apply the
inequality to the martingale stopped just before its predictable
variance exceeds that deterministic bound; on
\eqref{bc:eq:zero-poly-deposit-event} this additional stop is never used.
Combining \eqref{bc:eq:zero-poly-alignment},
\eqref{bc:eq:zero-poly-bias-budget}, and
\eqref{bc:eq:zero-poly-pathwise-descent}, we obtain, with probability at
least $1-4T^{-8}$, for every $N=n\wedge\tau_H$,
\begin{equation}
\label{bc:eq:zero-poly-stopped-energy}
\begin{aligned}
 f(z_N)-f_*+\tfrac34\mathcal A_N
 &\le\Delta_f+C\bigl(\gamma\sigma^2T^{2/\pp-1}
                    +\gamma\sqrt{TH}+\gamma^2T\bigr)\\
 &\hspace{20mm}\cdot[\log(eT)+\log(1+H)].
\end{aligned}
\end{equation}

Now set $\gamma=1/(L\sqrt T)$ and choose the stopping height
\begin{equation}
\label{bc:eq:zero-poly-height-choice}
 H=C\bigl(1+\sigma^2T^{(2/\pp-3/2)_+}\bigr)\log^2(eT),
\end{equation}
where the fixed coefficient $C$ is sufficiently large. For each fixed
choice of that coefficient and all sufficiently large $T$,
$H\ge\max\{1,\Delta_f\}$ and $2LH\le\sigma^2T^{2/\pp}/4$.
Moreover $\log(1+H)\le C\log(eT)$, and increasing the fixed
coefficient in \eqref{bc:eq:zero-poly-height-choice} makes the right side
of \eqref{bc:eq:zero-poly-stopped-energy} at most $H/8$.
To check the last assertion without hiding dependence on that choice,
the term proportional to $\sqrt H\log(eT)$ divided by $H$ decreases
as the inverse square root of the chosen coefficient; the bias and
constant terms decrease at least as its inverse, apart from a
$\log(1+H)$ contribution whose fixed logarithm is absorbed by taking
$T$ sufficiently large. There is thus no circular dependence.
If $\tau_H\le T$, \eqref{bc:eq:zero-poly-height-transfer} at the first
crossing contradicts this $H/8$ bound, after enlarging $T$ if necessary.
Since $f(z_N)\ge f_*$, the energy is also bounded. We have proved
\begin{equation}
\label{bc:eq:zero-poly-good-event}
 \Pp\left(\max_{0\le t\le T}(f(x_t)-f_*)\le H,
                         \mathcal A_T\le H\right)\ge1-T^{-6}
\end{equation}
with the deterministic height in \eqref{bc:eq:zero-poly-height-choice}.

\paragraph{Conversion to the full average squared gradient.}
The random variable
\begin{equation}
\label{bc:eq:zero-poly-prefix-noise}
 W_T^2=\max_{0\le n<T}\frac1{n+1}\sum_{t=0}^n\|\xi_t\|^2
 \le\sum_{t<T}\frac{\|\xi_t\|^2}{t+1}
\end{equation}
has the moment bound
\begin{equation}
\label{bc:eq:zero-poly-prefix-moment}
 \E W_T^\pp\le\sigma^\pp\sum_{t<T}(t+1)^{-\pp/2},\qquad
 \E W_T\le
 \begin{cases}
 C\sigma T^{1/\pp-1/2},&\pp<2,\\
 \sigma\sqrt{\log(eT)},&\pp=2.
 \end{cases}
\end{equation}
This follows from subadditivity of the power $\pp/2\le1$ and requires
no independence. On the event in \eqref{bc:eq:zero-poly-good-event},
\eqref{bc:eq:zero-poly-basic} and
$\|\nabla f(x_t)\|^2\le2LH$ give, simultaneously in $t,i$,
\[
 D_{t,i}(\nabla_i f(x_t))\le\epsilon+C\sqrt H+CW_T.
\]
Since $(1-\beta_1^{t+1})^{-1}\ge1$, the energy definition
\eqref{bc:eq:zero-poly-energy} consequently implies
\[
 \frac1T\sum_{t<T}\|\nabla f(x_t)\|^2
 \le\frac{CH}{\gamma T}(\epsilon+\sqrt H+W_T)
\]
on that event. On every sample path,
\eqref{bc:eq:zero-poly-square-ledger} also gives the deterministic bound
\begin{equation}
\label{bc:eq:zero-poly-all-path-bound}
 \frac1T\sum_{t<T}\|\nabla f(x_t)\|^2
 \le C(1+\gamma^2T^3).
\end{equation}
Indeed, $\|x_t-x_0\|\le C\gamma T^{3/2}$ and
$\|\nabla f(x_0)\|^2\le2L\Delta_f$.
Using \eqref{bc:eq:zero-poly-good-event} for the exceptional event and
\eqref{bc:eq:zero-poly-prefix-moment} on its complement therefore yields
\begin{equation}
\label{bc:eq:zero-poly-risk-conversion}
 \frac1T\sum_{t<T}\E\|\nabla f(x_t)\|^2
 \le\frac{CH}{\gamma T}
 \left[\epsilon+\sqrt H+
       {\sigma\left(\sum_{t<T}(t+1)^{-\pp/2}\right)^{1/\pp}}\right]
 +CT^{-4}.
\end{equation}
In particular, no higher noise moment and no independence between the
energy and $W_T$ are used.

For $6/5<\pp<4/3$, substitution of
\eqref{bc:eq:zero-poly-height-choice} into
\eqref{bc:eq:zero-poly-risk-conversion} bounds the contribution of
$\sqrt H$ by $CT^{3/\pp-11/4}\log^3(eT)$ and that of the noise by
$CT^{3/\pp-5/2}\log^2(eT)$. The fixed $\epsilon$ contribution is
smaller. For $4/3\le \pp<2$, the same substitution gives
$CT^{-1/2}\log^3(eT)+CT^{1/\pp-1}\log^2(eT)$.
At $\pp=2$, the extra harmonic factor in
\eqref{bc:eq:zero-poly-prefix-moment} still gives at most
$CT^{-1/2}\log^3(eT)$. These are the asserted upper bounds for
$\pp>6/5$. Finally, when $1<\pp\le6/5$, taking
$\gamma=1/(LT^{3/2})$ in the deterministic bound
\eqref{bc:eq:zero-poly-all-path-bound} proves the constant upper bound.
All estimates are uniform over the stated objective and oracle class.
\end{proof}

\subsubsection{Matching polynomial lower bounds}
\label{bc:sec:zipl-lower}

\begin{proposition}[Polynomial lower bounds and the low-moment phase]
\label{bc:prop:zipl-lower}
Fix $1<\pp\le2$, $\epsilon,\sigma>0$, $d\ge1$, and
$\beta_1\in[0,1)$ independently of the horizon. Run
\eqref{bc:eq:zero-poly-algorithm} with $x_0=0$ and any constant
nominal learning rate $\gamma>0$.
The instance class consists of lower-bounded objectives with a
one-Lipschitz gradient and exact initial gap one, together with
predictable oracle rules satisfying, at every clock and on every history,
\[
 g_t=\nabla f(x_t)+\xi_t,\qquad
 \mathbb E[\xi_t\mid\mathscr F_{t-1}]=0,\qquad
 \mathbb E[\|\xi_t\|^\pp\mid\mathscr F_{t-1}]\le\sigma^\pp.
\]
There are constants $c,T_0>0$, depending only on the fixed parameters,
such that, for every $T\ge T_0$,
\begin{equation}
\label{bc:eq:zipl-polynomial-lower}
 \inf_{\gamma>0}\sup_{f,\mathrm{oracle}}
 \frac1T\sum_{t=0}^{T-1}\mathbb E\|\nabla f(x_t)\|^2
 \ge c
 \begin{cases}
  1,&1<\pp\le6/5,\\
  T^{3/\pp-5/2},&6/5<\pp<4/3,\\
  T^{1/\pp-1},&4/3\le \pp\le2.
 \end{cases}
\end{equation}
Moreover, for $1<\pp\le6/5$ the left-hand side is $\Theta(1)$.
For each $(T,\gamma)$ the lower-bound instance is chosen before the
run; its objective and predictable oracle rule may depend on those
two announced parameters. The last two branches assert lower bounds,
without a claim that their logarithmic factors are optimal.
\end{proposition}

\begin{proof}
All lower constructions are scalar. Constants $c,C>0$ may change
between displays and depend on the fixed parameters, but not on
$T,\gamma$, or a horizon-dependent slope $0<a\le1$.

\paragraph{Pathwise bounds for the corrected recursion.}
For $T\ge2$ and $0\le t<T$,
\begin{equation}
\label{bc:eq:zipl-correction-bounds}
 \beta_2^T\ge\frac14,\qquad
 \frac{t+1}{4T}\le1-\beta_2^{t+1}\le\frac{t+1}{T}.
\end{equation}
Write the coefficient of the raw first moment as
\begin{equation}
\label{bc:eq:zipl-coefficient}
 \lambda_t^*=
 \frac{\gamma\sqrt{1-\beta_2^{t+1}}}
 {(1-\beta_1^{t+1})
       \bigl(\sqrt{v_t}+\epsilon\sqrt{1-\beta_2^{t+1}}\bigr)}.
\end{equation}
Its denominator is positive, and
\begin{equation}
\label{bc:eq:zipl-forward}
 {\lambda_t^*\le\frac{\gamma}{(1-\beta_1)\epsilon}},
 \qquad
 \frac{\lambda_h^*}{\lambda_k^*}
 \le2\sqrt{\frac{h+1}{k+1}}
 \le2\sqrt{h-k+1}
 \quad(0\le k\le h<T).
\end{equation}
Indeed, $v_h\ge\beta_2^{h-k}v_k$ and the damping term
$\epsilon\sqrt{1-\beta_2^{t+1}}$ is nondecreasing. The ratio of the
first-moment correction factors is at most one. Finally,
$(1-\beta_2^{t+1})/(t+1)$ is nonincreasing, which proves the
middle comparison in \eqref{bc:eq:zipl-forward}.

The corrected first moment is a convex combination of the past raw
gradients. Also
\[
 \widehat v_t
 =\frac{\sum_{k=0}^t\beta_2^{t-k}g_k^2}
        {T(1-\beta_2^{t+1})}
 \ge\frac{\max_{0\le k\le t}g_k^2}{4(t+1)}.
\]
Thus, on every history,
\begin{equation}
\label{bc:eq:zipl-path-cap}
 |x_{t+1}-x_t|\le2\gamma\sqrt{t+1},
 \qquad |x_t|\le2\gamma T\sqrt T.
\end{equation}
The same statements hold when all past raw gradients vanish.

\paragraph{A harmonic oracle with no positive raw accumulator floor.}
Suppose $|f'|\le a\le1$ globally. At a predictable restart clock
$\tau<T$, suppose $|m_{\tau-1}|\le2a$. For the local clock
$j=t-\tau$, use fresh independent rows
\begin{equation}
\label{bc:eq:zipl-harmonic-law}
\begin{aligned}
 &\mathbb P\left(
   \xi_{\tau+j}=
    \pm\sigma
       \left(\frac{j+\lceil\max\{8,4(2/\sigma)^\pp\}\rceil}{4}\right)^{1/\pp}
       \,\middle|\,\mathscr F_{\tau+j-1}\right)
   =\frac{2}{j+\lceil\max\{8,4(2/\sigma)^\pp\}\rceil},\\
 &\mathbb P(\xi_{\tau+j}=0\mid\mathscr F_{\tau+j-1})
   =1-\frac{4}{j+\lceil\max\{8,4(2/\sigma)^\pp\}\rceil}.
\end{aligned}
\end{equation}
The first equality applies separately to each sign. These rows are
centered and have conditional $\pp$-moment exactly $\sigma^\pp$.
Their nonzero atoms have magnitude at least $2\ge2a$, so every
shock satisfies $|g_{\tau+j}|\ge|\xi_{\tau+j}|/2$ on every history.

If the last local shock by clock $j$ occurs at $s$, then its deposit
and \eqref{bc:eq:zipl-correction-bounds} give
\[
 v_{\tau+j}\ge
 \frac{\sigma^2}{16T}
 \left(\frac{s+\lceil\max\{8,4(2/\sigma)^\pp\}\rceil}{4}\right)^{2/\pp},
 \qquad
 \lambda_{\tau+j}^*\le C\gamma\sqrt T(s+1)^{-1/\pp}.
\]
The independent shock indicators in \eqref{bc:eq:zipl-harmonic-law}
also satisfy, conditionally on $\mathscr F_{\tau-1}$,
\[
\begin{aligned}
 &\mathbb P(\xi_{\tau+s}\ne0,\
       \xi_{\tau+s+1}=\cdots=\xi_{\tau+j}=0
                    \mid\mathscr F_{\tau-1})\\
 &\quad\le\frac{C}{s+1}
   \exp\left(-4\sum_{k=s+1}^j
       \frac1{k+\lceil\max\{8,4(2/\sigma)^\pp\}\rceil}\right)
 \le C\frac{(s+1)^3}{(j+1)^4}.
\end{aligned}
\]
The probability of no shock is at most $C(j+1)^{-4}$.
{On that event use the fixed positive damping bound in
\eqref{bc:eq:zipl-forward}, rather than a raw accumulator floor.}
Consequently,
\begin{equation}
\label{bc:eq:zipl-harmonic-reciprocal}
\begin{aligned}
 \mathbb E[\lambda_{\tau+j}^*\mid\mathscr F_{\tau-1}]
 &\le C\gamma(j+1)^{-4}
    +C\gamma\sqrt T(j+1)^{-4}
                    \sum_{s=0}^j(s+1)^{3-1/\pp}\\
 &\le C\gamma\left[(j+1)^{-4}
                  +\sqrt T(j+1)^{-1/\pp}\right].
\end{aligned}
\end{equation}
All constants absorb only the fixed offset displayed in
\eqref{bc:eq:zipl-harmonic-law}.

Expand the raw momentum from $\tau$ and reverse the finite sums.
The factor $\sqrt{h-k+1}$ in \eqref{bc:eq:zipl-forward} is summable
against the fixed geometric momentum kernel. The inherited momentum
has total contribution at most $C\gamma a$, by the first bound
in \eqref{bc:eq:zipl-forward}. Hence, pathwise,
\[
 \sum_{t=\tau}^{T-1}|x_{t+1}-x_t|
 \le C\gamma a+
      Ca\sum_{t=\tau}^{T-1}\lambda_t^*
       +C\sum_{t=\tau}^{T-1}\lambda_t^*|\xi_t|.
\]
At a nonzero row, $|\xi_t|\le2|g_t|$ and $v_t\ge g_t^2/T$, so
\[
 \lambda_t^*|\xi_t|
 \le\frac{2\gamma\sqrt T}{1-\beta_1}.
\]
The expected number of such rows is at most $C\log(eT)$.
Summing \eqref{bc:eq:zipl-harmonic-reciprocal} therefore proves
\begin{equation}
\label{bc:eq:zipl-harmonic-variation}
 \mathbb E\left[
    \sum_{t=\tau}^{T-1}|x_{t+1}-x_t|
       \,\middle|\,\mathscr F_{\tau-1}\right]
 \le C\gamma\left[aT^{3/2-1/\pp}+\sqrt T\log(eT)+a\right].
\end{equation}
This estimate holds uniformly over inherited nonnegative accumulators,
including zero, and over predictable restart histories with the stated
bound on the inherited momentum.

\paragraph{An initial affine region for small stepsizes.}
For $0<a\le1$, put $\ell=(1-a^2/2)/a$ and use
\begin{equation}
\label{bc:eq:zipl-initial-plateau}
 f(x)=
 \begin{cases}
  0,&x\le-\ell-a,\\
  (x+\ell+a)^2/2,&-\ell-a\le x\le-\ell,\\
  a(x+\ell)+a^2/2,&x\ge-\ell.
 \end{cases}
\end{equation}
This objective is nonnegative and one-smooth, has exact initial gap
one, and satisfies $|f'|\le a$ globally. Apply
\eqref{bc:eq:zipl-harmonic-law} from clock zero. Since $\ell\ge1/(2a)$,
\eqref{bc:eq:zipl-harmonic-variation} gives
\begin{equation}
\label{bc:eq:zipl-initial-retention}
 \frac1\ell\mathbb E\sum_{t<T}|x_{t+1}-x_t|
 \le C\left[
     a^2\gamma T^{3/2-1/\pp}
       +a\gamma\sqrt T\log(eT)+\gamma a^2\right].
\end{equation}
If the right side is at most $1/4$, Markov's inequality gives
probability at least $3/4$ that every observed iterate remains in
the affine region. The resulting risk is at least $3a^2/4$.

\paragraph{Charging and retention for $1<\pp<4/3$.}
For every $\gamma\ge T^{1/\pp-3/2}$ choose
\begin{equation}
\label{bc:eq:zipl-charged-parameters}
 M=\min\{1,\sigma/2\}T^{1/\pp-1},\qquad
 h=M/4,\qquad
 a^2=c\min\{1,T^{3/\pp-5/2}\},\qquad a>0,
\end{equation}
where the fixed $c>0$ is sufficiently small that $a\le1/16$.
For sufficiently large $T$, $M\le a$. For $\pp\le6/5$ this follows
from $M\to0$; for $6/5<\pp<4/3$ it follows from
$M/a\asymp T^{1/4-1/(2\pp)}\to0$.

Starting from zero raw moments, the constant stochastic gradient
$-3M/4$ gives exactly
$\widehat m_t=-3M/4$ and $\widehat v_t=(3M/4)^2$.
Thus the deterministic reference position after $\lfloor T/8\rfloor$
updates is
\begin{equation}
\label{bc:eq:zipl-charged-reference}
 x_{\mathrm r}=
  \lfloor T/8\rfloor
   \frac{3\gamma M/4}{\epsilon+3M/4}
 \asymp\gamma MT.
\end{equation}
The constants may depend on the fixed $\epsilon>0$.
Set $\ell=(1-h^2/2)/h$, normalize $f=0$ on its left tail,
and prescribe
\begin{equation}
\label{bc:eq:zipl-charged-objective}
\begin{gathered}
 f'(x)=
 \begin{cases}
  0,&x\le-\ell-h,\\
  x+\ell+h,&-\ell-h\le x\le-\ell,\\
  h,&-\ell\le x\le x_{\mathrm r},\\
  h-(x-x_{\mathrm r}),
      &x_{\mathrm r}\le x\le x_{\mathrm r}+h+a,
 \end{cases}\\[1mm]
 f'(x_{\mathrm r}+h+a+z)=
 \begin{cases}
  -a,&0\le z\le hx_{\mathrm r}/(4a),\\
  z-hx_{\mathrm r}/(4a)-a,
      &hx_{\mathrm r}/(4a)\le z\le hx_{\mathrm r}/(4a)+a,\\
  0,&z\ge hx_{\mathrm r}/(4a)+a.
 \end{cases}
\end{gathered}
\end{equation}
The derivative is continuous and one-Lipschitz, with $|f'|\le a$.
Its initial value is $h\ell+h^2/2=1$, whereas its right flat tail
has value
\[
 1+hx_{\mathrm r}+\frac{h^2-a^2}{2}
     -\frac{hx_{\mathrm r}}4-\frac{a^2}{2}
 =1+\frac{3hx_{\mathrm r}}4+\frac{h^2}{2}-a^2>0.
\]
The derivative is first nonnegative and then nonpositive, so
$f\ge0$, $\inf f=0$, and the initial gap is exactly one.

Before activation use independent centered rows
\begin{equation}
\label{bc:eq:zipl-charging-law}
 \mathbb P(\xi_t=-M\mid\mathscr F_{t-1})=1-1/T,
 \qquad
 \mathbb P(\xi_t=(T-1)M\mid\mathscr F_{t-1})=1/T.
\end{equation}
Their conditional $\pp$-moment is at most
\[
 M^\pp\left(1-\frac1T+\frac{(T-1)^\pp}{T}\right)
 \le2\min\{1,\sigma/2\}^\pp\le\sigma^\pp.
\]
A positive charging atom permanently switches to zero noise. Before any such
atom, the first observed position satisfying
$x_t\ge x_{\mathrm r}+h+a+hx_{\mathrm r}/(8a)$ activates
\eqref{bc:eq:zipl-harmonic-law}, with its local clock reset to zero,
provided this occurs before $\lfloor T/4\rfloor$.
Otherwise the clock $\lfloor T/4\rfloor$ is a timeout and all
subsequent noise is zero. The decision at each clock is predictable.
In particular, the objective and all success, failure, and timeout
branches define a legal oracle on every history.

On the deterministic trajectory taking the negative charging atom
at every active clock, the first $\lfloor T/8\rfloor$ updates follow
\eqref{bc:eq:zipl-charged-reference}. Before activation every raw
gradient belongs to $[-a-M,-3M/4]$. Both corrected moments are convex
combinations of their respective past gradients or squared gradients.
Therefore
\[
 \widehat m_t\le-3M/4,\qquad
 \sqrt{\widehat v_t}\le a+M.
\]
Every such update moves right by at least $c\gamma M$ and by at most
$C\gamma(a+M)$; the latter uses the fixed positive $\epsilon$.
If $\tau$ denotes the first activation clock on this quiet trajectory,
the required distances in \eqref{bc:eq:zipl-charged-objective} give
\begin{equation}
\label{bc:eq:zipl-activation-time}
 \tau-\lfloor T/8\rfloor
 \le C\left[1+\frac a{\gamma M}+\frac{MT}{a}\right]=o(T),
\end{equation}
uniformly over $\gamma\ge T^{1/\pp-3/2}$. Indeed, for $1<\pp\le6/5$
the two nonconstant terms are at most $CT^{5/2-2/\pp}$ and
$CT^{1/\pp}$, respectively. For $6/5<\pp<4/3$, both are at most
$CT^{5/4-1/(2\pp)}$. All these powers are strictly less than one.
If activation had not occurred, the same speed bound would force it
by the number of clocks in \eqref{bc:eq:zipl-activation-time}; hence the
comparison is valid before the timeout. It follows that
$\tau<\lfloor T/4\rfloor$ for sufficiently large $T$.
The probability of following this trajectory to activation is
$(1-1/T)^\tau\ge1/4$.

The crossing overshoot is at most $C\gamma(a+M)\le C\gamma a$.
Its ratio to the negative affine region's width is at most
\begin{equation}
\label{bc:eq:zipl-charged-overshoot}
 \frac{C\gamma a}{hx_{\mathrm r}/(4a)}
 \le Ca^2T^{1-2/\pp}=o(1).
\end{equation}
Thus, for sufficiently large $T$, the activation position lies
between the midpoint and the point five eighths of the way across
that affine region. Its distance from either edge is at least
three eighths of the width. The inherited raw momentum has magnitude
at most $a+M\le2a$.

Condition on a successful activation history and use
\eqref{bc:eq:zipl-harmonic-variation}. Since
$hx_{\mathrm r}\asymp\gamma M^2T$, the ratio of expected remaining
total variation to the negative affine region's width is at most
\begin{equation}
\label{bc:eq:zipl-charged-retention}
 C\left[
   a^2T^{5/2-3/\pp}
    +aT^{3/2-2/\pp}\log(eT)
    +a^2T^{1-2/\pp}\right].
\end{equation}
The first term is bounded by a constant times the fixed $c$ in
\eqref{bc:eq:zipl-charged-parameters}. The second and third tend to
zero. For $\pp>6/5$, their respective powers after substitution are
$1/4-1/(2\pp)<0$ and $1/\pp-3/2<0$; for $\pp\le6/5$ the same limits
follow with $a$ fixed. Choose $c$ sufficiently small, then $T$
sufficiently large, to make \eqref{bc:eq:zipl-charged-retention}
at most $1/32$. Markov's inequality gives conditional probability
at least $7/8$ that the remaining total variation is at most one
quarter of the width. Every remaining iterate then stays inside
the negative affine region. Since $\tau<T/4$, multiplication by
the quiet-history probability proves, uniformly in the stated
stepsize range,
\begin{equation}
\label{bc:eq:zipl-charged-payoff}
 \frac1T\sum_{t<T}\mathbb E|f'(x_t)|^2
 \ge c\min\{1,T^{3/\pp-5/2}\}.
\end{equation}

\paragraph{Late shocks for the remaining stepsizes.}
For $1<\pp\le2$, first use the quadratic $f(x)=x^2/2$ from zero.
The exact-gap completion below will preserve all its trajectories.
Set
\begin{equation}
\label{bc:eq:zipl-rare-parameters}
 M=(16T)^{1/\pp},\qquad q=\frac{\min\{1,\sigma^\pp\}}{16T}.
\end{equation}
Use zero noise before $\lfloor T/2\rfloor$. At clocks
{$\lfloor T/2\rfloor\le t<\lfloor3T/4\rfloor$}, until the first
nonzero draw, assign each sign of $M$ probability $q/2$, and
assign probability $1-q$ to zero. After the first nonzero draw,
or after this window ends, use zero noise forever.
The rows are centered and their conditional $\pp$-moment is
$qM^\pp=\min\{1,\sigma^\pp\}\le\sigma^\pp$.
With probability bounded below by a fixed positive constant, the
first nonzero draw is positive and occurs at a clock $\tau$ in
this window. Before it, $x_t=m_{t-1}=v_{t-1}=0$.

Condition on that event. At the shock,
$m_\tau=(1-\beta_1)M$ and $v_\tau=M^2/T$.
{Throughout the remaining horizon,
$1-\beta_2^{t+1}$ is bounded below by a fixed positive constant.}
Since $M/\sqrt T\ge c>0$, \eqref{bc:eq:zipl-coefficient} gives
\begin{equation}
\label{bc:eq:zipl-rare-coefficients}
 c\frac{\gamma\sqrt T}{M}
 \le\lambda_\tau^*\le C\frac{\gamma\sqrt T}{M},
 \qquad
 0<\lambda_{\tau+j}^*\le C\frac{\gamma\sqrt T}{M}
 \quad(\tau+j<T).
\end{equation}
The last bound uses only the persistent shock deposit
$v_{\tau+j}\ge M^2/(4T)$, and does not assume a bound on subsequent
gradients. In particular,
$|x_{\tau+1}|\ge c\gamma\sqrt T$, so this single observed clock
contributes at least $c\gamma^2$ to the average risk.

For the occupation bound choose a sufficiently small fixed $c>0$
and put
\[
 n=\left\lfloor
       c\min\left\{T,\frac{M}{\gamma\sqrt T}\right\}
    \right\rfloor,
 \qquad c\le1/16.
\]
When $n\ge2$, all clocks $\tau+1,\ldots,\tau+n$ lie before $T$.
The raw momentum expansion and the sum of the updates give
\begin{equation}
\label{bc:eq:zipl-rare-expansion}
\begin{aligned}
 x_{\tau+j+1}
 &=-(1-\beta_1)M\sum_{k=0}^j\beta_1^k\lambda_{\tau+k}^*\\
 &\quad-(1-\beta_1)\sum_{k=0}^j\lambda_{\tau+k}^*
                 \sum_{r=1}^k\beta_1^{k-r}x_{\tau+r}.
\end{aligned}
\end{equation}
By \eqref{bc:eq:zipl-rare-coefficients}, the magnitude of the first
line lies between $c\gamma\sqrt T$ and $C\gamma\sqrt T$,
uniformly in $j$; its lower bound follows already from $k=0$.
Reversing the finite sums bounds the second line by
\[
 C\frac{\gamma\sqrt T}{M}
        \sum_{r=1}^j|x_{\tau+r}|.
\]
Fix the constant in a tube $|x_{\tau+r}|\le C\gamma\sqrt T$
sufficiently large. Then choose the constant defining $n$
sufficiently small. On any prefix of this tube with $j<n$,
the last display is less than half the lower bound for the first
line of \eqref{bc:eq:zipl-rare-expansion}. The same estimates close the
upper tube at the next clock. Induction therefore proves
\[
 c\gamma\sqrt T\le|x_{\tau+r}|\le C\gamma\sqrt T,
 \qquad 1\le r\le n.
\]
These clocks contribute at least
$c\gamma^2\min\{T,M/(\gamma\sqrt T)\}$ to the conditional average.
If $n<2$, then, for sufficiently large $T$,
$M/(\gamma\sqrt T)\le C$, and the single-clock contribution
$c\gamma^2$ dominates $c\gamma M/\sqrt T$.
Consequently, after multiplying by the fixed success probability,
the following convenient uniform bound holds for every $\gamma>0$:
\begin{equation}
\label{bc:eq:zipl-rare-payoff}
 \frac1T\sum_{t<T}\mathbb E|f'(x_t)|^2
 \ge c\left[
   \gamma^2+
   \min\{\gamma^2T,\gamma T^{1/\pp-1/2},T^{2/\pp-1}\}\right].
\end{equation}

To impose exact initial gap one in this construction, choose
$R>2\gamma T\sqrt T+1$. Keep $1+x^2/2$ on $[-R,\infty)$.
On $[-2R,-R]$ extend its derivative as $-(x+2R)$.
The value at $-2R$ is then $1+R^2$ and its derivative is zero.
To the left, a nonnegative triangular derivative with slopes
$+1,-1$, height $\sqrt{1+R^2}$, and area $1+R^2$ joins this value
to a constant zero left tail. This defines a nonnegative,
continuously differentiable objective with a one-Lipschitz
derivative, $f(0)=1$, and $\inf f=0$. By
\eqref{bc:eq:zipl-path-cap}, every possible trajectory remains to the
right of $-R$. Thus the completion leaves every iterate and every
conditional oracle row unchanged, including failure histories.

\paragraph{All-stepsize assembly.}
For $1<\pp<4/3$ and $\gamma\le T^{1/\pp-3/2}$, apply
\eqref{bc:eq:zipl-initial-plateau} with a sufficiently small fixed
$a>0$. The three terms in \eqref{bc:eq:zipl-initial-retention} are
bounded by
\[
 C\left[a^2+aT^{1/\pp-1}\log(eT)+a^2T^{1/\pp-3/2}\right].
\]
Choose $a$ small and then $T$ large to make this at most $1/4$.
The resulting risk is bounded below by a fixed positive constant.
For all larger $\gamma$, use \eqref{bc:eq:zipl-charged-payoff}.
These two choices give the first two branches of
\eqref{bc:eq:zipl-polynomial-lower}, including $\pp=6/5$.

For $4/3\le \pp\le2$ and $\gamma\le T^{-1/2}$, instead use
\[
 a^2=cT^{1/\pp-1}
\]
in \eqref{bc:eq:zipl-initial-plateau}. The right side of
\eqref{bc:eq:zipl-initial-retention} is at most
$C[c+a\log(eT)+\gamma a^2]$. It is at most $1/4$ after the same
order of choices, since $a\log(eT)\to0$.
The risk is therefore at least $cT^{1/\pp-1}$.
For $\gamma\ge T^{-1/2}$ use \eqref{bc:eq:zipl-rare-payoff}.
At the joining value $\gamma=T^{-1/2}$, the entries of its minimum
are $1,T^{1/\pp-1},T^{2/\pp-1}$; their minimum is $T^{1/\pp-1}$.
All three entries are nondecreasing in $\gamma$.
This proves the last branch uniformly over every positive
constant nominal stepsize.

For each $(T,\gamma)$ choose the applicable construction before
the run. Their exact-gap conditions and every-history moment
budgets have been checked above. In dimension $d$, make the
objective depend only on the first coordinate and set all other
noise coordinates to zero. The full-vector conditional moment
bound and exact initial gap are preserved.

\paragraph{The matching constant upper bound at low moments.}
For any admissible instance in dimension $d$, take
$\gamma=T^{-2}$. The coordinatewise bound
\eqref{bc:eq:zipl-path-cap} gives
$\max_{t\le T}\|x_t-x_0\|\le2\sqrt d/\sqrt T$.
One-smoothness and the unit initial gap give
$\|\nabla f(x_0)\|\le\sqrt2$, and hence, pathwise,
\[
 \max_{t<T}\|\nabla f(x_t)\|
 \le\sqrt2+\frac{2\sqrt d}{\sqrt T}.
\]
This proves a uniform $O(1)$ upper bound. Combined with the first
branch of \eqref{bc:eq:zipl-polynomial-lower}, it establishes
$\Theta(1)$ for every fixed $1<\pp\le6/5$.
\end{proof}

\subsubsection{The polynomial minimax rates}

Taking $L=\Delta_f=1$ in Theorem~\ref{bc:thm:zero-poly-upper} and combining
it with Proposition~\ref{bc:prop:zipl-lower} yields
\begin{equation}
\label{bc:eq:zero-init-polynomial-minimax}
 \inf_{\gamma>0}\sup_{f,\mathrm{oracle}}
 \frac1T\sum_{t<T}\E\|\nabla f(x_t)\|^2
 =\begin{cases}
  {\Theta(1)},&1<\pp\le6/5,\\[1mm]
  {\widetilde\Theta\!\left(T^{3/\pp-5/2}\right)},&6/5<\pp<4/3,\\[1mm]
  {\widetilde\Theta\!\left(T^{1/\pp-1}\right)},&4/3\le \pp\le2.
 \end{cases}
\end{equation}
Here the supremum has the one-smooth, exact-gap-one instance class of
Proposition~\ref{bc:prop:zipl-lower}, and the infimum is over nominal
learning rates that remain constant throughout the run. The notation
$\widetilde\Theta$ means that the lower bound is the displayed power
of $T$ times a positive constant, and the upper bound is at most that
power times $C\log^3(eT)$. For fixed $\epsilon>0$, the full
squared-gradient risk therefore has the same polynomial exponents
and the same threshold for uniform convergence.

\endgroup

\end{document}